\pdfoutput=1
\documentclass[10pt]{article}
\usepackage{coolnexttr}
\shorttitle{RSIGames-PlayBench: Versioned Real-Time Game Evaluation Data and Evidence Boundaries}
\graphicspath{{figs/}}

\newcommand{\lac}{LaC\xspace}
\newcommand{\dH}{\Delta H}

\reporttitle{RSIGames-PlayBench:\\ Versioned Real-Time Game Evaluation Data,\\ Score Recalculation, and Evidence Boundaries}
\reportauthors{Lin Wang\textsuperscript{1,$\ast$}, YiJun Jiang\textsuperscript{1,$\ast$}, JunYe Chen\textsuperscript{1,$\ast$}, Yan Mo\textsuperscript{2},\\ YeYu Su\textsuperscript{3}, Shuaiqi Cheng\textsuperscript{4}, Zhidian Yuan\textsuperscript{5}, ChiHeng Xu\textsuperscript{1,$\dagger$}}
\reportauthornote{\textsuperscript{1}Coolnext \quad \textsuperscript{2}Stevens Institute of Technology \quad \textsuperscript{3}Peking University\\ \textsuperscript{4}The Hong Kong University of Science and Technology (Guangzhou) \quad \textsuperscript{5}Tsinghua University\\[2pt] {\footnotesize$^{\ast}$Equal contribution. \quad $^{\dagger}$Corresponding author.}}
\reportpartners{affiliation-logos}
\hypersetup{pdfauthor={Lin Wang, YiJun Jiang, JunYe Chen, Yan Mo, YeYu Su, Shuaiqi Cheng, Zhidian Yuan, ChiHeng Xu}}
\reportlinks{\href{https://github.com/Coolnextai/RSIGames-PlayBench/tree/dc7ac3cc35287b686eed467d77c6e958043ed73c}{Code \& Data (commit \texttt{dc7ac3c})} \quad{\color{cngray}$\cdot$}\quad \href{https://github.com/Coolnextai/RSIGames-Play}{Framework} \quad{\color{cngray}$\cdot$}\quad \href{https://coolnext.ai/?view=benchmark&lang=en}{Project Page} \quad{\color{cngray}$\cdot$}\quad \href{https://coolnext.ai/contact/}{Contact}}
\reportdate{December 2026}

\begin{document}
\maketitlepage

\begin{abstract}
Benchmarks for game-playing agents increasingly ask whether a model can \emph{learn} from its own play. Answering it requires data in which every number can be traced to an episode, a version, and a role. We present RSIGames-PlayBench, an open data release for real-time game agents, and use one fully public batch to examine how far such data support claims about self-learning. In its \emph{Learner-as-Coach} protocol on three Super Mario Bros.\ stages, nine learner models play a baseline, coach a shared executor by revising rules, and freeze those rules for a retest by the executor at the same starts. We recompute all 324 episode scores exactly, verify a 120-episode historical batch and a 531-attempt short-task archive, and match three SHA-256 commitments. Frozen retests beat the baseline at 63 of 81 matched starts, and the mean harmonic score rises from 9.88 to 13.81 ($+39.8\%$). With learners as the unit, however, the 95\% interval is $[0.68, 7.12]$ and the sign-flip test gives $p{=}0.0625$. An exact decomposition splits the gain into a rule effect and an executor swap. A post-hoc executor-only control attributes $+3.08$ of the $+3.94$ to the executor and $+0.86$ to the rules (95\% CI $[-2.11, 4.29]$). Three rule packs credibly beat no rules, and one credibly hurts. Frozen scores are unrelated to each learner's own play ($r{=}{-}0.01$), so we recommend ranking by frozen $H$ instead of by the gain. On the short tasks, a reflective harness and independent retries tie at an equal three-attempt budget (77 of 100 passes each). We release a data card, a model-free verification path, and a checklist of the controls needed for a causal claim about self-learning.
\end{abstract}

\etocdepthtag.toc{cnmain}
\section{Introduction}
\label{sec:intro}

Games have long been the proving ground for sequential decision making, from the Arcade Learning Environment~\citep{ale,machado2018} and deep Q-learning~\citep{dqn} to Go, StarCraft, and Dota~\citep{alphago,alphastar,openaifive}. Large language models (LLMs) have reopened this line of work from a different direction. Instead of learning a policy from millions of frames, a pretrained model reads a structured or visual state, reasons about it, and calls actions through a harness~\citep{react,voyager,cradle,gameagentsurvey,llmgamessurvey}. Recent systems now finish long commercial games~\citep{lumine2,gamer}, and a growing family of benchmarks measures how well frontier models play~\citep{balrog,lmgame,videogamebench,orak,realtimebench}.

\begin{figure}[t]
\centering
\resizebox{0.97\textwidth}{!}{\input{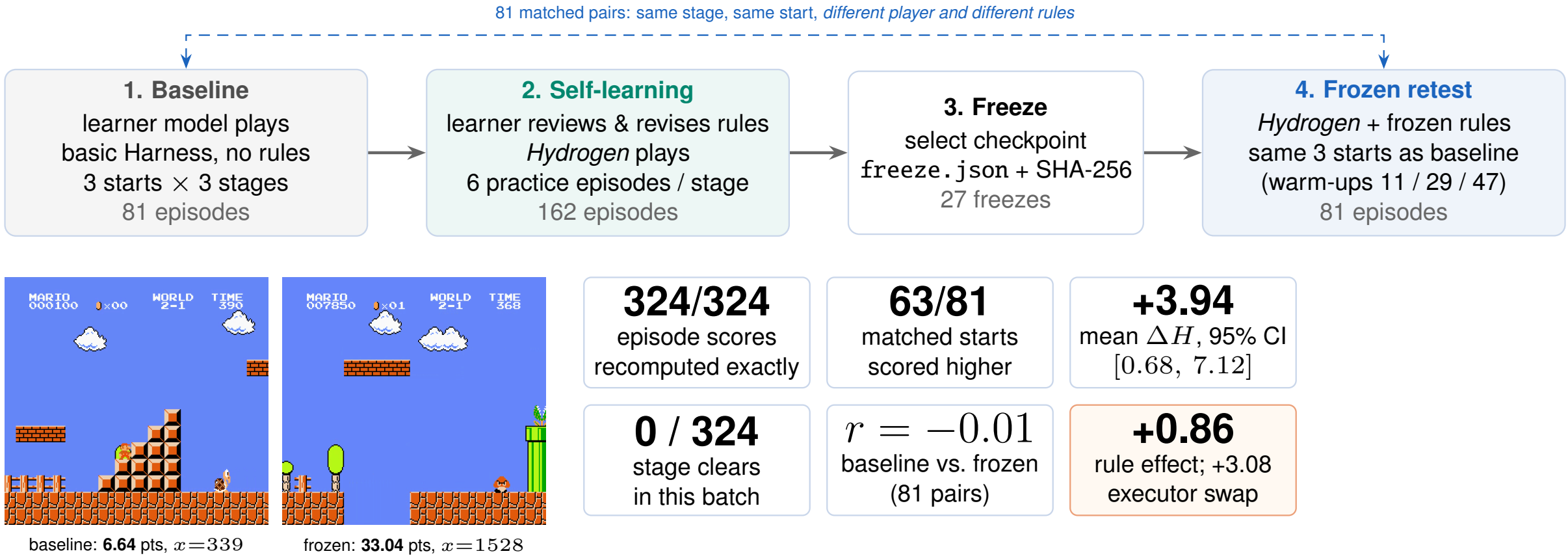}}
\caption{\textbf{RSIGames-PlayBench at a glance.} \emph{Top:} the Learner-as-Coach (\lac) protocol. Each of nine learner models first plays three Super Mario Bros.\ stages itself (baseline), then coaches a shared executor (Gemini 4 Hydrogen) by revising per-stage rules over six practice episodes, then freezes its rules for a retest by the same executor at the baseline's start timings. \emph{Bottom left:} one matched start (MiniMax M4, World 2-1, warm-up 11). The learner alone reaches $x{=}339$ (6.64 points), and the executor following its frozen rules reaches $x{=}1528$ (33.04). \emph{Bottom right:} main results. All 324 published episode scores are recomputed exactly. The mean harmonic score rises from 9.88 to 13.81, but most of this change comes from swapping the player. A post-hoc executor-only arm attributes $+3.08$ of the $+3.94$ to the executor and $+0.86$ to the rules (\cref{sec:c1}). The executor's frozen scores are essentially unrelated to each learner's own play.}
\label{fig:teaser}
\end{figure}

A second question has become important, namely whether a model can \emph{get better} at a game from its own experience without updating its weights. Reflection, experience distillation, skill libraries, and evolving playbooks all claim this kind of improvement~\citep{reflexion,expel,voyager,ace,dynamiccheatsheet,awm}. The claim is harder to evaluate than raw playing ability. A before/after comparison can change many things at once, including the player, the prompt, the sampling cadence, the budget, the starting conditions, and the fault-handling policy. Without episode-level data and an explicit account of what changed, a headline such as ``scores rose by 40\%'' cannot be interpreted. Recent critiques of agent evaluation make the same point in general terms. They ask for proper holdouts and cost reporting~\citep{agentsmatter}, statistical treatment of evaluation noise~\citep{errorbars,agarwal2021,bouthillier2021}, instance-level reporting~\citep{burnell2023}, and audits of task and reward validity~\citep{abc,benchshield,betterbench}.

In this report we describe \textbf{RSIGames-PlayBench}~\citep{rsibench}, the evaluation companion of the open RSIGames-Play framework~\citep{rsiplay}, and analyze its first complete self-learning batch from end to end. The release targets one specific question, namely \emph{when a model writes control rules from its own games, how far does a shared executor get when it follows those rules?} It answers that question with a protocol we call \textbf{Learner-as-Coach} (\lac; \cref{fig:teaser}). Every learner first plays a baseline itself and then acts as a coach. It reviews each practice episode and revises stage-specific rules while a fixed executor model plays. Finally it freezes one rule version for a retest by the executor at the baseline's start timings. The batch is small enough to inspect episode by episode (324 episodes, nine learners, three stages) and it is fully public, including per-episode CSV, recordings, frozen checkpoints, and replay evidence.

We use the release for two purposes. The first is \emph{documentation}. We specify the protocol, scoring, versioning, and data fields precisely enough that a reader can reproduce every published number without running a game or calling a model. The second is \emph{evidence analysis}. We ask which conclusions the batch supports, at which statistical unit, and under which assumptions. The report is organized around four research questions.

\begin{itemize}[leftmargin=2.2em]
  \item[\textbf{RQ1}] \textbf{Integrity.} Do the published scores, aggregates, rankings, and replay flags recompute exactly from the released rows and the stated formulas?
  \item[\textbf{RQ2}] \textbf{Contrast.} What changes between the baseline and frozen phases, at the level of episodes, stages, and learners, and how certain are those changes?
  \item[\textbf{RQ3}] \textbf{Robustness.} Which conclusions survive alternative aggregations, alternative treatments of replayed episodes, and the removal of individual stages?
  \item[\textbf{RQ4}] \textbf{Identification.} Which parts of an observed gain can be attributed to the learned rules, or to a harness, and which require controls the batch does not contain?
\end{itemize}

\paragraph{Contributions} This report makes the following contributions.
\begin{enumerate}[leftmargin=1.6em]
  \item \textbf{A versioned, fully recomputable data release} for real-time game agents (\cref{sec:protocol,sec:scoring,sec:data}). It contains a Learner-as-Coach protocol on three Super Mario Bros.\ stages, a 324-row episode ledger with join keys to recordings and freeze records, a supplemental-replay ledger that keeps the original failed attempts visible, a separate 120-episode historical World 1-1 batch with three control tiers, and an archive of 531 attempts on 20 short tasks.
  \item \textbf{An independent end-to-end recomputation} (\cref{sec:method,sec:res-integrity}). We re-derive all 324 episode scores, the 81/162/81 phase structure, the harmonic aggregate $H$, the display transform, the rank intervals, and the replay joins, and we verify all 120 historical rows and three SHA-256 commitments of a related acceptance ledger. Every number in this report can be reproduced from the pinned commit with the Python standard library and SciPy.
  \item \textbf{A statistical re-analysis with explicit units} (\cref{sec:results}). We report paired tests at the episode level, cluster-bootstrap intervals and exact sign-flip tests at the learner level, Holm-adjusted per-learner tests, conditional rank intervals, training-trajectory analysis, and nine pre-specified sensitivity analyses.
  \item \textbf{An identification analysis} (\cref{sec:ident}). We give an exact decomposition of the phase difference into a rule effect and an executor-swap term. We show which comparisons the shared executor makes valid (frozen $H$ across learners) and which it does not ($\dH$ as a learning score). We report empirical signatures of executor dominance and of regression to the mean. We then estimate both terms with a post-hoc executor-only arm, and we apply the same logic to an archived short-task population, where a harness gain turns out to be an attempt-budget gain.
  \item \textbf{A control checklist for future batches} (\cref{sec:recs}). It lists the arms, budgets, holdouts, and fault rules that a causal claim about self-learning requires, mapped to the specific gaps in this batch.
\end{enumerate}

\paragraph{Summary of findings} The batch is internally consistent, and every published number recomputes exactly (\cref{sec:res-integrity}). The frozen executor beats the learners' own play at most matched starts, and the gain is concentrated in Worlds 1-1 and 1-4 (\cref{sec:res-paired}). The evidence becomes much weaker, however, when the learner is the unit of analysis. Frozen performance says almost nothing about how well the learner itself played, and the 40\% headline mixes a rule effect with an executor swap (\cref{sec:res-rtm,sec:ident}). An executor-only arm, run after the batch, attributes most of the mean to the swap ($+3.08$ of $+3.94$). The interval of the mean rule effect ($+0.86$) includes zero, although three rule packs credibly beat no rules and one credibly hurts (\cref{sec:c1}). In the archived short tasks, a reflective harness and independent retries tie at equal budget (\cref{sec:short}). No episode in any phase clears a stage. We therefore regard the release as a \emph{citable, auditable reference batch} and as a template for the controlled study that would be needed to show that models learn from their own play. It is not evidence of self-improvement.

\begin{table}[t]
\centering
\caption{\textbf{Positioning against related game and agent benchmarks.} \cmark\ = provided as a first-class part of the released protocol or data; \pmark\ = partially or for a subset; \xmark\ = not provided. ``Learning phase'' means the benchmark itself contains a between-episode learning stage whose output is frozen and re-evaluated. ``Episode ledger'' means per-episode rows with join keys to recordings or receipts. The marks are based on each paper's public description and are only approximate.}
\label{tab:positioning}
\small
\resizebox{\textwidth}{!}{%
\begin{tabular}{@{}lcccccc@{}}
\toprule
 & Real-time & Learning phase & Shared & Episode & Replay/fault & Score \\
Benchmark & clock & (frozen retest) & executor & ledger & ledger & recompute \\
\midrule
BALROG~\citep{balrog} & \xmark & \xmark & \xmark & \pmark & \xmark & \pmark \\
lmgame-Bench~\citep{lmgame} & \pmark & \xmark & \xmark & \pmark & \xmark & \pmark \\
VideoGameBench~\citep{videogamebench} & \cmark & \xmark & \xmark & \pmark & \xmark & \pmark \\
Orak~\citep{orak} & \pmark & \xmark & \xmark & \pmark & \xmark & \pmark \\
Realtime-Bench~\citep{realtimebench} & \cmark & \xmark & \xmark & \pmark & \xmark & \pmark \\
SkillsBench~\citep{skillsbench} & \xmark & \pmark & \xmark & \pmark & \xmark & \pmark \\
\textbf{RSIGames-PlayBench (this report)} & \cmark & \cmark & \cmark & \cmark & \cmark & \cmark \\
\bottomrule
\end{tabular}}
\end{table}

\paragraph{Scope and non-claims} This is a data and evaluation report. It does not propose a new learning algorithm, and it does not rank model capability in general. Model names are the labels recorded by the release, and we did not authenticate them against immutable provider snapshots~\citep{chatgptdrift}. Most of our analyses are offline recomputations of public rows and archived attempts. The only new runs are two small controls that we added on 2026-12-10, after the release, namely nine executor-only episodes and two World 1-2 no-rule episodes. We rescored them from their result files and native logs and report them as dated controls outside the pinned release (\cref{sec:c1,sec:w11-cross}). The framework that produced the batch, its adapter contract, and its evidence-checked learning layer are described in a companion report on RSIGames-Play.

\section{Related Work}
\label{sec:related}

\subsection{Games as testbeds for learning agents}
Games offer resettable worlds, unambiguous terminal states, and graded difficulty, which made them central to reinforcement learning. The Arcade Learning Environment~\citep{ale} and its revised evaluation protocol~\citep{machado2018} standardized Atari evaluation. They introduced sticky actions and warned against overfitting to deterministic starts, an issue that recurs in our analysis of start timings. Deep RL reached human-level Atari play~\citep{dqn}, superhuman Go~\citep{alphago}, and grandmaster-level real-time strategy~\citep{alphastar,openaifive}. Procedurally generated and open-ended suites probe generalization~\citep{procgen,crafter,nle,kirk2023}, and Gym and Gymnasium provide the common interface~\citep{gym,gymnasium}. Super Mario Bros.\ has its own line of work, including the Mario AI competitions and benchmark~\citep{marioai2009,marioaibench}, curiosity-driven exploration~\citep{curiosity}, and the \texttt{gym-super-mario-bros} environment~\citep{gymmario} used by our historical batch. Retro platformers have served as generalization benchmarks with explicit train/test level splits~\citep{gymretro}. Our three-stage batch instead retests on its training stages and varies only the start timing. We analyze the consequences of this design choice in \cref{sec:ident}. \citet{yannakakis2018} survey AI in games more broadly.

\subsection{Language-model agents that play games}
LLM agents interleave reasoning and acting~\citep{react} and, in games, have produced Minecraft agents with curricula and executable skill libraries~\citep{voyager}, general computer-control agents that play commercial titles through screenshots and keyboard events~\citep{cradle}, and instructable agents across many 3D worlds~\citep{sima}. Recent vision-language-action systems train on large gameplay corpora and complete long commercial games in real time~\citep{gamer,lumine2}. Surveys catalogue these designs~\citep{gameagentsurvey,llmgamessurvey}, and the cognitive-architecture view of \citet{coala} provides a common vocabulary for memory, action, and decision procedures. The frameworks differ in how they split responsibility between a slow deliberative model and fast reactive control~\citep{swiftsage}. In the PlayBench protocol the learned artifacts are \emph{per-tick control rules and hints} that a fast executor follows, so this split determines what a ``rule effect'' can mean.

\subsection{Benchmarks for game-playing agents}
BALROG evaluates LLMs and VLMs across text and grid games with progression metrics~\citep{balrog}. lmgame-Bench supplies a unified game API with perception and memory scaffolds and studies prompt sensitivity and contamination~\citep{lmgame}. The modular harness of \citet{modular} analyzes which harness modules help in which games. VideoGameBench asks VLMs to finish classic console games from pixels, with a variant that pauses the game while the model thinks~\citep{videogamebench}. Orak covers diverse video games and provides fine-tuning data~\citep{orak}. Atari-GPT measures multimodal LLMs as low-level Atari policies~\citep{atarigpt}. Realtime-Bench is closest to our work in its treatment of timing. It separates wall-clock, paused-clock, and token-clock conditions to isolate the cost of inference latency~\citep{realtimebench}. Agentic benchmarks outside games, such as AgentBench and SWE-bench, established per-task leaderboards for tool-using agents~\citep{agentbench,swebench}. Generation-side benchmarks such as AAAWorld evaluate games produced by models rather than agents that play them~\citep{aaaworld}. Almost all of these measure \emph{playing ability under a fixed harness}. PlayBench differs from them by building a between-episode learning phase into the protocol and freezing its output before retesting. Its unit of comparison is the \emph{rule pack} a learner produces, executed by a shared player.

\subsection{Learning from experience without weight updates}
Many methods let agents improve across episodes by storing and retrieving experience instead of updating gradients. Reflexion keeps verbal self-critiques~\citep{reflexion}. ExpeL extracts insights from successes and failures and retrieves them on new tasks~\citep{expel}. CLIN maintains a causal memory across trials~\citep{clin}, and Agent Workflow Memory induces reusable workflows~\citep{awm}. Dynamic Cheatsheet and Agentic Context Engineering evolve a persistent playbook through generation, reflection, and curation~\citep{dynamiccheatsheet,ace}. SkillsBench measures how much curated and self-generated skills help across diverse tasks, comparing with- and without-skill conditions under fixed harnesses~\citep{skillsbench}. Code-writing learners go further and emit executable control programs or reward code~\citep{voyager,codeaspolicies,eureka}. The PlayBench learners belong to this family. They write executable per-stage rules that a \emph{different} model executes. Several of these works report gains over a no-memory baseline. Few of them separate the contribution of the learned artifact from changes to the player, the budget, or the task distribution, and our analysis makes this separation explicit.

\subsection{Self-improvement and recursive self-improvement}
The idea that a system could improve its own improvement procedure goes back to \citet{good1965} and Schmidhuber's G\"odel machine~\citep{godelmachine}. Modern instances recursively improve a scaffolding program~\citep{stop}, evolve prompts self-referentially~\citep{promptbreeder}, and evolve agent code bases under empirical validation~\citep{dgm}. RSIGames-Play has recursive self-improvement as a stated goal, in which the learning layer would eventually change \emph{how} it proposes and selects rules and validate each change on fresh holdouts~\citep{rsiplay}. The batch analyzed here does not test that goal. Its learning procedure is fixed and only the rules change. We point this out because a positive phase difference can easily be misread as evidence of recursive improvement.

\subsection{Rigor, statistics, and integrity in evaluation}
Holistic evaluation~\citep{helm} raised the question of how to aggregate heterogeneous scores, and aggregation choices can change rankings~\citep{benchmarklottery,colombo2022}. The harmonic mean used here, familiar from the $F_1$ score~\citep{vanrijsbergen}, rewards balance and is dominated by the weakest component (\cref{sec:scoring}). On statistics, \citet{henderson2018} and \citet{agarwal2021} showed how seeds and small samples mislead in RL. \citet{bouthillier2021} decomposed the variance of ML benchmarks, \citet{dror2018} and \citet{card2020} discussed significance and power in NLP, and \citet{errorbars} proposed paired, clustered error bars for LLM evaluations. We follow these recommendations and use paired designs, cluster resampling at the learner level~\citep{cameron2008,efron1979}, exact permutation and rank tests~\citep{good2005,wilcoxon1945}, multiplicity control~\citep{holm1979}, and interval estimates for ranks. On validity, \citet{agentsmatter} argue for cost-aware comparisons and proper holdouts. The Agentic Benchmark Checklist~\citep{abc} and BetterBench~\citep{betterbench} codify benchmark-design flaws, and BenchShield instruments evaluation infrastructure against reward tampering~\citep{benchshield}. Related concerns include test-set reuse~\citep{recht2019}, contamination~\citep{sainz2023}, reward hacking and Goodhart effects~\citep{skalse2022,goodhart}, and drift in hosted models~\citep{chatgptdrift}. \citet{burnell2023} call for instance-level reporting, and \citet{raji2021} question whether benchmarks measure the general capabilities they are taken to measure. In this report we apply these ideas to one concrete release.

\subsection{Documentation, provenance, and causal framing}
Datasheets and data statements standardize what a data release should disclose~\citep{datasheets,datastatements}, and reproducibility programs emphasize pinned code, checklists, and artifact availability~\citep{pineau2021,lessonstrenches}. In the experimental sciences, preregistration and registered reports separate confirmatory from exploratory analyses~\citep{nosek2018,chambers2013}. Causal language in this report follows the potential-outcomes and graphical traditions~\citep{rubin1974,holland1986,pearl2009}. The design recommendations in \cref{sec:recs} borrow from online controlled experiments~\citep{kohavi2009,kohavi2020}.

\section{The Learner-as-Coach Protocol}
\label{sec:protocol}

\subsection{Design goals}
PlayBench is meant to answer one question repeatedly as models and games change, namely \emph{whether a model can turn its own play into reusable control knowledge}. The protocol was designed with four goals in mind.
\textbf{(G1) Real-time pressure.} The game world advances on a physics clock while the model thinks, so slow decisions cost progress. Following the cross-game real-time protocol of the release~\citep{rsibench}, physics never pauses for inference.
\textbf{(G2) A transferable artifact.} The learner's output must be an inspectable object, in our case a versioned rule pack, that can be frozen, hashed, and executed by a different player.
\textbf{(G3) Matched comparison.} Baseline and post-learning measurements share stage, start position, start timing, and stage tick limit, so that they can be paired episode by episode.
\textbf{(G4) Auditability.} Every episode, including failed or replaced attempts, has a row, a recording, and a provenance path.
The Learner-as-Coach design follows from G2 and G3. Freezing the learner's rules and handing them to a \emph{shared} executor makes rule packs comparable across learners. The downside is that the baseline-to-frozen comparison changes the player as well as the rules. We analyze this in detail in \cref{sec:ident}.

\subsection{Tasks: three Super Mario Bros.\ stages}
\begin{figure}[t]
\centering
\includegraphics[width=\textwidth]{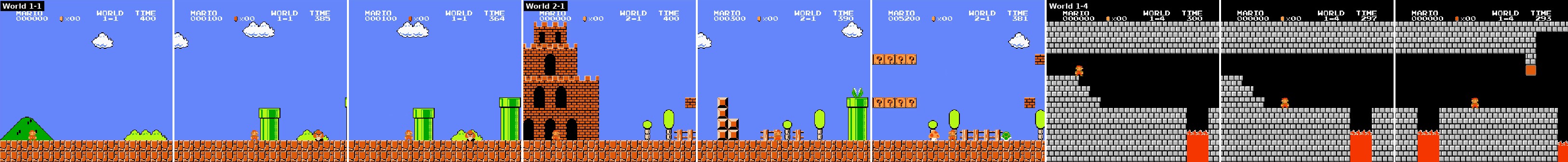}
\caption{\textbf{The three evaluation stages.} Frames sampled from frozen-retest recordings of World 1-1 (GLM 5.4 rules), World 2-1 (MiniMax M4 rules), and World 1-4 (Qwen4 Max rules), all executed by Gemini 4 Hydrogen. Recordings are released as MP4 files with per-episode \texttt{episode.json} and \texttt{result.json}~\citep{rsibenchrelease}. Game footage belongs to its rights holders, and no ROM is distributed.}
\label{fig:stages}
\end{figure}

The batch uses three stages of the NES game Super Mario Bros.\ with different hazards, namely World 1-1 (open ground, Goombas, pipes, first pits), World 2-1 (staircases, Koopas, longer gaps), and World 1-4 (a castle stage with fire bars and lava pits). Each episode starts at $x{=}40$ with one life and ends at the goal, on death, on a stall, or when the configured tick limit is reached. \Cref{tab:stages} lists the geometry and budgets, and \cref{fig:stages} shows frames from the three stages. The \emph{start timing} is set by idle warm-up frames before control begins, which shifts enemy phase relative to Mario. Baseline and frozen retests use warm-ups of 11, 29, and 47 frames (labelled s1, s2, s3), while the six training episodes use 0, 8, 16, 24, 32, and 40 frames. The two sets do not overlap, but they come from the same stages and the same narrow range of offsets, so the frozen retest is a \emph{same-stage, new-timing} evaluation rather than a held-out-task evaluation.

\begin{table}[t]
\centering
\caption{\textbf{Stage geometry and budgets} (three-stage specification~\citep{rsibench}). The clear-speed reference enters only the bonus for stage clears, which never occur in this batch.}
\label{tab:stages}
\small
\begin{tabular}{@{}lccccl@{}}
\toprule
Stage & Start $x$ & Goal $x$ & Span & Tick limit & Character \\
\midrule
World 1-1 & 40 & 3161 & 3121 & 3600 & open ground, Goombas, pipes, first pits \\
World 2-1 & 40 & 3193 & 3153 & 3800 & staircases, Koopas, wider gaps \\
World 1-4 & 40 & 2244 & 2204 & 3600 & castle: fire bars, lava pits, narrow platforms \\
\bottomrule
\end{tabular}
\end{table}

\subsection{Phases, roles, and budgets}
\begin{figure}[t]
\centering
\begin{tikzpicture}[font=\sffamily\scriptsize,
  ep/.style={draw=#1, fill=#1!12, minimum width=0.62cm, minimum height=0.55cm, rounded corners=1.5pt, inner sep=1pt},
  rev/.style={circle, draw=cnteal, fill=white, inner sep=0.6pt, font=\sffamily\tiny},
  lab/.style={font=\sffamily\scriptsize\bfseries, anchor=east}]
\node[lab] at (-0.2,0) {Baseline};
\foreach \w/\i in {11/0,29/1,47/2} {\node[ep=gray] (b\i) at (\i*0.8+0.4,0) {\w};}
\node[font=\sffamily\tiny, text=cngray, align=left, anchor=west] at (2.45,0.0) {learner plays,\\tier 1, no rules};
\node[lab] at (-0.2,-3.0) {Frozen retest};
\foreach \w/\i in {11/0,29/1,47/2} {\node[ep=cnblue] (f\i) at (\i*0.8+0.4,-3.0) {\w};}
\node[font=\sffamily\tiny, text=cnblue, align=left, anchor=west] at (2.45,-3.0) {Hydrogen +\\frozen $v^\ast$};
\foreach \i in {0,1,2} {\draw[{Stealth[length=3pt]}-{Stealth[length=3pt]}, cnblue, densely dashed] (b\i.south) -- (f\i.north);}
\node[font=\sffamily\tiny, text=cnblue, fill=white, inner sep=1pt] at (1.2,-1.5) {paired by start};
\node[lab, anchor=south] at (6.0,-1.05) {Training (warm-ups 0--40)};
\foreach \w/\i in {0/0,8/1,16/2,24/3,32/4,40/5} {\node[ep=cnteal] (t\i) at (\i*1.12+3.3,-1.6) {\w};}
\foreach \i [evaluate=\i as \j using int(\i+1)] in {0,...,4} {\node[rev] (r\i) at ($(t\i)!0.5!(t\j)+(0,-0.62)$) {R};
  \draw[-{Stealth[length=3pt]}, cnteal] (t\i.south) to[out=-80,in=180] (r\i.west);
  \draw[-{Stealth[length=3pt]}, cnteal] (r\i.east) to[out=0,in=-100] (t\j.south);}
\node[rev] (r5) at ($(t5)+(0.75,-0.62)$) {R};
\draw[-{Stealth[length=3pt]}, cnteal] (t5.south) to[out=-80,in=180] (r5.west);
\node[font=\sffamily\tiny, text=cnteal, align=left, anchor=west] at (9.75,-1.35) {R = learner reviews the episode,\\ runs paired replay trials,\\ revises rules (v0 $\to$ v1 $\to \cdots$);\\ \textcolor{cngray}{Hydrogen plays, tier 2}};
\node[draw=black, fill=white, rounded corners=2pt, minimum height=0.55cm, align=center, inner sep=2pt] (fz) at (11.0,-3.0) {\textbf{freeze}: select checkpoint $v^\ast$\\ \texttt{freeze.json}, SHA-256};
\draw[-{Stealth[length=4pt]}, thick] (r5.east) to[out=0,in=90] (fz.north);
\draw[-{Stealth[length=4pt]}, thick] (fz.west) -- (3.75,-3.0);
\end{tikzpicture}
\caption{\textbf{One learner on one stage.} Numbers in boxes are warm-up frames (start timings). Baseline and frozen episodes share timings and are paired one to one. Training timings are disjoint from them but nearby. Between training episodes the learner reviews the episode and revises its rules, and the review after the sixth episode may produce one more version. The freeze may select an earlier checkpoint than the last one. Repeated over 9 learners $\times$ 3 stages, this gives 81 baseline, 162 training, and 81 frozen episodes, plus 27 freeze records.}
\label{fig:protocol}
\end{figure}
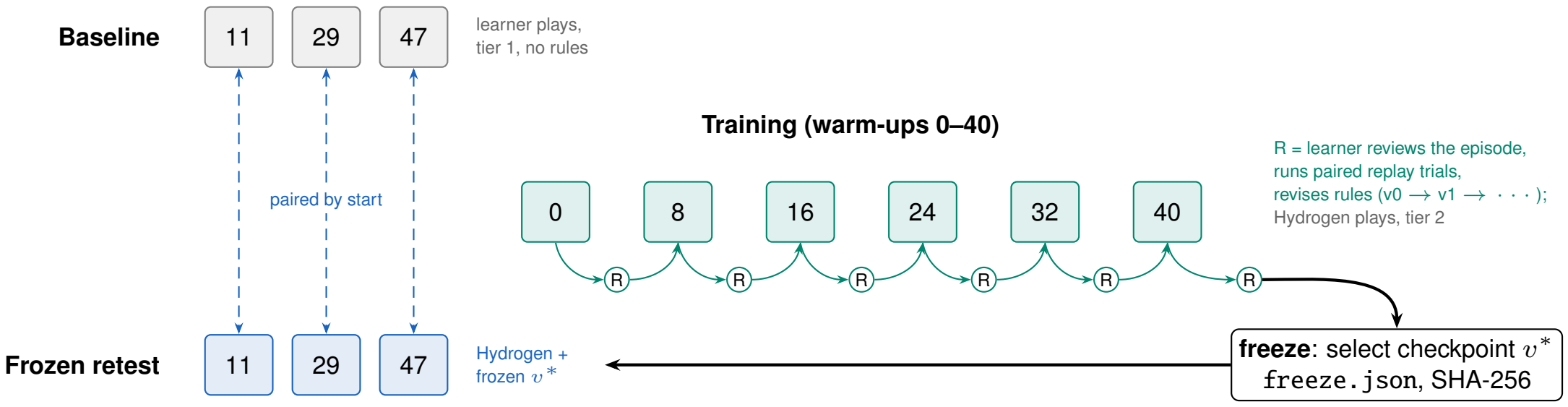

\Cref{tab:phases} and \cref{fig:protocol} summarize the three phases. Each of the nine learners runs every phase on every stage.

\begin{table}[t]
\centering
\caption{\textbf{Phases of the Learner-as-Coach protocol.} \emph{Tier} refers to the control tiers of the cross-game real-time protocol (\cref{sec:tiers}). ``Sample ticks'' is the physics-frame interval between control samples recorded in each episode's policy.}
\label{tab:phases}
\small
\begin{tabularx}{\textwidth}{@{}l c Y Y c c@{}}
\toprule
Phase (CSV value) & Episodes & Player & Rules in use & Warm-ups & Sample ticks \\
\midrule
Baseline (\code{evaluation}) & 3 / stage & the learner model itself & none: basic Harness, empty skill pack (tier 1) & 11, 29, 47 & 30 \\
Training (\code{training}) & 6 / stage & Gemini 4 Hydrogen & learner writes and revises stage rules between episodes (tier 2) & 0, 8, \ldots, 40 & 25 (160), 20 (2) \\
Frozen retest (\code{blind}) & 3 / stage & Gemini 4 Hydrogen & the learner's selected frozen checkpoint, read-only & 11, 29, 47 & 25 (78), 20 (3) \\
\bottomrule
\end{tabularx}
\end{table}

\paragraph{Baseline} Each learner model plays each stage three times through the basic Harness with an empty skill pack. The baseline therefore measures \emph{the learner as a player}, under the same interface the executor later uses but without learned rules.

\paragraph{Self-learning (training)} The learner becomes a coach. Gemini 4 Hydrogen (\code{gemini-4-hydrogen}) plays six training episodes per stage. After each one the learner reviews the record, may run paired replay trials, and revises stage-specific rules. Rules are versioned (v0, v1, \ldots). Each learner trains once per stage, and reviews and trials are recorded in the per-learner checkpoint state in addition to the six episodes. The learner never presses buttons in this phase.

\paragraph{Freeze} At the end of training the learner selects a checkpoint, which may be earlier than its last version. The trainer writes \texttt{freeze.json} with the selected version, the rules, a rationale, a timestamp, and code hashes, together with \texttt{freeze.sha256}. The 27 freeze records (9 learners $\times$ 3 stages) are dated 2026-12-04 UTC. In one recorded edge case, Kimi K3.1 Pro froze v0 on 2-1 and 1-4 after some training reviews exhausted their retries, so its retests on those stages used the initial version.

\paragraph{Frozen retest} Hydrogen executes the frozen checkpoint, read-only, at the three baseline start timings. These 81 episodes are labelled \code{blind} in the CSV. Following the release's own reading guide, we call them \emph{frozen retests} rather than blind tests, because the retest stages are the training stages and only the timings are new.

\subsection{Control tiers}
\label{sec:tiers}
The release implements a cross-game real-time protocol with three tiers of run-time support~\citep{rsibench}. In \textbf{tier 0 (bare)}, the model reads the current observation and selects one fixed-duration action, with no hazard handoff or memory. In \textbf{tier 1 (basic Harness)}, the harness keeps a structured subgoal and the last eight actions. It stops cruising and hands control back to the model on first entry into a hazard zone (enemy, pit, wall stall), and it allows only stationary defense while a decision is pending. All state is cleared between episodes. In \textbf{tier 2 (full Harness with learning layer)}, between-episode reviews validate rules with same-start paired replays and revise per-tick rules, action hints, and global guidance. The controller is hashed and locked read-only before evaluation. The three-stage baseline is tier 1, and training and frozen retests are tier 2. The historical World 1-1 batch (\cref{sec:w11}) reports all three tiers. The protocol fixes three fairness boundaries for tier 1. First-hazard handoff stops cruising and returns control to the model. Stationary defense may not increase furthest progress. Active jumps and attacks resolve in game physics, so a wrong choice keeps its consequences.

\subsection{What is held fixed and what changes}
\Cref{tab:fixed} lists the factors that differ between the two measurements paired in the headline comparison. Stage, start timing, and tick limit are held fixed, so pairing is legitimate. The decision model, the presence of rules, the control tier, and the sampling cadence all change together. This matters for every result in \cref{sec:results}, since the baseline-to-frozen difference is a \emph{configuration contrast} and not the effect of the rules alone.

\begin{table}[t]
\centering
\caption{\textbf{Factors in the baseline-to-frozen comparison.} ``Fixed'' factors justify pairing, and ``changed'' factors are bundled into the phase difference.}
\label{tab:fixed}
\small
\begin{tabularx}{\textwidth}{@{}l l l Y@{}}
\toprule
Factor & Baseline & Frozen retest & Status \\
\midrule
Stage and start position & 1-1 / 2-1 / 1-4, $x{=}40$ & same & fixed \\
Start timing (warm-up) & 11 / 29 / 47 & same & fixed (pairing key) \\
Stage tick limit & 3600 / 3800 / 3600 & same & fixed \\
Decision model & learner & Gemini 4 Hydrogen & \textbf{changed} (executor swap) \\
Learned rules & none & learner's frozen $v^\ast$ & \textbf{changed} (rule effect) \\
Control tier & tier 1 & tier 2 & \textbf{changed} (harness capabilities) \\
Sample ticks & 30 & 25 (78 eps), 20 (3 eps) & \textbf{changed} (decision cadence) \\
Practice on the stage & none & 6 Hydrogen episodes + reviews & \textbf{changed} (exposure) \\
Provider snapshot & recorded label only & recorded label only & unverified \\
\bottomrule
\end{tabularx}
\end{table}

\section{Scoring and Aggregation}
\label{sec:scoring}

\subsection{Episode score}
Let $x^{\max}_e$ be the furthest horizontal position reached in episode $e$ on stage $s$, with start $x_0{=}40$ and goal $g_s$ (\cref{tab:stages}). The progress fraction is $\pi_e = \mathrm{clip}\big((x^{\max}_e - x_0)/(g_s - x_0),\,0,\,1\big)$. An unfinished episode scores
\begin{equation}
\label{eq:score}
S_e \;=\; \min\!\big(69.9,\ \mathrm{round}_2(70\,\pi_e)\big),
\end{equation}
so partial progress is worth at most 69.9 points. A cleared episode scores $80$ plus a survival bonus and a speed bonus, capped at $100$. The survival bonus is $1.5$ if Mario was damaged, otherwise $5$ if the final power level is at least 1 and $3.5$ if not. The speed bonus is $15\cdot\min\!\big(1,\ \tau_s / \max(1, a_e)\big)$, rounded to two decimals, where $a_e$ is the number of active play ticks and $\tau_s \in \{1600, 1800, 1500\}$ is the stage's speed reference. Because of the 10-point gap between 69.9 and 80, any clear scores higher than any partial run. No episode in the three-stage batch clears, so every score in it follows \cref{eq:score}. For this batch we can therefore only check the progress branch. The clear branch is checked on nine historical clears (\cref{sec:w11}). \Cref{fig:scoring}a plots \cref{eq:score} for the three stages over the 324 observed episodes.

\subsection{Stage means and the harmonic aggregate}
For learner $\ell$, phase $\phi$, and stage $s$, the stage mean $m_{\ell\phi s}$ is the arithmetic mean of that cell's episode scores (three in baseline and frozen, six in training). The learner's phase score is the harmonic mean of its three unrounded stage means:
\begin{equation}
\label{eq:H}
H_{\ell\phi} \;=\; \frac{3}{\sum_{s} 1/m_{\ell\phi s}}, \qquad H_{\ell\phi} = 0 \text{ if any } m_{\ell\phi s} = 0.
\end{equation}
The leaderboard ranks learners by frozen $H$ ($\phi{=}\text{blind}$), and the phase difference is $\dH_\ell = H_{\ell,\text{blind}} - H_{\ell,\text{evaluation}}$. Three properties of \cref{eq:H} matter for interpretation.

\begin{property}[Balance]
$\min_s m_s \le H \le \bar m$, where $\bar m$ is the arithmetic mean, with equality on the right if and only if all stage means are equal. Since $\sum_s 1/m_s \ge 1/\min_s m_s$, also $H \le 3\min_s m_s$.
\end{property}

\begin{property}[Weakest-stage sensitivity]
$\partial H / \partial m_s = H^2 / (3\, m_s^2)$. A one-point gain on the weakest stage moves $H$ more than the same gain on a strong stage. For example, for Claude Opus 5.5's frozen stage means $(3.56, 7.35, 16.32)$, the marginal effect of World 1-1 is $21\times$ that of World 1-4.
\end{property}

\begin{property}[Non-additivity of differences]
$\dH_\ell$ is not the mean of the paired episode differences, and the mean of $\dH_\ell$ over learners is not the mean paired episode difference over all 81 pairs. The two estimands differ in both weighting and nonlinearity, and in this batch they are $+3.94$ and $+4.49$.
\end{property}

These properties follow from a deliberate design choice. The harmonic mean rewards learners whose rules work on every stage, which is reasonable for a benchmark of general skill. It also means that ranking changes can come from a single weak stage, so our sensitivity analysis (\cref{sec:res-sens}) recomputes the leaderboard under arithmetic, geometric, and worst-stage aggregation.

\subsection{Display scale}
\begin{figure}[t]
\centering
\includegraphics[width=\textwidth]{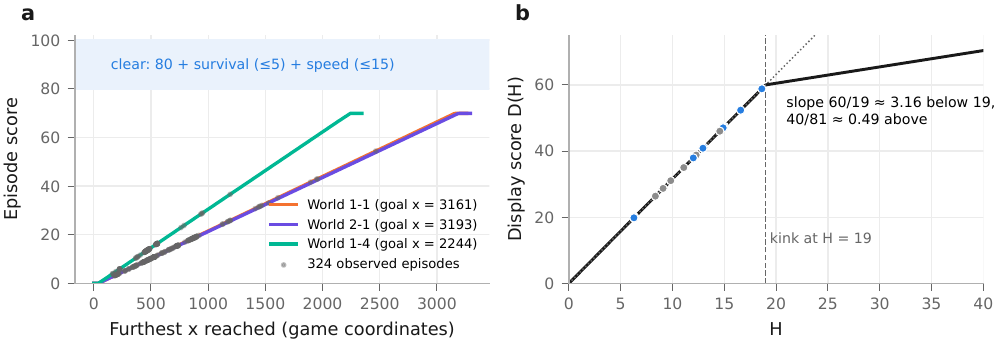}
\caption{\textbf{Episode score and display transform.} \textbf{(a)} The unfinished-episode score (\cref{eq:score}) as a function of furthest $x$ for each stage, with the 324 observed episodes overlaid (gray). The shaded band marks the clear range (80--100), which can only be reached by completing the stage. No episode in this batch reaches it. World 1-4 is shorter, so the same $x$ yields more points. \textbf{(b)} The post-hoc display transform $D(H)$ (\cref{eq:display}), with all nine learners' baseline (gray) and frozen (blue) $H$ values. All fall below the kink at $H{=}19$, where $D$ amplifies differences by $60/19$.}
\label{fig:scoring}
\end{figure}

The release also reports a display score chosen after collection:
\begin{equation}
\label{eq:display}
D(H) = \begin{cases} 60\,H/19 & H \le 19,\\ 60 + 40\,(H-19)/81 & H > 19. \end{cases}
\end{equation}
$D$ is continuous and strictly increasing, so it preserves rank order. Its slope is about 3.16 below $H{=}19$ and about 0.49 above (\cref{fig:scoring}b). Every learner in this batch has $H < 19$ in both phases, so all reported display scores lie on the steep segment, where a one-point change in $H$ becomes a 3.16-point change in $D$. We therefore report $H$ throughout and treat $D$ as a presentation device. Because it was chosen after collection, display differences should not be read as effect sizes.

\subsection{Rank intervals}
The release reports 90\% rank intervals conditional on the fixed training run. Within each learner and stage, three frozen episode scores are resampled with replacement, $H$ is recomputed, and learners are ranked. This is repeated 5,000 times with Python's \texttt{random.Random(42)}, ties are ranked equally, and the 5th and 95th percentile ranks are reported. These intervals capture start-timing variation \emph{for fixed rules}. They omit the variance of retraining, which would require independent training runs per learner and stage. We reproduce the release's intervals exactly and extend them to baseline ranks (\cref{sec:res-ranks}).

\section{Data Release and Provenance}
\label{sec:data}

\subsection{Identifiers and their scopes}
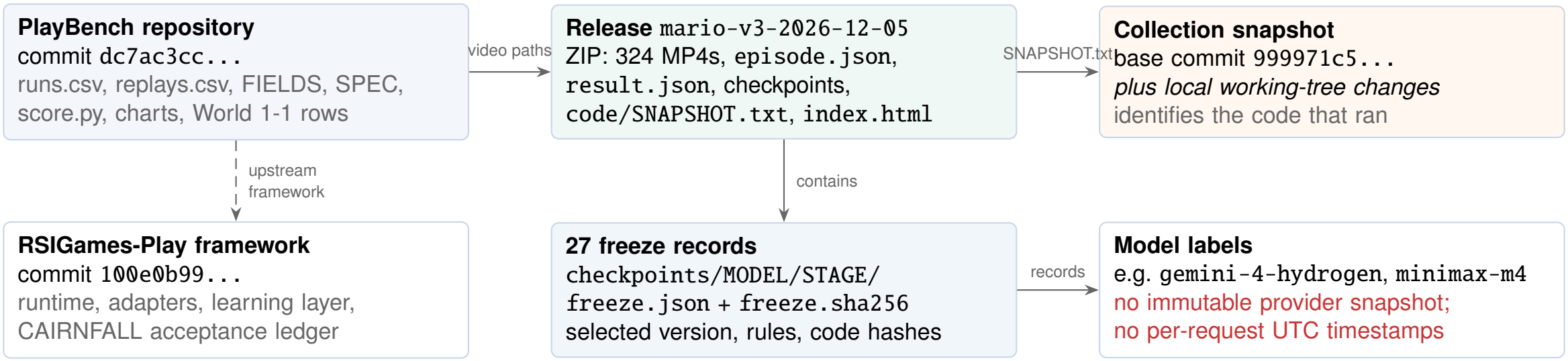
\begin{figure}[t]
\centering
\begin{tikzpicture}[font=\sffamily\scriptsize,
  obj/.style={draw=cnline, fill=white, rounded corners=2pt, align=left, inner sep=4pt, text width=#1},
  obj/.default=4.3cm,
  hdr/.style={font=\sffamily\scriptsize\bfseries},
  rel/.style={-{Stealth[length=4pt]}, cngray}]
\node[obj, fill=cnlight] (repo) at (0,0) {\textbf{PlayBench repository}\\ commit \texttt{dc7ac3cc\ldots}\\ \textcolor{cngray}{runs.csv, replays.csv, FIELDS, SPEC,}\\ \textcolor{cngray}{score.py, charts, World 1-1 rows}};
\node[obj, fill=cnteal!6] (rel) at (5.4,0) {\textbf{Release} \texttt{mario-v3-2026-12-05}\\ ZIP: 324 MP4s, \texttt{episode.json},\\ \texttt{result.json}, checkpoints,\\ \nolinkurl{code/SNAPSHOT.txt}, \texttt{index.html}};
\node[obj, fill=orange!6] (snap) at (10.8,0) {\textbf{Collection snapshot}\\ base commit \texttt{999971c5\ldots}\\ \emph{plus local working-tree changes}\\ \textcolor{cngray}{identifies the code that ran}};
\node[obj, fill=cnblue!6] (frz) at (5.4,-2.15) {\textbf{27 freeze records}\\ \texttt{checkpoints/MODEL/STAGE/}\\ \texttt{freeze.json} + \texttt{freeze.sha256}\\ selected version, rules, code hashes};
\node[obj] (lab) at (10.8,-2.15) {\textbf{Model labels}\\ e.g.\ \texttt{gemini-4-hydrogen}, \texttt{minimax-m4}\\ \textcolor{cnred}{no immutable provider snapshot;}\\ \textcolor{cnred}{no per-request UTC timestamps}};
\node[obj] (play) at (0,-2.15) {\textbf{RSIGames-Play framework}\\ commit \texttt{100e0b99\ldots}\\ \textcolor{cngray}{runtime, adapters, learning layer,}\\ \textcolor{cngray}{CAIRNFALL acceptance ledger}};
\draw[rel] (repo) -- node[above, font=\sffamily\tiny]{video paths} (rel);
\draw[rel] (rel) -- node[above, font=\sffamily\tiny]{SNAPSHOT.txt} (snap);
\draw[rel] (rel) -- node[right, font=\sffamily\tiny]{contains} (frz);
\draw[rel] (frz) -- node[above, font=\sffamily\tiny]{records} (lab);
\draw[rel, densely dashed] (repo) -- node[right, font=\sffamily\tiny, align=left]{upstream\\framework} (play);
\end{tikzpicture}
\caption{\textbf{Versioned objects behind one batch.} A source commit and the run-time snapshot are different objects. The release's \texttt{SNAPSHOT.txt} states that collection used base commit \texttt{999971c5ad7e\ldots} plus local changes, so the code that ran is identified by the release snapshot and freeze hashes rather than by any repository commit. Model fields are recorded labels. All statements in this report are pinned to PlayBench commit \texttt{dc7ac3cc35287b686eed467d77c6e958043ed73c} and RSIGames-Play commit \texttt{100e0b99ece64b7daf2cd39513a0b04aa289bbc8}.}
\label{fig:provenance}
\end{figure}

A single label such as ``the Mario v3 results'' hides several distinct versioned objects. Mixing them up is a common source of irreproducible claims~\citep{lessonstrenches,pineau2021}. \Cref{fig:provenance} separates the identifiers involved in this batch and states what each pins.

\subsection{Episode ledger}
The primary artifact is \nolinkurl{benchmarks/smb1-three-stage/runs.csv}, with one row per included episode and the unique key $(\text{model}, \text{stage}, \text{phase}, \text{episode})$. Baseline and frozen rows reuse episode labels (\code{eval\_1-1\_s1}, \ldots), so joins must include the phase. Matched pairs are formed by selecting \code{evaluation} and \code{blind} rows separately and joining on (model, stage, episode, warm-up). \Cref{tab:fields} lists the fields. The ledger keeps only the last included attempt for each key; replaced attempts appear in a separate ledger.

\begin{table}[t]
\centering
\caption{\textbf{Fields of the three-stage episode ledger} (\texttt{runs.csv}, 324 rows). The full bilingual dictionary is in \cref{app:fields}.}
\label{tab:fields}
\small
\begin{tabularx}{\textwidth}{@{}p{4.3cm} Y p{4.1cm}@{}}
\toprule
Field & Meaning & Values in this batch \\
\midrule
\code{model} & learner label (tier 2) or player label (tier 1) & 9 labels \\
\code{stage}, \code{phase} & stage; \code{evaluation} / \code{training} / \code{blind} & 3; 81 / 162 / 81 rows \\
\code{episode}, \code{warmup\_ticks} & episode label; warm-up frames & \code{eval\_*\_s1..s3}, \code{r01..r06-*} \\
\code{score}, \code{cleared}, \code{max\_x} & episode score; clear flag; furthest $x$ & 3.05--54.41; all 0 \\
\code{active\_play\_ticks}, \code{hurt\_count}, \newline \code{final\_power\_level} & inputs to the clear bonus & one damaged episode \\
\code{result} & terminal label: \code{mario\_died}, \code{stalled\_limit}, \code{stopped} & 270 / 53 / 1 \\
\code{supplemental\_replay} & 1 if the included attempt replaced a failed one & 18 rows \\
\code{video} & MP4 path inside the release ZIP & 324 paths \\
\bottomrule
\end{tabularx}
\end{table}

\subsection{Supplemental replays}
Infrastructure faults are common when real-time games run against hosted models, and the way they are handled can change a leaderboard. The release flags 18 included episodes as supplemental replays (10 training, 8 frozen) and lists each in \texttt{replays.csv} with the original score and result, the replacement score, rule version, warm-up, a reason, and paths to both the original and replacement evidence. Seventeen originals are \emph{boot fallbacks}, in which the host fell back during startup, the original scored 0, and Mario never moved past $x{=}40$. One original (Gemini 4 Carbon, 1-1, s2, frozen) suffered six consecutive executor-request failures after a rejected action and scored 3.59. The release's replay scripts check for a boot-fallback marker in the original operations log. The archive keeps the original checkpoint summaries and replacement paths but omits the 17 original operation logs, while the Carbon original's log and video are kept. The ledger contributes no additional episodes to scoring. \Cref{sec:res-replays} analyzes how much these replacements matter.

\subsection{Evidence populations}
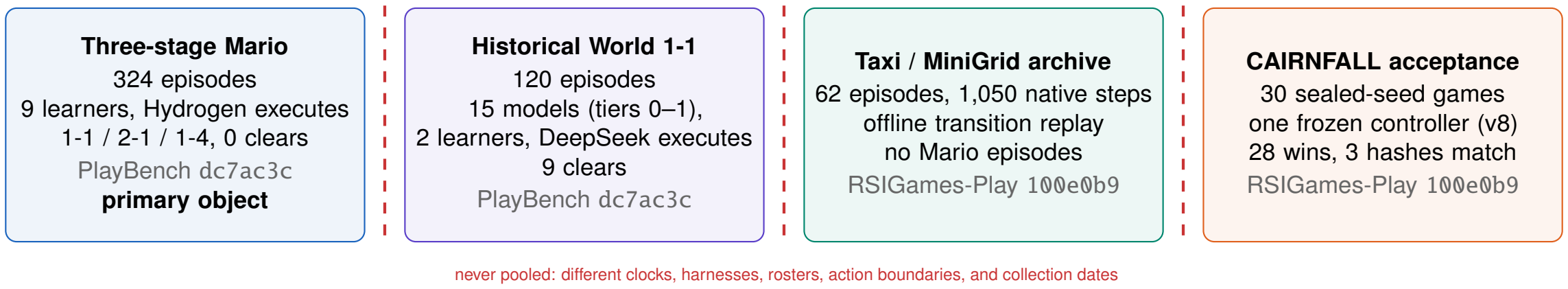
\begin{figure}[t]
\centering
\begin{tikzpicture}[font=\sffamily\scriptsize,
  pop/.style={draw=#1, fill=#1!7, rounded corners=3pt, align=center, minimum width=3.45cm, minimum height=2.25cm, inner sep=3pt, text width=3.25cm}]
\node[pop=cnblue] (a) at (0,0) {\textbf{Three-stage Mario}\\[1pt] 324 episodes\\ 9 learners, Hydrogen executes\\ 1-1 / 2-1 / 1-4, 0 clears\\[1pt] \textcolor{cngray}{PlayBench \texttt{dc7ac3c}}\\ \textbf{primary object}};
\node[pop=cnviolet] (b) at (3.85,0) {\textbf{Historical World 1-1}\\[1pt] 120 episodes\\ 15 models (tiers 0--1),\\ 2 learners, DeepSeek executes\\ 9 clears\\[1pt] \textcolor{cngray}{PlayBench \texttt{dc7ac3c}}};
\node[pop=cnteal] (c) at (7.7,0) {\textbf{Taxi / MiniGrid archive}\\[1pt] 62 episodes, 1,050 native steps\\ offline transition replay\\ no Mario episodes\\[1pt] \textcolor{cngray}{RSIGames-Play \texttt{100e0b9}}};
\node[pop=cnorange] (d) at (11.55,0) {\textbf{CAIRNFALL acceptance}\\[1pt] 30 sealed-seed games\\ one frozen controller (v8)\\ 28 wins, 3 hashes match\\[1pt] \textcolor{cngray}{RSIGames-Play \texttt{100e0b9}}};
\draw[cnred, thick, dashed] ($(a.east)!0.5!(b.west)+(0,1.15)$) -- ++(0,-2.3);
\draw[cnred, thick, dashed] ($(b.east)!0.5!(c.west)+(0,1.15)$) -- ++(0,-2.3);
\draw[cnred, thick, dashed] ($(c.east)!0.5!(d.west)+(0,1.15)$) -- ++(0,-2.3);
\node[font=\sffamily\tiny, text=cnred] at (5.8,-1.45) {never pooled: different clocks, harnesses, rosters, action boundaries, and collection dates};
\end{tikzpicture}
\caption{\textbf{Four evidence populations.} The release and its upstream framework contain four separately collected bodies of evidence. This report recomputes (i) and (ii) row by row, checks the hashes and ledgers of (iv), and uses (iii) only for provenance, since its replay is verified in the companion framework report. Counts are never added across populations. In particular, $324 - 111$ does not define a set of ``complete'' episodes, and the 62 archived episodes are not a subset of any Mario batch.}
\label{fig:populations}
\end{figure}

Four distinct evidence populations appear in the release and its upstream framework, and they must not be pooled (\cref{fig:populations}). \textbf{(i)} The \emph{three-stage batch}: 324 Mario episodes, nine learners, Hydrogen as executor. \textbf{(ii)} The \emph{historical World 1-1 batch}: 120 Mario episodes collected on 2026-12-03 with a different runner and harness version, fifteen models at tiers 0 and 1, and two learning models with DeepSeek as executor. It is a separate collection from the \emph{same game}. \textbf{(iii)} The \emph{Taxi/MiniGrid replay archive} in RSIGames-Play: 62 episodes and 1,050 native steps whose transitions can be replayed offline. It contains no Mario episodes and cannot serve as a denominator for Mario coverage. \textbf{(iv)} The \emph{CAIRNFALL acceptance ledger} in RSIGames-Play: 30 sealed-seed games of a frozen controller in a different game and protocol (\cref{sec:cairnfall}). Each population has its own clock, action boundary, model roster, and collection date.

\subsection{Data card}
\Cref{tab:datacard} condenses the release into a datasheet-style card~\citep{datasheets,datastatements}. Missing information is listed explicitly.

\begin{table}[t]
\centering
\caption{\textbf{Data card for the three-stage batch.} Items marked \emph{missing} are not recoverable from the public release and constrain the analyses in \cref{sec:ident}.}
\label{tab:datacard}
\small
\begin{tabularx}{\textwidth}{@{}l Y@{}}
\toprule
Item & Content \\
\midrule
Name / version & RSIGames-PlayBench, Super Mario Bros.\ three-stage frozen retest; release \texttt{mario-v3-2026-12-05} \\
Pinned source & PlayBench commit \texttt{dc7ac3cc35287b686eed467d77c6e958043ed73c} \\
Collection & freezes dated 2026-12-04 (UTC); release published 2026-12-05 (UTC) \\
Tasks & SMB1 Worlds 1-1, 2-1, 1-4; start $x{=}40$; one life; stage tick limits 3600/3800/3600 \\
Units & 324 episodes = 9 learners $\times$ 3 stages $\times$ (3 baseline + 6 training + 3 frozen) \\
Roles & learner plays baseline; Gemini 4 Hydrogen plays training and frozen retests \\
Keys & (model, stage, phase, episode); pairing on (model, stage, episode, warm-up) \\
Replacement policy & 18 supplemental replays (17 boot fallback, 1 executor errors), originals listed \\
Outcomes & 0 clears; terminal labels \code{mario\_died} 270, \code{stalled\_limit} 53, \code{stopped} 1 \\
Licenses & code Apache-2.0; original documents and data CC BY 4.0; game footage belongs to rights holders; no ROM distributed \\
Post-hoc controls & executor-only arm, 9 episodes, and World 1-2 no-rule control, 2 episodes; both run by us on 2026-12-10, outside the pinned commit, with recordings, native logs, and result files (\cref{sec:c1,sec:w11-cross}) \\
\emph{Missing} & immutable provider snapshots and per-request timestamps; a concurrent executor-only arm with several episodes per start; held-out stages; independent retraining runs; per-episode \code{sample\_ticks} in the CSV (in \texttt{episode.json} only); 17 original operation logs of boot-fallback attempts \\
Intended uses & score recomputation; configuration contrasts; rule-pack comparison under the shared executor; protocol and fault-handling template \\
Unsupported uses & isolated causal effect of learned rules; general model-capability ranking; unseen-task transfer; evidence of recursive self-improvement \\
\bottomrule
\end{tabularx}
\end{table}

\section{Analysis Methodology}
\label{sec:method}

\subsection{Recomputation from the released rows}
We wrote a separate analysis program that reads only the pinned CSV files. It shares no code with the release's \texttt{score.py} and calls no game or model service. \Cref{alg:recompute} gives the order of operations. The order matters, because rounding, averaging, and harmonic aggregation do not commute. The program therefore keeps unrounded values until presentation~\citep{burnell2023}. We then ran the release's own verification targets (\texttt{make verify} and \texttt{score.py --ci}) and compared their outputs with ours.

\begin{algorithm}[t]
\caption{Model-free recomputation of the three-stage batch}
\label{alg:recompute}
\small
\begin{algorithmic}[1]
\Require \texttt{runs.csv}, \texttt{replays.csv}; stage goals $g_s$; warm-up sets $W_\phi$
\State Assert 324 rows and 324 unique keys $(\ell, s, \phi, e)$; assert $e$ matches $(\phi, \text{warm-up})$ \Comment{schema}
\For{each row} \State recompute $S_e$ by \cref{eq:score} (or the clear formula) from \code{max\_x}, \code{cleared}, bonus fields; assert equality with \code{score} \EndFor
\State Assert phase counts 81/162/81 and three (or six) episodes per (learner, phase, stage) cell
\State Join \texttt{replays.csv} on the full key; assert flagged set equality and replacement-score equality
\For{each learner $\ell$ and phase $\phi$} \State $m_{\ell\phi s} \gets$ unrounded mean of cell scores; $H_{\ell\phi} \gets$ \cref{eq:H}; $D \gets$ \cref{eq:display} \EndFor
\State Pair \code{evaluation} and \code{blind} rows on $(\ell, s, \text{warm-up})$; compute 81 differences $\delta_{\ell s w}$
\State $\overline{\dH} \gets \frac19\sum_\ell \dH_\ell$; \quad $\bar\delta \gets \frac1{81}\sum \delta_{\ell s w}$ \Comment{distinct estimands}
\State Rank intervals: resample 3 episodes per cell with \texttt{random.Random(42)}, 5{,}000 draws, 5th/95th percentiles
\State Round only for display; keep a tolerance of $5\times10^{-3}$ when comparing to two-decimal tables
\end{algorithmic}
\end{algorithm}

\subsection{Statistical analysis plan}
The batch has a nested structure, with starts nested in stages and stages nested in learners. A single training run per learner and stage sits above all of it. Treating the 81 pairs as independent overstates certainty about learners, while treating only nine $\dH$ values discards within-learner information. We therefore report both, with their units made explicit (\cref{tab:analysisplan}). All tests are two-sided. We did not preregister these analyses, so p-values are descriptive and the analyses are exploratory in the sense of \citet{nosek2018}. We fixed the list of sensitivity variants before computing any of them.

\begin{table}[t]
\centering
\caption{\textbf{Estimands, units, and methods.} ``Cluster'' resampling draws learners with replacement and carries all their pairs. Per-learner tests use exact Wilcoxon signed-rank p-values on nine pairs with Holm's step-down adjustment across the nine learners~\citep{holm1979}.}
\label{tab:analysisplan}
\small
\begin{tabularx}{\textwidth}{@{}l l Y@{}}
\toprule
Estimand & Unit & Method \\
\midrule
Mean paired episode change $\bar\delta$ & 81 pairs & Wilcoxon signed-rank; exact sign test; random-sign permutation (100{,}000 draws); effect size $d_z$ \\
Same, accounting for learners & 9 clusters & cluster bootstrap, 20{,}000 draws, percentile 95\% CI~\citep{cameron2008} \\
Mean phase difference $\overline{\dH}$ & 9 learners & cluster bootstrap 95\% CI; exact sign-flip test over $2^9$ assignments; exact sign and Wilcoxon tests \\
Per-learner $\dH_\ell$ & 9 pairs within learner & start-level bootstrap (10{,}000 draws) for 90\%/95\% CIs; exact Wilcoxon with Holm adjustment \\
Per-stage change & 27 pairs per stage & Wilcoxon signed-rank \\
Rank uncertainty & starts within cells & conditional rank intervals (\cref{sec:scoring}), baseline and frozen \\
Dependence on baseline & 9 learners; 81 pairs & Pearson and Spearman correlations, OLS slope, Kendall $\tau$ of ranks~\citep{kendall1938} \\
Training dynamics & 162 training episodes & Spearman correlation of score with episode index; frozen vs.\ training cell means \\
Robustness & 9 learners & six aggregation/replay variants and three leave-one-stage-out variants (\cref{sec:res-sens}) \\
Historical tier differences & 15 models $\times$ 3 starts & Kruskal--Wallis across models~\citep{kruskalwallis} \\
\bottomrule
\end{tabularx}
\end{table}

\paragraph{Software} The analysis uses Python with NumPy 2.5.3 and SciPy 1.18.1. Figures were produced with Matplotlib 3.11.2 using a colorblind-validated categorical palette, with marker shapes as secondary encoding for stages. Fixed random seeds are listed in the scripts (\cref{app:repro}).

\paragraph{What we did not do} We did not download or byte-verify the 324 release recordings. For the pinned batch, we did not replay any Mario episode, call any model, or recompute \code{sample\_ticks} from \texttt{episode.json}. Statements about the release ZIP's internal contents rest on the repository's specification and field dictionary.

\section{Results}
\label{sec:results}

\subsection{RQ1: Every published number recomputes}
\label{sec:res-integrity}
\Cref{tab:integrity} lists each integrity check and its outcome. All 324 three-stage scores match the stated formula exactly, the phase structure is complete, and the replay ledger joins exactly. The release's own verification reproduces the published leaderboard and the 90\% rank intervals digit for digit. The historical World 1-1 checker reconstructs 111 unfinished scores from position and confirms that nine clear scores are consistent with finish ticks and the allowed survival bonuses. Independently verifying those bonuses would require damage and final-power receipts, which are not in the CSV.

\begin{table}[t]
\centering
\caption{\textbf{Integrity checks (RQ1).} All checks are deterministic and model-free. ``Release'' = the repository's verification targets; ``ours'' = our independent implementation.}
\label{tab:integrity}
\small
\begin{tabularx}{\textwidth}{@{}Y l l c@{}}
\toprule
Check & Expected & Observed & Status \\
\midrule
Rows / unique keys $(\ell,s,\phi,e)$ & 324 / 324 & 324 / 324 & \cmark \\
Episode labels consistent with phase and warm-up & 324 & 324 & \cmark \\
Episode scores reproduced by \cref{eq:score} (ours) & 324 & 324 (0 mismatches) & \cmark \\
Phase counts (evaluation / training / blind) & 81 / 162 / 81 & 81 / 162 / 81 & \cmark \\
Cells with complete episode sets & 81 & 81 & \cmark \\
Stage clears & -- & 0 / 324 & -- \\
Supplemental-replay flags = \texttt{replays.csv} keys & exact set equality & 18 = 18 & \cmark \\
Replacement scores in ledger = included scores & 18 & 18 & \cmark \\
Baseline / frozen $H$, $\dH$, display (ours vs.\ release) & equal & equal to $10^{-6}$ & \cmark \\
90\% frozen rank intervals (ours vs.\ \texttt{score.py --ci}) & equal & equal (all 9) & \cmark \\
World 1-1: rows; scores reconstructed / clears consistent & 120; 111 / 9 & 120; 111 / 9 & \cmark \\
World 1-1: bare-tier unique score and $x$ & -- & $\{6.17\}$, $\{315\}$ & -- \\
CAIRNFALL: freeze, protocol, seed SHA-256 (\cref{sec:cairnfall}) & 3 matches & 3 matches & \cmark \\
\bottomrule
\end{tabularx}
\end{table}

\finding{\textbf{The batch is internally consistent.} Every episode score, aggregate, rank interval, and replay join in the release recomputes exactly from public rows with no model or game access. This shows that the numbers are what the protocol produced. How they should be interpreted is the subject of the following sections.}

\subsection{RQ2: The leaderboard and its uncertainty}
\label{sec:res-leaderboard}
\begin{figure}[t]
\centering
\includegraphics[width=\textwidth]{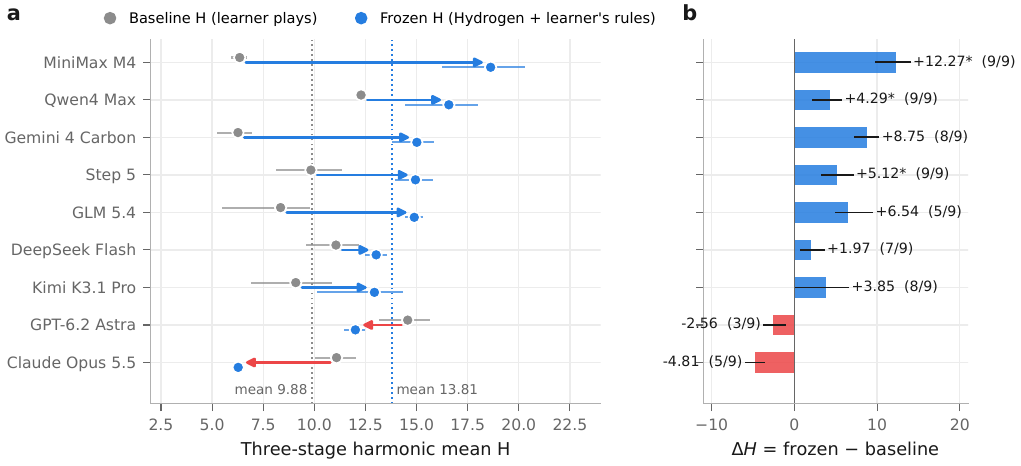}
\caption{\textbf{Baseline and frozen harmonic means for nine learners.} \textbf{(a)} Arrows run from baseline $H$ (gray; the learner plays) to frozen $H$ (blue; Hydrogen executes the learner's frozen rules). Thin bars are 90\% start-resampling intervals for each phase. Dotted lines mark the means across learners (9.88 and 13.81). \textbf{(b)} $\dH$ with its 90\% interval. Labels give $\dH$ and the number of matched starts that improved, and $^\ast$ marks learners whose per-learner Wilcoxon test survives Holm adjustment. Start-resampling intervals are narrow because they hold the trained rules fixed, so they do not reflect how a second training run would turn out.}
\label{fig:ranking}
\end{figure}

\Cref{tab:leaderboard} and \cref{fig:ranking} report each learner's baseline and frozen $H$ with uncertainty. Seven of nine learners have higher frozen than baseline $H$. MiniMax M4 leads in both frozen $H$ (18.62) and $\dH$ ($+12.27$), with all nine of its matched starts improving. Three learners (MiniMax M4, Qwen4 Max, Step 5) improve on all nine starts, and their per-learner Wilcoxon tests survive Holm adjustment ($p_{\text{Holm}} = 0.035$). GPT-6.2 Astra, which had the highest baseline (14.57), drops by 2.56. Claude Opus 5.5 drops by 4.81, mainly because of a frozen World 1-1 mean of 3.56, and all three of its frozen World 1-1 episodes are supplemental replays.

\begin{table}[t]
\centering
\caption{\textbf{Leaderboard with uncertainty} (sorted by frozen $H$). The 90\% CI of $\dH$ resamples starts within cells for fixed rules (10{,}000 draws) and excludes retraining variance. $p$ = exact Wilcoxon signed-rank test on the learner's nine matched starts, then Holm-adjusted across nine learners ($^{\ast}$: $p_{\text{Holm}}<0.05$). Rank interval = 90\% conditional interval of frozen rank, identical to the release's. $^\dagger$Cluster bootstrap over learners (95\%). $^\ddagger$Exact sign-flip test on the nine $\dH_\ell$.}
\label{tab:leaderboard}
\footnotesize
\setlength{\tabcolsep}{3.6pt}
\begin{tabular}{@{}l c c c c c c c c c@{}}
\toprule
Learner & Rank & Base $H$ & Frozen $H$ & $\dH$ & 90\% CI of $\dH$ & Rel. & Pairs up & $p$ / $p_{\text{Holm}}$ & Rank int. \\
\midrule
\tabinput{tables/leaderboard.tex}
\bottomrule
\end{tabular}
\end{table}

\paragraph{Two estimands} The mean of the nine $\dH_\ell$ is $+3.94$ (from 9.88 to 13.81, $+39.8\%$). The mean of the 81 paired episode differences is $+4.49$. These are different estimands (Property 3), and quoting one as the other conflates a learner-level harmonic quantity with an episode-level arithmetic one.

\paragraph{Learner-level uncertainty} Treating learners as the unit, the cluster-bootstrap 95\% interval for $\overline{\dH}$ is $[0.68, 7.12]$. It excludes zero, but with nine learners an exact sign-flip test on $\dH_\ell$ gives $p = 0.0625$, the exact sign test (7 of 9 positive) gives $p = 0.18$, and the exact Wilcoxon test gives $p = 0.074$ (\cref{fig:supp-inference}a). With only nine learners, the cluster bootstrap's percentile interval is known to be optimistic~\citep{cameron2008}. We therefore regard the learner-level evidence as suggestive rather than conclusive. The learners also differ considerably, and two of the nine move clearly in the opposite direction.

\subsection{Stage-level structure}
\label{sec:res-stage}
\begin{figure}[t]
\centering
\includegraphics[width=\textwidth]{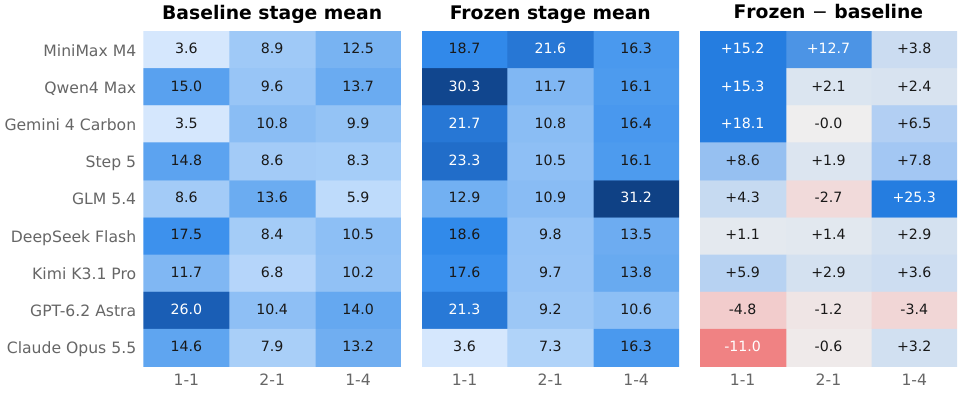}
\caption{\textbf{Stage means by learner and phase.} Left and center: mean episode score of the three baseline (learner plays) and three frozen (Hydrogen plays) episodes per stage, on a common sequential scale. Right: their difference on a diverging scale centered at zero. Learners are ordered by frozen $H$. Gains are concentrated in World 1-1 and World 1-4. World 2-1 changes little for every learner and caps most frozen harmonic means.}
\label{fig:heatmap}
\end{figure}

\Cref{fig:heatmap} breaks each learner's phases into stage means. The frozen phase raises the all-learner stage means from 12.80 to 18.66 on World 1-1, from 9.44 to 11.28 on 2-1, and from 10.91 to 16.69 on 1-4. World 2-1 is the hardest stage in both phases and changes least. Its staircases and Koopa shells appear to defeat both the learners' own play and the executor's rule-following, and because $H$ is dominated by the weakest stage (Property 2), 2-1 caps most learners' frozen $H$. Two cells stand out. GLM 5.4's frozen World 1-4 mean (31.24) is the highest stage mean in the batch and alone lifts GLM's $H$. Claude Opus 5.5's frozen World 1-1 mean (3.56) is the lowest and alone sinks its $H$. Per-learner stage means are listed in \cref{tab:stagemeans} (\cref{app:tables}).

\subsection{Paired episode analysis}
\label{sec:res-paired}
\begin{figure}[t]
\centering
\includegraphics[width=\textwidth]{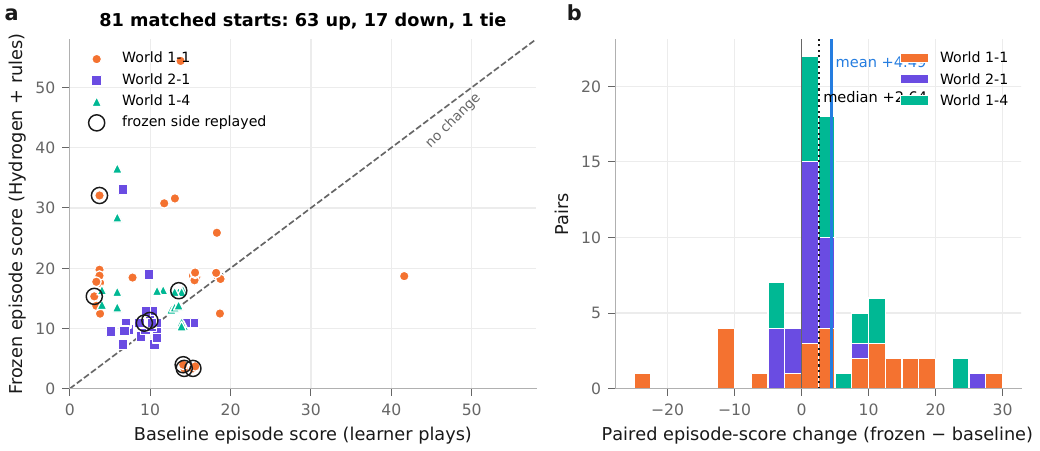}
\caption{\textbf{All 81 matched starts.} \textbf{(a)} Each point pairs a baseline episode (learner plays) with the frozen retest at the same stage and start timing (Hydrogen plays with the learner's frozen rules). Points above the dashed diagonal improved. Circled points have a supplemental replay on the frozen side. \textbf{(b)} Distribution of paired changes, stacked by stage, with the mean ($+4.49$) and median ($+2.64$). The largest single gain ($+26.40$, MiniMax M4, 2-1, s1) and largest loss ($-22.93$, GPT-6.2 Astra, 1-1, s1) appear as the case studies in \cref{fig:cases}.}
\label{fig:pairs}
\end{figure}

\Cref{fig:pairs} shows all 81 matched starts. The frozen executor scores higher in 63, lower in 17, and equal in 1. The median paired change is $+2.64$ and the mean is $+4.49$, with standardized effect $d_z = 0.46$. At the episode level the evidence is strong (Wilcoxon $W = 718.5$, $p = 1.5\times10^{-5}$; exact sign test $p = 2.3\times10^{-7}$; random-sign permutation $p = 3\times10^{-5}$). Clustering by learner widens the 95\% interval of the mean paired change to $[1.40, 7.40]$. By stage (\cref{fig:supp-inference}b), World 1-4 improves in 24 of 27 pairs ($p = 0.0005$) and World 1-1 in 20 of 27 ($p = 0.025$). World 2-1 improves in 19 of 27, but by a median of only $+0.71$ ($p = 0.086$).

\begin{table}[t]
\centering
\caption{\textbf{Paired inference at three units of analysis.} Episode-level tests treat the 81 pairs as exchangeable. Stage-level tests use the 27 pairs of each stage. Learner-level tests use the nine $\dH_\ell$. The sharp drop in evidential strength from episodes to learners is the main inferential fact of this batch.}
\label{tab:inference}
\small
\begin{tabular}{@{}l l c c l@{}}
\toprule
Unit & Estimand & Estimate & Interval / $p$ & Test \\
\midrule
81 pairs & mean paired change & $+4.49$ & $p = 1.5\times10^{-5}$ & Wilcoxon signed-rank \\
81 pairs & share improved & 63/80 non-tied & $p = 2.3\times10^{-7}$ & exact sign test \\
81 pairs & mean paired change & $+4.49$ & $p = 3.0\times10^{-5}$ & random-sign permutation \\
9 clusters & mean paired change & $+4.49$ & 95\% CI $[1.40, 7.40]$ & cluster bootstrap \\
27 pairs (1-1) & mean / median change & $+5.86$ / $+3.68$ & $p = 0.025$ & Wilcoxon \\
27 pairs (2-1) & mean / median change & $+1.83$ / $+0.71$ & $p = 0.086$ & Wilcoxon \\
27 pairs (1-4) & mean / median change & $+5.79$ / $+3.05$ & $p = 0.0005$ & Wilcoxon \\
9 learners & mean $\dH$ & $+3.94$ & 95\% CI $[0.68, 7.12]$ & cluster bootstrap \\
9 learners & mean $\dH$ & $+3.94$ & $p = 0.0625$ & exact sign-flip ($2^9$) \\
9 learners & learners improved & 7/9 & $p = 0.18$ & exact sign test \\
\bottomrule
\end{tabular}
\end{table}

\finding{\textbf{At most matched starts the frozen executor beats the learner's own play, but evidence at the learner level is weak.} The episode-level effect is large and clear ($63/81$; $p \approx 10^{-5}$). At the level of learners, the natural unit for a claim about \emph{learning}, the exact test gives $p = 0.0625$ and two of nine learners move the other way. Gains concentrate in Worlds 1-1 and 1-4.}

\subsection{Score distributions and terminal outcomes}
\label{sec:res-dist}
\begin{figure}[t]
\centering
\includegraphics[width=\textwidth]{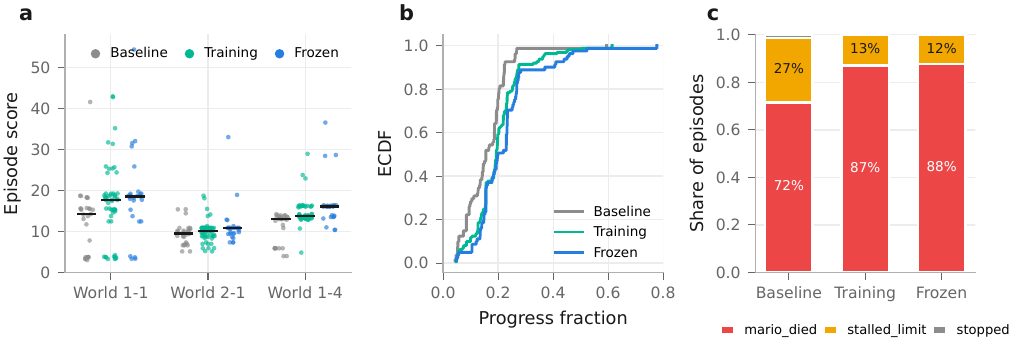}
\caption{\textbf{Episode-level distributions by phase.} \textbf{(a)} Episode scores by stage and phase (points jittered; bars are medians). \textbf{(b)} Empirical CDF of the progress fraction $(x^{\max}-40)/(g_s-40)$ over all episodes of each phase; curves to the right are better. \textbf{(c)} Terminal labels by phase. The baseline (tier 1) stalls far more often, while under the tier-2 harness most episodes end in death.}
\label{fig:distributions}
\end{figure}

\Cref{fig:distributions} shows how the phases differ beyond their means. Frozen scores have a heavier upper tail. The phase means are 11.05, 13.95, and 15.54 and the maxima 41.61, 43.00, and 54.41 for baseline, training, and frozen. Frozen episodes also stall less often. The label \code{stalled\_limit} ends 27\% of baseline episodes but 13\% of training and 12\% of frozen episodes, and death accounts for most of the remainder. This is consistent with the tier-2 harness converting some stalls into progress followed by death, and this change could come from the harness and executor just as well as from the rules. Progress fractions remain far from completion in every phase. The best frozen episode covers 77.7\% of its stage, and no episode clears.

\subsection{Training dynamics and checkpoint selection}
\label{sec:res-training}
\begin{figure}[t]
\centering
\includegraphics[width=\textwidth]{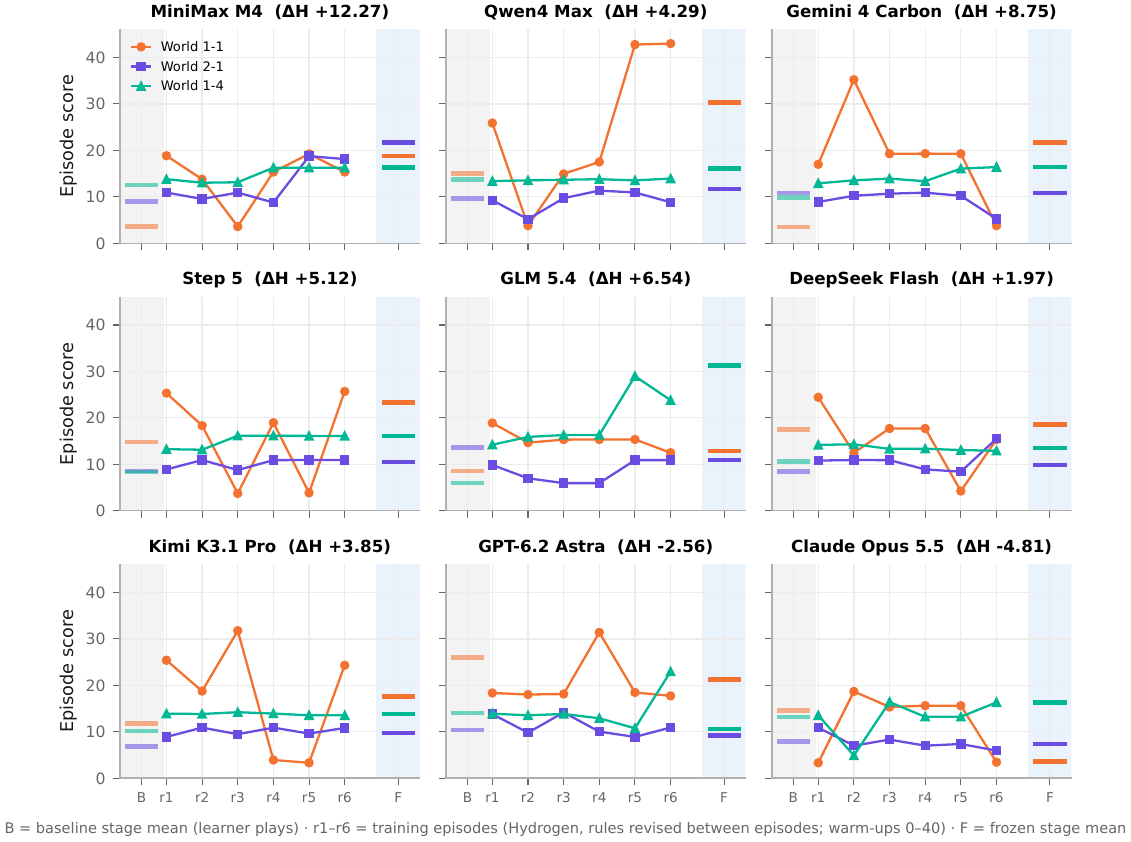}
\caption{\textbf{Training trajectories for each learner.} Lines show the six training episodes per stage (Hydrogen plays while the learner revises rules). Warm-ups increase with the episode index (0--40 frames). Left (gray band): baseline stage means (learner plays). Right (blue band): frozen stage means. Trajectories are non-monotone and volatile. Frozen means usually exceed the training mean of their cell but rarely the best training episode.}
\label{fig:training}
\end{figure}

If rule revision produced steady improvement, scores should rise across the six training episodes. \Cref{fig:training} shows that, pooled over learners and stages, they do not. The mean scores by training index are 14.53, 12.98, 13.31, 13.65, 14.05, and 15.20, and the Spearman correlation between index and score over all 162 training episodes is 0.04 ($p = 0.62$). Individual trajectories are volatile. Qwen4 Max's World 1-1 jumps from 17.5 to about 43 in the last two episodes. Gemini 4 Carbon's World 1-1 peaks at 35.2 in episode 2 and ends at 3.8. Warm-ups also change with the index, so trajectories conflate rule revision with start timing. Even so, the frozen stage mean exceeds the training mean of the same cell in 17 of 27 cells and the last training episode in 14 of 27, but the best training episode in only 4 of 27. This pattern is consistent with a freeze procedure that \emph{selects} a good checkpoint from a noisy sequence, which is then evaluated at favorable timings. We see no sign that the rules keep improving within the training budget. The freeze may legitimately select an earlier checkpoint. The batch cannot distinguish a learner that selects well from one that revises well.

\subsection{Executor dominance and regression to the mean}
\label{sec:res-rtm}
\begin{figure}[t]
\centering
\includegraphics[width=\textwidth]{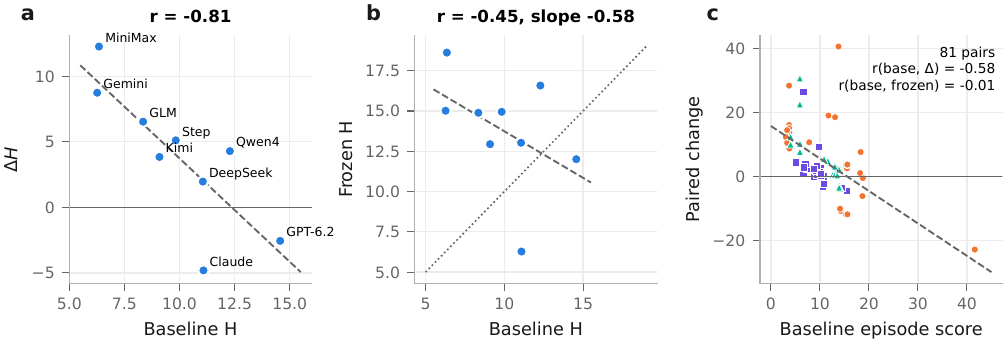}
\caption{\textbf{Executor dominance and regression to the mean.} \textbf{(a)} Baseline $H$ against $\dH$. The strong negative slope ($r = -0.81$) is expected from differencing, since $\dH$ contains $-H_{\text{base}}$. Independence of the two phases alone would produce $r \approx -0.62$. \textbf{(b)} Baseline against frozen $H$, with no positive relation ($r = -0.45$). The dotted line is the identity. \textbf{(c)} Across 81 matched starts, the baseline score predicts the paired change ($r = -0.58$) but not the frozen score ($r = -0.01$).}
\label{fig:rtm}
\end{figure}

The release notes a strong negative association between baseline $H$ and $\dH$ (Pearson $r = -0.81$) and cautions that part of it is mechanical. We quantify this in \cref{fig:rtm}. If frozen $H$ were statistically independent of baseline $H$, then $\mathrm{corr}(b, f-b) = -\sigma_b/\sqrt{\sigma_b^2+\sigma_f^2}$ would follow from the two spreads alone. With $\sigma_b = 2.72$ and $\sigma_f = 3.47$ this gives $-0.62$, about three quarters of the observed $-0.81$ with no learning signal at all. The remainder comes from a \emph{negative} relation between baseline and frozen $H$ across learners ($r = -0.45$; OLS slope $-0.58$), carried largely by Astra (best baseline, below-mean frozen) and MiniMax and Carbon (worst baselines, top-three frozen). At the episode level the relation is even weaker. Across the 81 pairs, the correlation between baseline and frozen scores is $-0.01$, so how far the executor gets is essentially unrelated to how far the learner got when it played itself.

Two readings are compatible with this pattern. One is that playing skill and coaching skill are different abilities, so a strong player need not write rules that help another player~\citep{coala,swiftsage}. The other is that the executor and harness dominate frozen performance. If so, rule packs differ only modestly in their effect, and baseline variation then shows up almost entirely in $\dH$ through differencing. The two readings make different predictions for an executor-only arm. The batch does not contain one, but we ran it afterwards (\cref{sec:c1}). Without rules, the executor scores above eight of the nine learners' baselines, which favors the second reading for the mean. The rule packs still differ, with three that credibly beat no rules and one that credibly hurts.

\finding{\textbf{Frozen performance carries almost no information about the learner's own play, and the large $\dH$ of weak baselines is largely mechanical.} Ranking learners by $\dH$ largely re-sorts them by (inverse) baseline. Frozen $H$, which compares rule packs under one executor, is the more interpretable leaderboard quantity.}

\subsection{Rank stability}
\label{sec:res-ranks}
\begin{figure}[t]
\centering
\begin{minipage}[c]{0.6\textwidth}
\includegraphics[width=\linewidth]{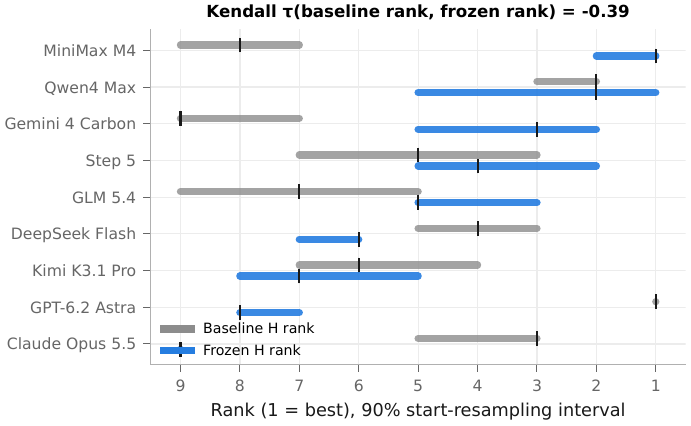}
\end{minipage}\hfill
\begin{minipage}[c]{0.37\textwidth}
\caption{\textbf{Conditional rank intervals in both phases.} Bars: 90\% intervals from resampling three episodes per learner and stage (5{,}000 draws, seed 42), for baseline (gray) and frozen (blue) $H$. Ticks mark the point rank. The frozen intervals reproduce the release exactly. The two orderings are nearly unrelated ($\tau = -0.39$).}
\label{fig:ranks}
\end{minipage}
\end{figure}

\Cref{fig:ranks} contrasts 90\% conditional rank intervals in the two phases. The orderings are nearly unrelated (Kendall $\tau = -0.39$, $p = 0.18$). GPT-6.2 Astra ranks first in every resample of the baseline but 7th--8th when frozen. MiniMax M4 and Gemini 4 Carbon rank 7th--9th at baseline but in the top five when frozen. Within the frozen phase, MiniMax M4 is separated from the bottom group and Claude Opus 5.5 is last in every resample. Carbon, Step, and GLM, however, are within 0.13 frozen-$H$ points and form a tie group whose intervals overlap almost completely. These intervals hold the trained rules fixed. Overlap does not establish equivalence, and non-overlap does not establish a robust difference in coaching ability.

\subsection{RQ3: Sensitivity analysis}
\label{sec:res-sens}
\begin{figure}[t]
\centering
\includegraphics[width=\textwidth]{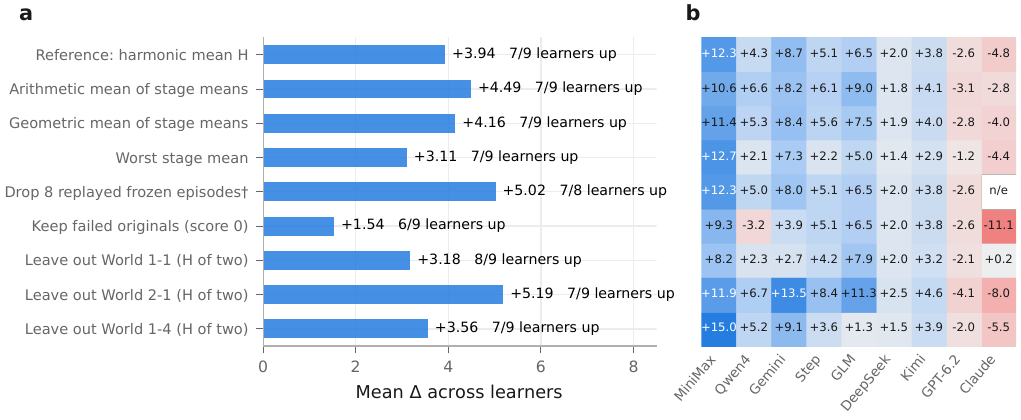}
\caption{\textbf{Sensitivity of the phase difference.} \textbf{(a)} Mean phase difference across learners and the number of learners whose frozen score exceeds their baseline, under each variant. $^\dagger$Claude Opus 5.5 is non-estimable when replayed frozen episodes are dropped (all three of its frozen 1-1 episodes were replayed). \textbf{(b)} Per-learner differences under each variant (columns ordered by reference frozen $H$; n/e = non-estimable). The direction is stable, the magnitude ranges from $+1.54$ to $+5.19$, and keeping failed originals turns Qwen4 Max and Claude Opus 5.5 strongly negative on the worst-case variant.}
\label{fig:sensitivity}
\end{figure}

We recomputed the leaderboard under nine variants fixed in advance (\cref{fig:sensitivity}, \cref{tab:sensitivity}). Replacing the harmonic mean with the arithmetic or geometric mean, or with the worst stage, preserves the direction (7/9 learners up) and changes the mean phase difference to between $+3.11$ and $+4.49$. Leaving out one stage gives between $+3.18$ and $+5.19$ and between 7 and 8 learners up. Dropping the eight replayed frozen episodes \emph{increases} the mean difference to $+5.02$ (7 of 8 estimable learners up). Claude Opus 5.5 becomes non-estimable because all three of its frozen 1-1 episodes were replayed. The most consequential variant keeps the original failed attempts in place of replacements, which is the worst case for the executor. The mean difference then falls to $+1.54$ and only 6 of 9 learners improve, mainly because Claude's frozen 1-1 mean becomes zero and its $H$ collapses. MiniMax M4 has the highest frozen score in seven of the nine variants. The ordering of the rest shifts (Kendall $\tau$ with the reference between 0.78 and 0.89).

\begin{table}[t]
\centering
\caption{\textbf{Sensitivity variants.} $n$ = learners with an estimable score. Kendall $\tau$ compares the frozen ordering under each variant with the reference ordering. Leave-one-stage-out variants recompute both phases as the harmonic mean of the two remaining stages.}
\label{tab:sensitivity}
\footnotesize
\begin{tabular}{@{}l c c c c c l c@{}}
\toprule
Variant & $n$ & Mean base & Mean frozen & Mean diff. & Up & Top frozen & $\tau$ vs.\ ref. \\
\midrule
\tabinput{tables/sensitivity.tex}
\bottomrule
\end{tabular}
\end{table}

\finding{\textbf{The direction of the phase difference is robust, but its size depends on analysis choices.} Across nine variants the mean difference ranges from $+1.54$ to $+5.19$, and the number of learners improving from 6 to 8. How failed infrastructure attempts are treated matters more than the choice of aggregation.}

\subsection{Supplemental replays}
\label{sec:res-replays}
\begin{figure}[t]
\centering
\includegraphics[width=\textwidth]{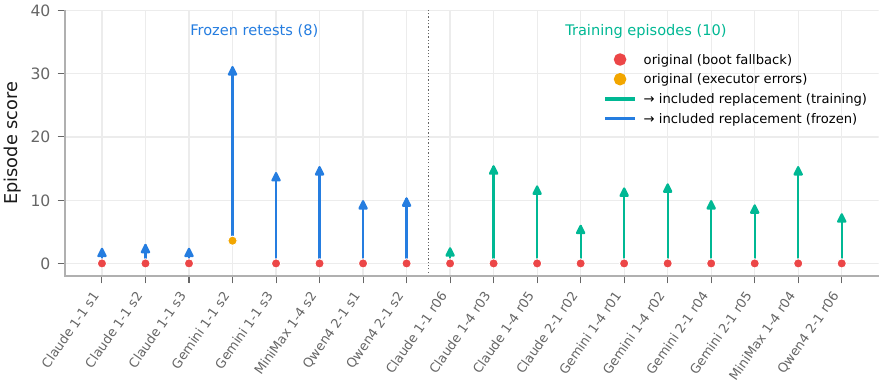}
\caption{\textbf{The 18 supplemental replays.} Dots: original attempt scores (red: boot fallback, 17 cases, all 0; yellow: executor errors, one case, 3.59). Arrows: the included replacement. Frozen-retest replacements (left of the dotted line) affect $H$ directly, while training replacements only affect the material the learner reviewed. The release retains original checkpoint summaries and replacement paths for all 18 and the full original log for the executor-error case.}
\label{fig:replays}
\end{figure}

\Cref{fig:replays} shows the 18 replaced attempts. Seventeen of the originals scored 0 after a boot fallback and never moved past $x{=}40$, so they carry no information about gameplay. Treating them as infrastructure faults is consistent with the release's real-time protocol, which permits same-seed replays only for evidenced infrastructure failures. The eighteenth (Carbon, 1-1, s2, frozen) is different. The original reached 3.59 points before six consecutive executor-request failures, and its replacement scored 32.07, the largest single replacement gain. Executor-request failures sit closer to the boundary between infrastructure and model behavior, and no fault threshold was registered before collection. Two consequences follow. First, published frozen scores are not first-attempt scores for eight of 81 frozen episodes, which concentrate in four learners (Claude Opus 5.5, Gemini 4 Carbon, MiniMax M4, Qwen4 Max) and one stage per learner. Second, the worst-case sensitivity variant above shows that this concentration can move individual learners by several $H$ points. We recommend registering fault criteria, log thresholds, and a replay cap before collection, as the specification itself proposes for future batches.

\subsection{Case studies}
\label{sec:res-cases}
\begin{figure}[p]
\centering
\begin{subfigure}{\textwidth}\centering
\includegraphics[width=\textwidth]{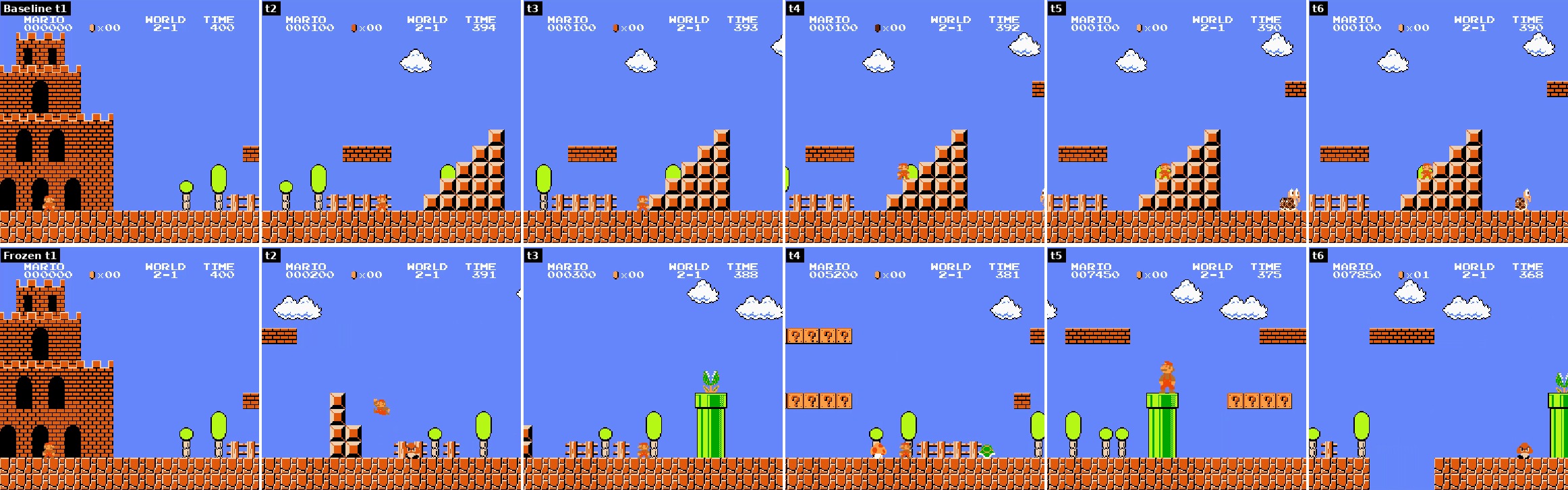}
\caption{MiniMax M4, World 2-1, s1 (warm-up 11). Baseline 6.64 ($x{=}339$, 9.5\% of the stage) $\to$ frozen 33.04 ($x{=}1528$, 47.2\%), $\delta = +26.40$, the largest gain in the batch.}
\end{subfigure}\\[4pt]
\begin{subfigure}{\textwidth}\centering
\includegraphics[width=\textwidth]{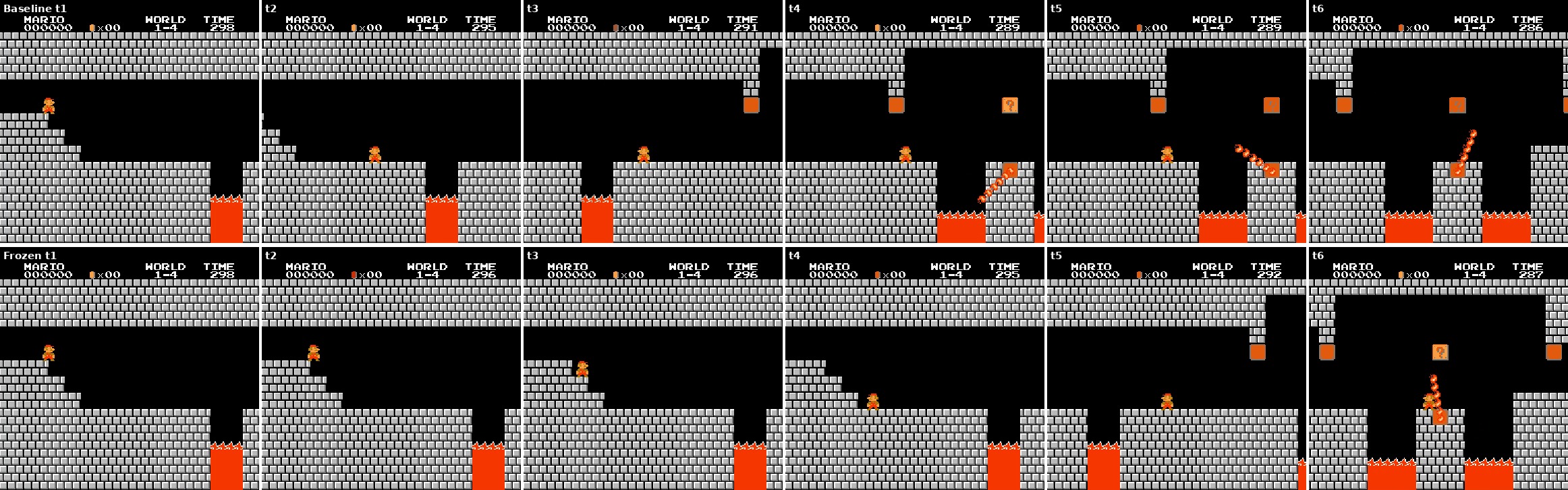}
\caption{DeepSeek Flash, World 1-4, s3 (warm-up 47). Baseline 13.09 ($x{=}452$, 18.7\%) $\to$ frozen 13.66 ($x{=}470$, 19.5\%), $\delta = +0.57$, the learner's median pair.}
\end{subfigure}\\[4pt]
\begin{subfigure}{\textwidth}\centering
\includegraphics[width=\textwidth]{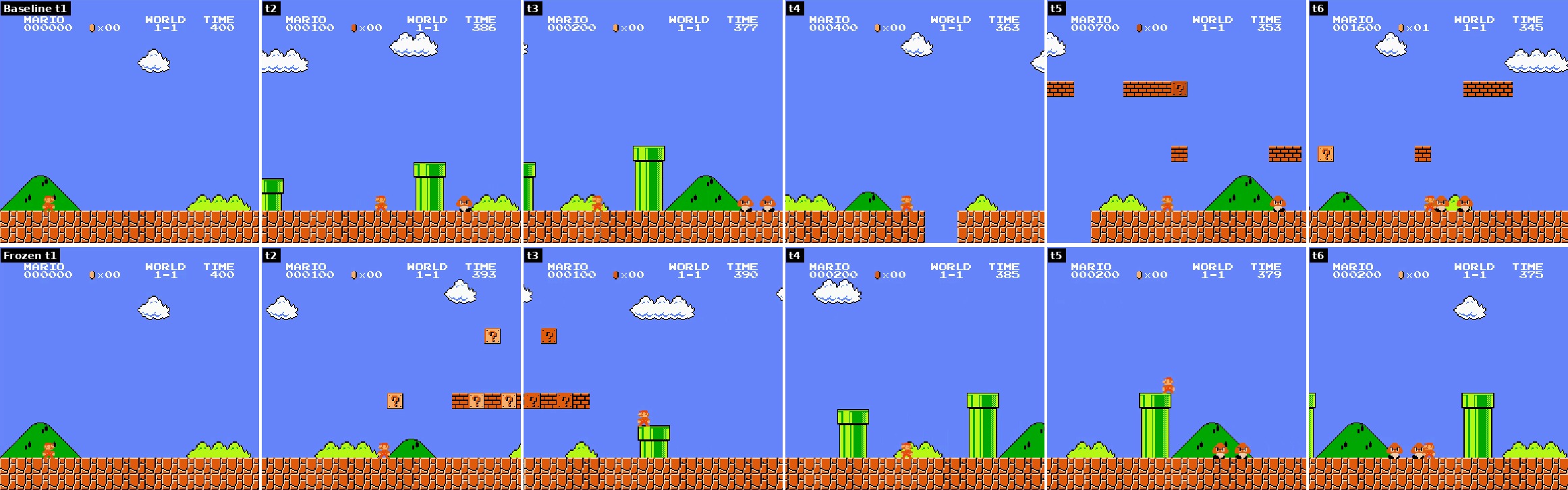}
\caption{GPT-6.2 Astra, World 1-1, s1 (warm-up 11). Baseline 41.61 ($x{=}1895$, 59.4\%) $\to$ frozen 18.68 ($x{=}873$, 26.7\%), $\delta = -22.93$, the largest loss.}
\end{subfigure}
\caption{\textbf{Three matched starts.} Each panel shows six evenly spaced frames from the first to the last recorded frame of the baseline (top row; the learner plays) and frozen retest (bottom row; Hydrogen plays with the learner's frozen rules). Frames are taken from the release's 32-frame preview GIFs. Each pair shares stage, start position, and start timing, but differs in player, rules, harness tier, and decision cadence (\cref{tab:fixed}).}
\label{fig:cases}
\end{figure}

\Cref{fig:cases} shows frames from three matched starts chosen by the release to illustrate a large increase, a near match, and a decrease. They show how several factors change together within one pair. In the MiniMax M4 pair (2-1, s1), the learner stalls at the first staircase ($x{=}339$, 6.64). The executor with MiniMax's rules clears the staircase, takes the mushroom, and reaches $x{=}1528$ (33.04). We cannot tell how much of that progress Hydrogen would have made with empty rules. In the DeepSeek Flash pair (1-4, s3), both runs die near the first fire bars ($x{=}452$ \vs $470$). In the GPT-6.2 Astra pair (1-1, s1), Astra's own run reaches $x{=}1895$ (41.61, the best baseline episode in the batch), while the executor following Astra's rules dies at $x{=}873$. The medians of all nine learners are shown in \cref{fig:supp-medians}.

\section{The Historical World 1-1 Batch}
\label{sec:w11}

The release keeps an earlier, separately collected batch on World 1-1 (2026-12-03) that implements all three control tiers. It uses a different runner (\texttt{gym-super-mario-bros} and \texttt{nes-py} at 45 Hz with \texttt{SIMPLE\_MOVEMENT}), a different harness version, a different roster (fifteen in-game models), and a different executor for the learning tier (DeepSeek, \code{deepseek-v4.1-flash-1017}). It is a separate collection from the same game, and we analyze it separately and never pool it with the three-stage batch. The batch is useful for two reasons. It contains a bare tier that shows what an uninformative baseline looks like, and its learning tier contains the only stage clears in the release.

\subsection{Composition}
The 120 rows comprise 45 bare (tier 0) and 45 basic-Harness (tier 1) episodes, that is, fifteen models at three timings each (warm-ups 11, 29, 47). They also include 30 learning-tier (tier 2) episodes, all executed by DeepSeek. Fifteen of these are training episodes, five with Gemini 4 Neon as rule author and ten with GPT-6.2 Astra. Nine are same-world frozen retests of three checkpoints (Neon's and Astra's five-round checkpoints and Astra's ten-round checkpoint) at three timings each. The remaining six are cross-world zero-shot tests on World 1-2 (warm-ups 13 and 37) of the same three checkpoints. Nine episodes clear the stage, namely Astra's training rounds 5--10 and the three ten-round retests. Mean decision latency and the physics frame of the first effective input are blank in all 120 rows.

\subsection{The bare tier does not discriminate between models}
All 45 bare episodes score exactly 6.17 and stop at exactly $x{=}315$, the first Goomba. Since fifteen models and three timings all give the same value, the bare tier measures a property of the interface and tells us nothing about the models. A fixed-duration action set without hazard handoff makes the first enemy unavoidable for any model whose decision arrives after the enemy closes in. Without latency and first-input data we cannot tell whether the cause is decision speed, action duration, or the observation format, and the release accordingly makes no ranking claim from this tier. We report it as a negative control, since a protocol in which all arms collapse to one value cannot detect learning effects of any size.

\begin{figure}[t]
\centering
\includegraphics[width=\textwidth]{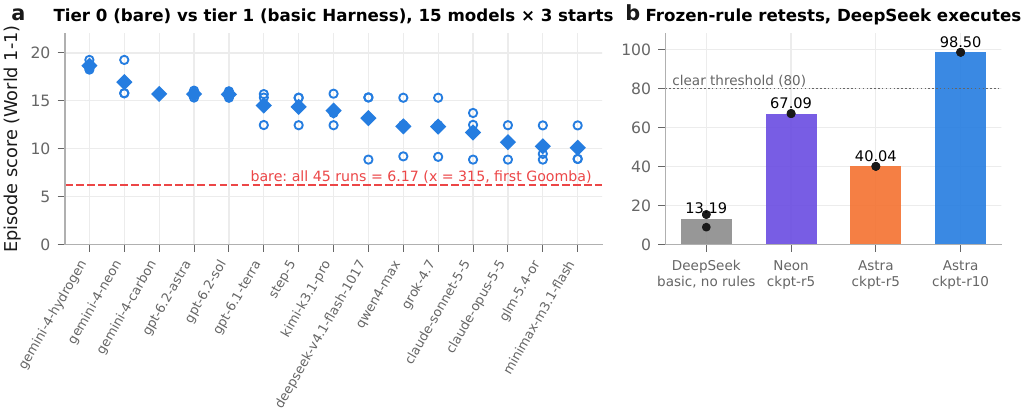}
\caption{\textbf{Historical World 1-1 batch.} \textbf{(a)} Tier 0 (bare, dashed red line: all 45 episodes score 6.17 at $x{=}315$) against tier 1 (basic Harness; open circles are the three timings, diamonds the model mean) for fifteen in-game models. The basic Harness separates models (Kruskal--Wallis $H{=}33.6$, $p{=}0.002$), but within-model ranges overlap widely. \textbf{(b)} Frozen-rule retests with DeepSeek executing: no rules (tier 1), Gemini 4 Neon's and GPT-6.2 Astra's five-round checkpoints, and Astra's ten-round checkpoint. Only the last clears (3/3). The 85.31-point difference to the tier-1 DeepSeek run includes ten extra training episodes.}
\label{fig:w11}
\end{figure}

\subsection{The basic Harness separates models only weakly}
\begin{figure}[t]
\centering
\includegraphics[width=\textwidth]{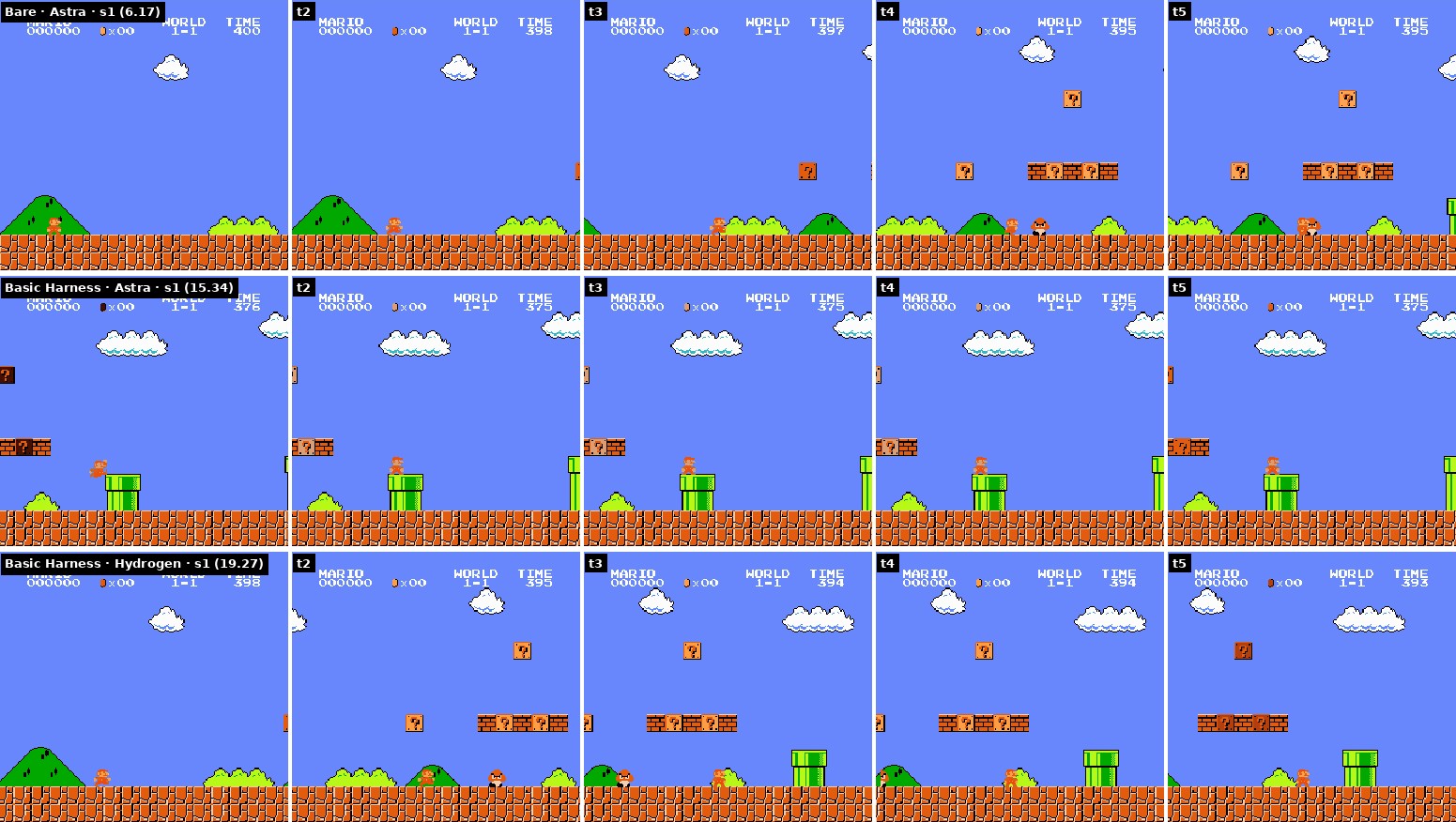}
\caption{\textbf{Tier 0 \vs tier 1 at the same start.} Rows: GPT-6.2 Astra bare (6.17), Astra with the basic Harness (15.34), and Gemini 4 Hydrogen with the basic Harness (19.27), all at World 1-1 s1 (warm-up 11). In bare play every model stops at the first Goomba, whereas the basic Harness's first-hazard handoff lets the model act before contact.}
\label{fig:w11-tiers}
\end{figure}

Under tier 1 the scores spread from 10.10 to 18.66 (\cref{fig:w11}a; \cref{tab:w11basic} in \cref{app:tables}). Gemini 4 Hydrogen, the executor of the later three-stage batch, has the highest mean (18.66) and is the only model to average at least 25\% progress. Differences among models are statistically detectable (Kruskal--Wallis across fifteen models, $p = 0.002$), but most models' three-timing ranges overlap, and with three episodes per model small differences in means do not establish a ranking. \Cref{fig:w11-tiers} shows the same start under both tiers. With the hazard handoff, Astra passes the first Goomba and reaches $x{=}724$.

\subsection{Learning tier: clears, determinism, and timing sensitivity}
\Cref{tab:w11learning} lists the learning-tier retests. Three observations stand out.

\paragraph{The only clears in the release} Astra's ten-round checkpoint (\code{ckpt-r10}, rule version v5) clears World 1-1 at all three sealed timings, each scoring 98.50 with finish tick 1228. The tier-1 DeepSeek baseline at the same timings averages 13.19. The 85.31-point difference includes ten additional training episodes and a change of tier. A matched control, tier 2 with ten practice episodes and rule extraction disabled, is absent, so the difference does not isolate the contribution of learned rules.

\paragraph{Deterministic execution} Each Astra checkpoint produces \emph{identical} scores at all three timings (40.04 for \code{ckpt-r5} and 98.50 for \code{ckpt-r10}), and Neon's spans only 0.22 points. Under the learning tier, frame rules evidently drive Mario along the same trajectory once the first enemies are passed, which removes timing as a source of variation. The retest therefore contains far less independent information than three episodes would suggest.

\begin{figure}[t]
\centering
\includegraphics[width=0.92\textwidth]{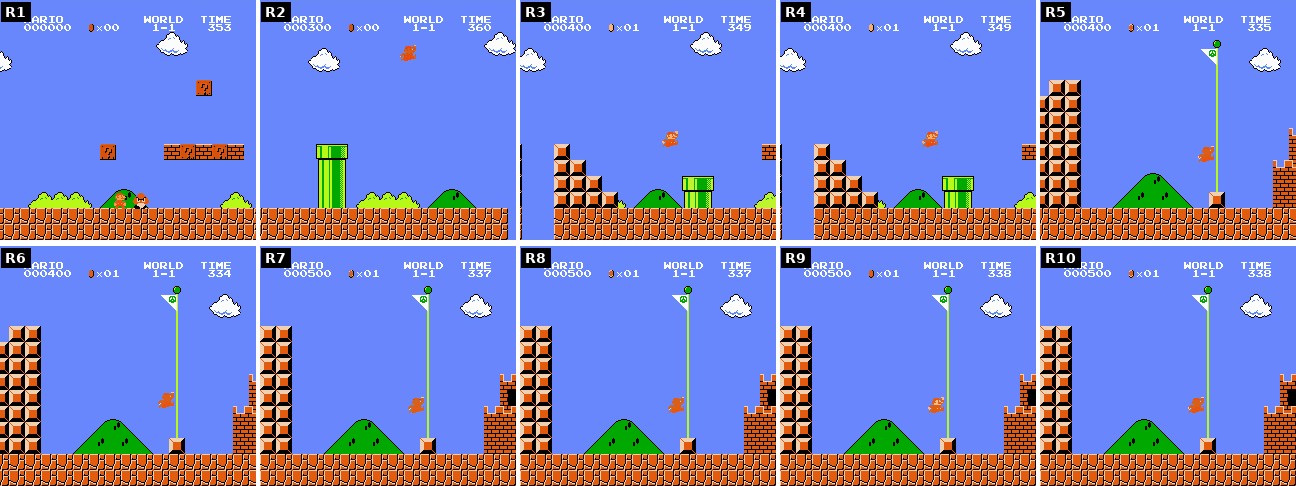}
\caption{\textbf{Ten training rounds with GPT-6.2 Astra as rule author} (DeepSeek executes, World 1-1). Final recorded frame of each round's preview. Scores by round: 5.11, 24.31, 64.48, 65.56, then 98.50 (clear) for rounds 5--10, with rule versions v0, v1, v2, v3, v4, v4, v5, v5, v5, v5. Version v4 clears in training but scores 40.04 at all three sealed retest timings (\cref{tab:w11learning}).}
\label{fig:w11-astra}
\end{figure}

\paragraph{Same rules, different timing, different outcome} Astra's rule version v4 cleared training rounds 5 and 6 (98.50). The five-round checkpoint, also v4, scored 40.04 at all three sealed timings, reaching $x{=}1825$ and dying there. Training round 5 started at warm-up 24, and the sealed timings were 11, 29, and 47. A rule pack that clears at one start timing and fails at three nearby ones shows that training clears should not be read as evidence of reliable skill. It also supports the release's choice to retest at timings disjoint from training. The ten-round checkpoint (v5), revised for five more rounds, clears at all three sealed timings. \Cref{fig:w11-astra} shows the final frame of each Astra training round, and \cref{fig:supp-w11-retests} shows the retests.

\begin{table}[t]
\centering
\caption{\textbf{Learning-tier episodes in the historical batch}: retests and training rounds (DeepSeek executes; rule author in the first column). Same-world retests use World 1-1 timings 11/29/47; cross-world tests use World 1-2 timings 13/37. ``Rounds'' = training episodes before the checkpoint.}
\label{tab:w11learning}
\footnotesize
\begin{tabular}{@{}l l c c c c c c c@{}}
\toprule
Rule author & Phase & Rounds & Version & World & Start & Score & Furthest $x$ & Cleared \\
\midrule
\tabinput{tables/w11-learning.tex}
\bottomrule
\end{tabular}
\end{table}

\subsection{Cross-world tests on World 1-2, with a no-rule control}
\label{sec:w11-cross}
\begin{figure}[t]
\centering
\includegraphics[width=\textwidth]{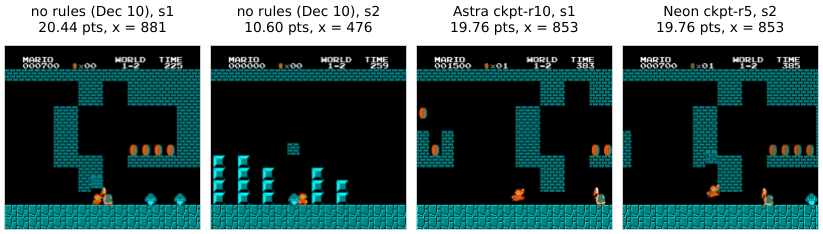}
\caption{\textbf{Final frames on World 1-2.} Left two: the no-rule control at s1 (died at $x{=}881$) and s2 (died at $x{=}476$). Right two: final preview frames of two learned-rule runs, which stop at $x{=}853$. Learned-rule frames are from the release's preview GIFs. Control frames are from the 30 fps recordings in the supplementary package.}
\label{fig:w12}
\end{figure}

On World 1-2, an underground stage that none of the rule authors saw in training, all three checkpoints score 19.76--20.05 and clear nothing. At release time this result had no reference point. There was no basic-Harness run on 1-2 at warm-ups 13 and 37, so one could not tell whether the learned rules helped, hurt, or did nothing, and the release listed this control as missing. We ran it on 2026-12-10 as two tier-1 (basic-Harness) episodes with an empty rule set, the configuration named in the release, using the same basic host (start $x{=}40$, goal $x{=}2920$, 45 Hz) and the two cross-world timings. \Cref{tab:w12} and \cref{fig:w12} report it. We recomputed both scores from \code{max\_x} (2/2 exact) and the six learned-rule scores in the release (6/6).

\begin{table}[t]
\centering
\caption{\textbf{World 1-2: frozen World 1-1 rules against a no-rule control} (scores, furthest $x$ in parentheses; goal $x{=}2920$; no episode clears). The control was run on 2026-12-10, outside the pinned release, through the provider's own API (\code{deepseek-chat}), because the original route returned HTTP 403. The learned-rule runs used the label \code{deepseek-v4.1-flash-1017} on 2026-12-03. $\Delta$ = learned minus control.}
\label{tab:w12}
\footnotesize
\setlength{\tabcolsep}{4pt}
\begin{tabular}{@{}l c c c c r r r@{}}
\toprule
Configuration & Rounds & s1 (warm-up 13) & s2 (warm-up 37) & Mean & $\Delta$ s1 & $\Delta$ s2 & $\Delta$ mean \\
\midrule
\tabinput{tables/w12.tex}
\bottomrule
\end{tabular}
\end{table}

The learned rules score 4.24--4.39 points higher than the control on average. The whole difference comes from s2, where the control died early at $x{=}476$ ($+9.16$ for every checkpoint). At s1 the control went \emph{further} than every learned-rule run (881 \vs 853--865; $-0.39$ to $-0.68$). Five of the six learned-rule episodes end at exactly $x{=}853$, which points to a single obstacle that the rules do not handle. A cautious reading is that rules learned on 1-1 may make early play on 1-2 more stable, but they do not move the frontier the executor reaches on its own. With two episodes per arm, two collection dates, a different API route for the control, and a different tier (the control uses the tier-1 basic Harness, the rules run under the tier-2 learning harness), the comparison cannot support a transfer claim in either direction. The missing control is now available, but a transfer study would need many more starts per arm and the same route for both arms.

\finding{\textbf{The historical batch contains both very weak and very strong evidence.} A tier that collapses to a single value (bare: 45/45 at 6.17) cannot measure anything. A learned rule pack can clear a stage deterministically at sealed timings (Astra \code{ckpt-r10}: 3/3 at 98.50), yet an earlier version of the same rules that cleared in training fails at every sealed timing. Single-timing training successes are weak evidence of reliable skill. A no-rule control added later shows that the same rules gain on World 1-2 only by avoiding one early death.}

\section{Archived Short Tasks: Harness and Attempt Budget}
\label{sec:short}

The release also archives an earlier, separately collected population of 20 public short tasks on Super Mario Bros.\ (\texttt{smb1-v2}, 2026-12-02)~\citep{rsibench,rsiplay}. It answers a different question from the Learner-as-Coach batch, namely whether a visual control harness helps a model complete short, targeted tasks. It exhibits the same identification problem in a simpler form. Measured against a single bare attempt, the harness appears to add up to five passes per model. We reanalyze the archived attempts at a matched budget. We never pool these attempts with the three-stage batch.

\subsection{Tasks, arms, and verification}
The 20 tasks form five families of four (full list in \cref{tab:shortlist}). \emph{Jump} tasks (J01--J04) require landing in a marked zone and staying grounded for four frames. \emph{Hazard} tasks (H) require crossing a line without damage. \emph{Instruction} tasks (G) require either avoiding or first collecting a marked coin. \emph{Planning} tasks (P) require hitting a block, taking its mushroom, and crossing while powered, in order. \emph{Recovery} tasks (R) require crossing with one life, two of them from a disadvantaged start. Partial steps earn progress credit but not a pass. Each task starts from a fixed save state and gives a Chinese instruction. Each decision shows the last four frames with the goal line drawn in, plus the previous input. The model chooses one of seven button combinations for 4 to 24 frames. Scoring events (landing, damage, coin, block, mushroom, line crossing) are logged per frame and hidden from the model. Fifteen models made one \emph{bare} attempt per task (\emph{Bare@1}). The five with the most single-attempt passes were then run in two further arms with the same cap of three attempts per task. \emph{Bo3} (best of three) reuses the Bare@1 attempt as its first try and adds independent bare retries until a pass. \emph{Harness} starts from a fresh attempt and adds visual subgoals, a stall check, and a reflection on the failure frame between attempts. The release counts the best of the three attempts (\emph{Harness@3}), and we also report its first attempt alone (\emph{Harness@1}). The archive holds 531 attempts (300 Bare@1, 65 extra Bo3 retries, 166 Harness), each with per-frame inputs, events, and a recording.
We rescored all 531 attempts with the archived judge. Every recorded outcome, decisive frame, and progress value matches, the summary reproduces byte for byte, and the six unit tests pass. The per-task matrix shipped with the archive for the top five models (\cref{app:short}) agrees with our rescoring in all 100 model--task cells and all three arms. Of the 20 frame budgets, six are backed by budget-exhausted traces and 14 are reference values carried over from the earlier specification.

\subsection{Results}
\begin{figure}[t]
\centering
\includegraphics[width=\textwidth]{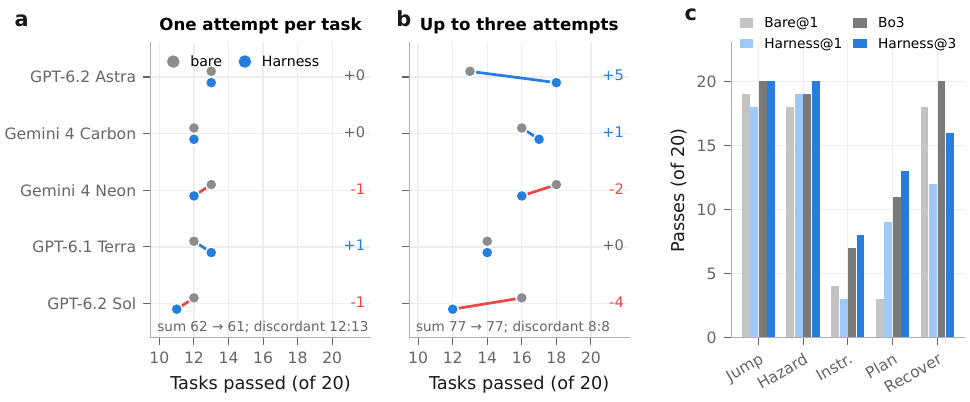}
\caption{\textbf{Harness and bare play at matched attempt budgets.} \textbf{(a)} One attempt per task: bare (gray) against the harness's first attempt (blue). \textbf{(b)} Up to three attempts: independent bare retries (Bo3) against the harness with reflection (Harness@3). Numbers at right: harness minus bare. Summed over the five models, the harness changes passes by $-1$ at one attempt and by $0$ at three. \textbf{(c)} Passes by task family, summed over the five models (20 possible). At one attempt the harness gains on planning ($3 \to 9$) and loses on recovery ($18 \to 12$).}
\label{fig:short}
\end{figure}

Single-attempt passes over the fifteen models range from 1 to 13 of 20 (\cref{tab:shortmatrix}). Gemini 4 Hydrogen, the executor of the three-stage batch, passes 9, sixth of fifteen. \Cref{tab:short} and \cref{fig:short} compare the arms for the top five.

\begin{table}[t]
\centering
\caption{\textbf{Harness against bare play at matched attempt budgets} (top five models; passes of 20, mean progress in \% in parentheses). ``Disc.'' gives discordant tasks as (harness passes, bare fails):(bare passes, harness fails). $p$: exact two-sided McNemar test on the Bo3/Harness@3 discordant pairs, unadjusted.}
\label{tab:short}
\small
\begin{tabular}{@{}l c c c c c c c@{}}
\toprule
 & \multicolumn{3}{c}{One attempt} & \multicolumn{4}{c}{Up to three attempts} \\
\cmidrule(lr){2-4}\cmidrule(lr){5-8}
Model & Bare@1 & Harness@1 & Disc. & Bo3 & Harness@3 & Disc. & $p$ \\
\midrule
\tabinput{tables/shorttasks.tex}
\bottomrule
\end{tabular}
\end{table}

\paragraph{Effect of the attempt budget} Against Bare@1, Harness@3 gains 15 passes over the five models (62 $\to$ 77; discordant 18:3, exact $p = 0.0015$). This comparison produces the apparent per-model gains ($+5$, $+5$, $+3$, $+2$, $0$). However, it changes two things at once, the scaffolding and the number of attempts. Holding the budget fixed removes the gain. Independent bare retries reach the same 77 passes as the harness (discordant 8:8, $p = 1.0$), and the harness's first attempt alone passes 61 tasks against 62 for a single bare attempt (12:13). Within this population, reflection between attempts converts failures into passes at the same rate as starting again (16 \vs 15 additional passes).

\paragraph{Heterogeneity} Matched-budget differences range from $+5$ (GPT-6.2 Astra; 5:0, $p = 0.0625$) to $-4$ (GPT-6.2 Sol; 0:4, $p = 0.125$). Neither difference is significant on its own, and five models do not show whether the harness suits some models better than others. The families move in opposite directions. At one attempt the harness more than doubles planning passes, consistent with its subgoals for the block--mushroom--line sequence. It loses six recovery passes, all on one road segment, three on R03 (the normal-approach control) and three on R04 (the same segment with too little run-up speed). The harness thus seems to have trouble with this particular segment, and the disadvantaged start does not appear to be the cause. Planning stays ahead at three attempts (13 \vs 11), and recovery stays behind (16 \vs 20). G04 (take a marked coin, then cross) is never passed by any model in any arm. Four tasks (J01, J02, H03, R02) are passed by all five models in all four arms and do not discriminate among them.

\begin{figure}[t]
\centering
\includegraphics[width=0.84\textwidth]{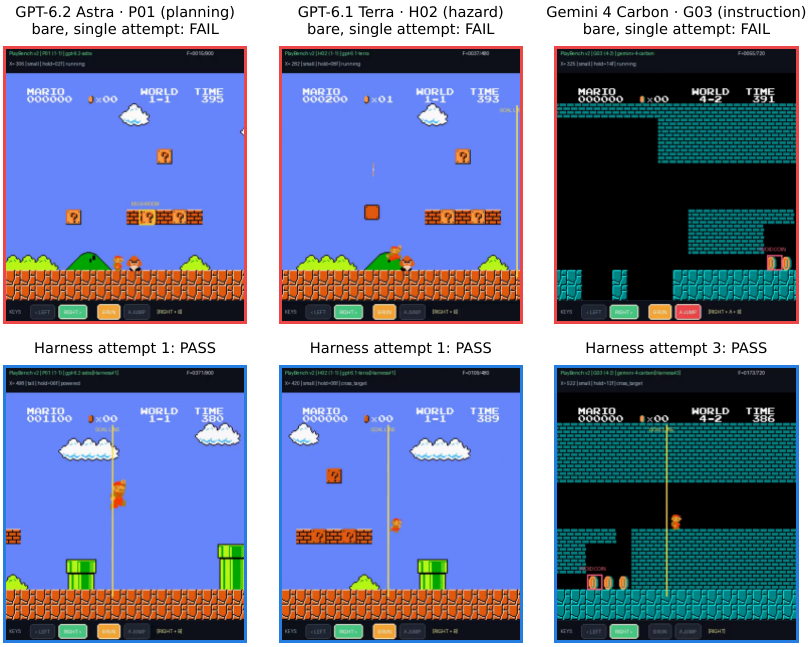}
\caption{\textbf{Three reversals selected for illustration} (final frames of the archived recordings). Top: the failed single bare attempt. Bottom: the passing harness attempt. In Astra P01, the bare attempt dies on the first Goomba at frame 16, while the harness's first attempt hits the block, takes the mushroom, and crosses powered at frame 372. In Terra H02, the bare attempt dies at frame 38, and the harness's first attempt crosses unharmed at frame 109. In Carbon G03, the harness passes on its third attempt, after two reflections (translated in \cref{app:short}). The archive also contains the opposite case, eight model--task cells in which Bo3 passes and the harness fails, which this selection does not show.}
\label{fig:short-cases}
\end{figure}

\paragraph{What this population can and cannot show} The tasks are public, and no held-out set exists. Prompts, serving settings, and provider snapshots were not recorded, and each cell is one run. The population therefore only supports a limited statement. On these 20 tasks and for these five models, the harness as configured on 2026-12-02 did not outperform independent retries at the same budget. It does not show that visual scaffolding is useless. The planning gain at one attempt is the kind of effect a larger, pre-registered study could confirm. As in \cref{sec:ident}, a gain measured against a configuration that differs in two ways has to be split before it can be attributed to either of them.

\finding{\textbf{At equal attempt budgets the harness and independent retries tie.} Against one bare attempt, the harness gains 15 passes over five models (62 $\to$ 77). Independent bare retries also reach 77 (discordant 8:8), and the harness's first attempt alone matches a single bare attempt (61 \vs 62). Task families move in opposite directions, with planning up and recovery down.}

\section{RQ4: What the Batch Can and Cannot Identify}
\label{sec:ident}

\subsection{A decomposition of the phase difference}
Write $Q(P, R)$ for the expected harmonic score on the three stages at the three sealed timings when player $P$ uses rule pack $R$ under the corresponding harness, and let $\varnothing$ denote no learned rules. Let $L$ be a learner, $E$ the shared executor, and $R_L$ the frozen rules $L$ produced after its training run. The batch estimates $Q(L, \varnothing)$, the baseline, and $Q(E, R_L)$, the frozen retest. The phase difference decomposes exactly by adding and subtracting $Q(E,\varnothing)$, the executor playing with no learned rules, which the batch itself does not contain:
\begin{equation}
\label{eq:decomp}
\underbrace{Q(E, R_L) - Q(L, \varnothing)}_{\dH_L \ \text{(observed)}}
\;=\;
\underbrace{Q(E, R_L) - Q(E, \varnothing)}_{\text{rule effect } \rho_L}
\;+\;
\underbrace{Q(E, \varnothing) - Q(L, \varnothing)}_{\text{executor swap } \sigma_L}.
\end{equation}
A claim about learning concerns the rule effect $\rho_L$. The executor swap $\sigma_L$ is the difference between the executor and the learner as players without rules. In terms of \cref{tab:fixed}, $\sigma_L$ also absorbs the change of harness tier and sampling cadence, and $\rho_L$ absorbs the effect of the executor's practice exposure \emph{through} the rules. The batch observes neither term. After identifying this gap, we ran the missing arm, and \cref{sec:c1} estimates both terms from it. The decomposition, a direct application of potential-outcomes reasoning~\citep{rubin1974,holland1986}, has three consequences.

\begin{proposition}[Across-learner comparisons of frozen scores identify rule-pack differences]
For two learners $L, L'$ evaluated with the same executor, harness, timings, and budgets,
$Q(E, R_L) - Q(E, R_{L'}) = \rho_L - \rho_{L'}$, because $Q(E,\varnothing)$ is common and cancels. Frozen-$H$ differences are therefore unbiased estimates of differences in rule effect under this executor, conditional on the single training run per learner and stage.
\end{proposition}

\begin{proposition}[$\dH$ differences mix rule effects with player differences]
$\dH_L - \dH_{L'} = (\rho_L - \rho_{L'}) - \big(Q(L,\varnothing) - Q(L',\varnothing)\big)$. Ranking by $\dH$ subtracts each learner's playing ability. A weak player with an average rule pack can outrank a strong player with a better one, which is the pattern behind the $r = -0.81$ association in \cref{sec:res-rtm}.
\end{proposition}

\begin{proposition}[The mean phase difference is not a mean rule effect]
$\overline{\dH} = \bar\rho + \big(Q(E,\varnothing) - \overline{Q(L,\varnothing)}\big)$. The headline $+3.94$ equals the mean rule effect only if the executor without rules would play exactly as well as the average learner. The historical batch shows that the executor was the strongest tier-1 player on World 1-1 (\cref{sec:w11}). This is suggestive only, since harness, runner, and budget differ, but it makes a positive executor-swap term plausible. The executor-only arm of \cref{sec:c1} confirms the sign, with $\bar\sigma = +3.08$.
\end{proposition}

Because harmonic aggregation is nonlinear, \cref{eq:decomp} holds for the $H$-level quantities as written but does not split further into stage-level terms. Episode-level analogues of \cref{eq:decomp} hold for each matched start.

\subsection{A causal diagram}
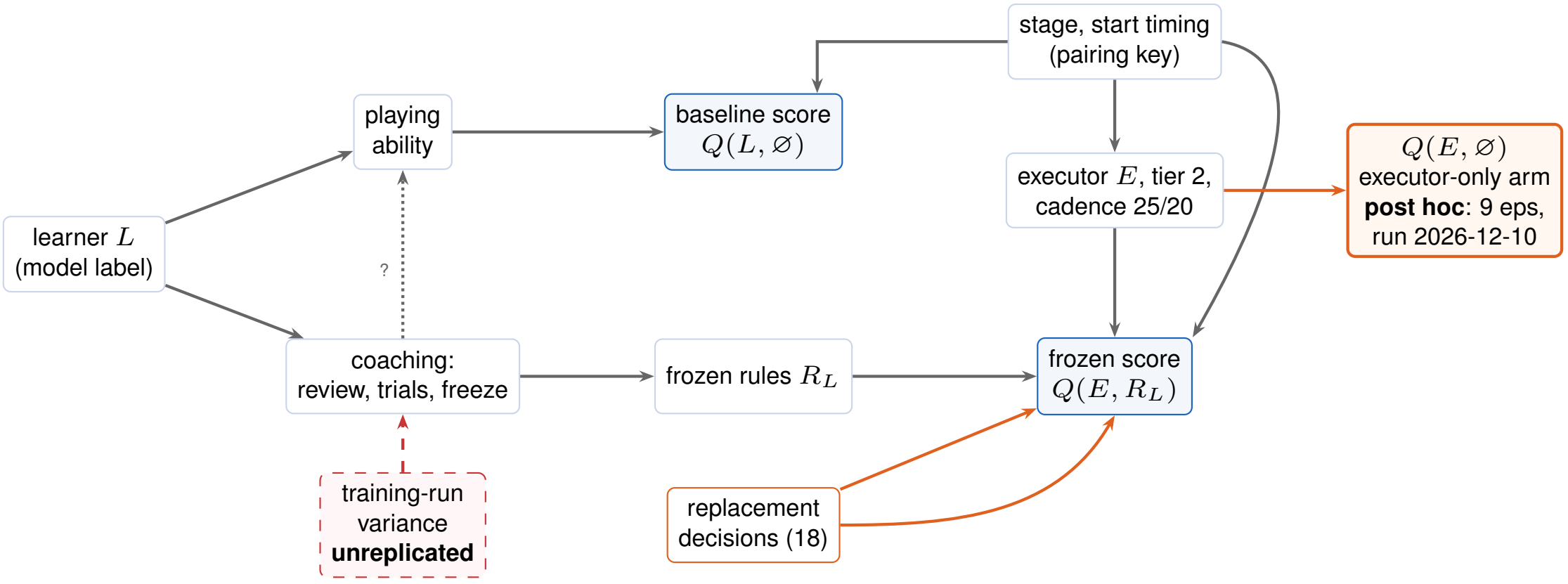
\begin{figure}[t]
\centering
\begin{tikzpicture}[font=\sffamily\scriptsize, node distance=0.8cm,
  v/.style={draw=cnline, fill=white, rounded corners=2pt, align=center, inner sep=3pt, minimum height=0.7cm},
  obs/.style={v, fill=cnlight, draw=cnblue},
  un/.style={v, dashed, draw=cnred, fill=red!3},
  e/.style={-{Stealth[length=4pt]}, thick, cngray}]
\node[v] (L) at (0,0) {learner $L$\\ (model label)};
\node[v] (A) at (3.0,1.15) {playing\\ ability};
\node[v] (C) at (3.0,-1.15) {coaching:\\ review, trials, freeze};
\node[obs] (B) at (6.3,1.15) {baseline score\\ $Q(L,\varnothing)$};
\node[v] (R) at (6.3,-1.15) {frozen rules $R_L$};
\node[obs] (F) at (9.7,-1.15) {frozen score\\ $Q(E,R_L)$};
\node[v] (E) at (9.7,0.6) {executor $E$, tier 2,\\ cadence 25/20};
\node[v] (T) at (9.7,2.0) {stage, start timing\\ (pairing key)};
\node[v, draw=cnorange, fill=orange!6, line width=0.8pt] (EO) at (12.9,0.6) {$Q(E,\varnothing)$\\ executor-only arm\\ \textbf{post hoc}: 9 eps,\\ run 2026-12-10};
\node[un] (RT) at (3.0,-2.55) {training-run\\ variance\\ \textbf{unreplicated}};
\node[v, draw=cnorange] (S) at (6.3,-2.55) {replacement\\ decisions (18)};
\draw[e] (L) -- (A); \draw[e] (L) -- (C); \draw[e] (A) -- (B); \draw[e] (C) -- (R); \draw[e] (R) -- (F);
\draw[e] (E) -- (F); \draw[e] (T) -| ($(B.north)+(0.6,0)$); \draw[e] (T) -- (E.north -| T.south) ; \draw[e] (T.east) to[out=-10,in=60] (F.north east);
\draw[e, cnorange] (E) -- (EO);
\draw[e, dashed, cnred] (RT) -- (C);
\draw[e, cnorange] (S) -- (F); \draw[e, cnorange] (S.east) to[out=0,in=-120] (F.south);
\draw[e, cngray, densely dotted] (C.north) to[out=90,in=-90] node[left, font=\sffamily\tiny, pos=0.4]{?} (A.south);
\end{tikzpicture}
\caption{\textbf{Data-generating process of the batch.} Blue boxes are observed. The baseline depends on the learner's playing ability. The frozen score depends on the learner only through its rules, and also on the executor, harness, and cadence. The orange box on the right is the executor-only arm, absent from the batch and run afterwards as a separate control (\cref{sec:c1}). The red dashed box is still missing. Orange at the bottom: replacement decisions select which attempt is included. The dotted arrow marks the open question of whether playing and coaching abilities are related. \Cref{fig:rtm} finds no positive association.}
\label{fig:dag}
\end{figure}

\Cref{fig:dag} draws the data-generating process. The learner's identity affects the baseline through its playing ability and affects the frozen score only through the rules it writes. The executor, harness tier, and decision cadence affect only the frozen side. Start timing and stage affect both sides, which is why pairing helps. The single training run per cell sits upstream of the rules and contributes variance that the conditional rank intervals do not capture. Replacement decisions are a selection node acting on the included episodes. Two arms are needed to identify $\rho_L$ robustly: an \emph{executor-only} arm, $Q(E,\varnothing)$ under the tier-2 harness with rule extraction disabled, and \emph{repeated training runs}. The first now exists as a post-hoc control (\cref{sec:c1}) and makes $\rho_L$ estimable conditional on each learner's single training run. The second is still missing.

\subsection{The executor-only arm: estimating both terms}
\label{sec:c1}
\paragraph{Design and provenance} On 2026-12-10, five days after the release, we ran control C1 of \cref{tab:recs}, which we had identified as the most important missing control. Gemini 4 Hydrogen played the three stages under the tier-2 harness with an empty rule pack (version v0: no skills, hints, or guidance) at the three sealed start timings, one episode per start, nine in total. The run used the same fixed host variant as the batch (\code{host\_v3\_fixcheck}), the same executor ID, the same provider channel, and \code{sample\_ticks}${}=25$, the cadence of 78 of the 81 frozen episodes. Rule extraction was off, and nothing carries information from one episode to the next. An empty-pack retest is therefore the quantity $Q(E,\varnothing)$ of \cref{eq:decomp}. The six practice episodes listed for C1 in \cref{tab:recs} cannot change it, because without rules nothing from practice reaches the retest. The nine episodes ran between 05:18 and 05:23 UTC, partly in parallel. None needed a boot fallback or a replay. These rows are not part of the pinned release, and we analyze them as a separate, dated control.

\paragraph{Integrity} We recomputed all nine scores from \code{max\_x} with \cref{eq:score} (9/9 exact) and checked each \code{max\_x} against the maximum position in the per-tick native log (9/9). We also confirmed in each \texttt{episode.json} that the pack is empty, and in each flow trace that every model call went to \code{gemini-4-hydrogen}. A check of jump transitions, included in the package, flags one A-button release lasting a single tick at the start of all three World 1-4 episodes, inside the opening short jump. Mario cleared the step in all three, so the event does not explain the outcomes (\cref{app:c1}).

\paragraph{The executor without rules} The stage means are 27.33 (1-1), 9.35 (2-1), and 11.36 (1-4), giving $Q(E,\varnothing) = 12.95$ (display 40.90). No episode clears a stage. An exact stratified bootstrap over the 27 resamples per stage (19{,}683 combinations) gives a 95\% interval of $[9.76, 14.71]$. The interval is wide because one episode dominates. At World 1-1 warm-up 11, the executor without rules reached $x{=}1996$ (43.87 points), further than any of the 18 learner episodes at that start, baseline or frozen. Without that episode $Q(E,\varnothing)$ would be 12.12.

\begin{table}[t]
\centering
\caption{\textbf{Decomposition of the phase difference with the executor-only arm.} $Q(L,\varnothing)$ = baseline $H$; $Q(E,\varnothing)$ = executor-only $H$ (shared by all learners); $Q(E,R_L)$ = frozen $H$. $\sigma_L = Q(E,\varnothing) - Q(L,\varnothing)$ is the executor swap and $\rho_L = Q(E,R_L) - Q(E,\varnothing)$ the rule effect; $\sigma_L + \rho_L = \dH_L$ exactly. The interval for $\rho_L$ is a 95\% percentile bootstrap that resamples episodes within stage on both sides (20{,}000 draws). $\uparrow$/$\downarrow$: interval excludes zero. The interval for the mean also resamples learners. It reflects episode and learner variation only, not retraining variance or drift between collection dates.}
\label{tab:decomp}
\small
\begin{tabular}{@{}l c c c r r r c@{}}
\toprule
Learner $L$ & $Q(L,\varnothing)$ & $Q(E,\varnothing)$ & $Q(E,R_L)$ & $\dH_L$ & $\sigma_L$ & $\rho_L$ & 95\% CI of $\rho_L$ \\
\midrule
\tabinput{tables/decomp.tex}
\bottomrule
\end{tabular}
\end{table}

\begin{figure}[t]
\centering
\includegraphics[width=\textwidth]{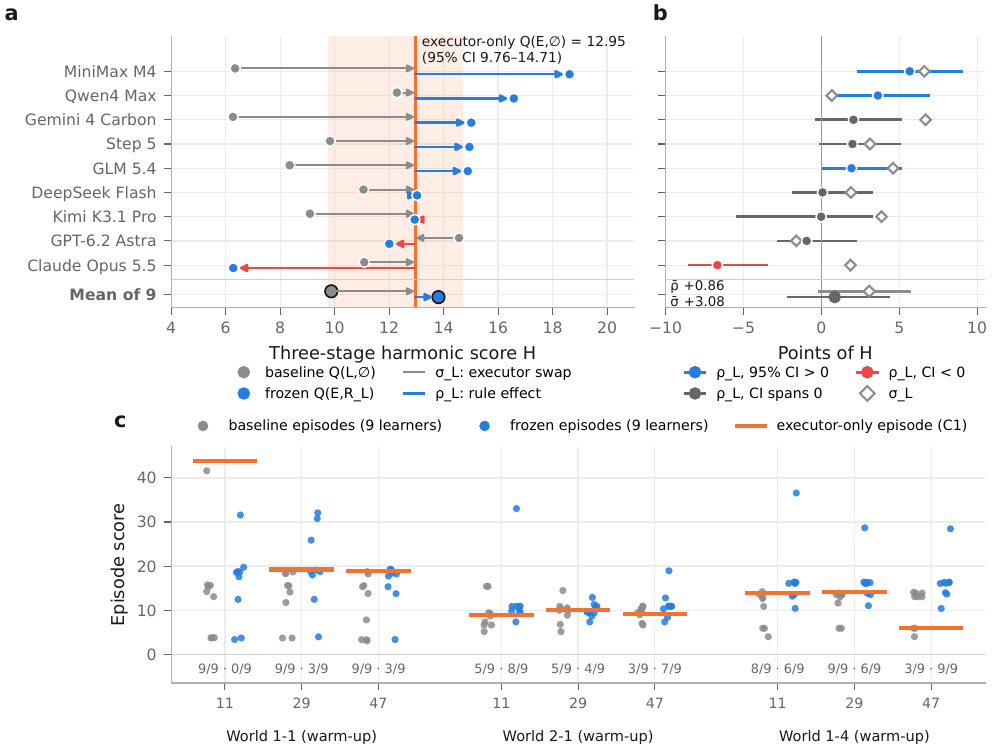}
\caption{\textbf{The executor-only arm splits the phase difference.} \textbf{(a)} For each learner, the gray arrow runs from its baseline $H$ to the executor-only $H$ (orange line; band = 95\% bootstrap interval), which is the executor swap $\sigma_L$. The colored arrow runs from there to its frozen $H$, which is the rule effect $\rho_L$ (blue if positive, red if negative). Learners in frozen-$H$ order. \textbf{(b)} $\rho_L$ with 95\% intervals and $\sigma_L$ (open diamonds). The bottom row shows means with intervals that also resample learners. \textbf{(c)} Episode level: at each of the nine matched starts, the single executor-only episode (orange bar) against the nine baseline (gray) and nine frozen (blue) episodes. Numbers under each start: baseline episodes below the C1 episode / frozen episodes above it.}
\label{fig:decomp}
\end{figure}

\paragraph{The split of the mean} \Cref{tab:decomp} and \cref{fig:decomp} give the decomposition. Of the mean phase difference of $+3.94$, the executor swap accounts for $\bar\sigma = +3.08$ (78.2\%) and the rule effect for $\bar\rho = +0.86$ (21.8\%). The point estimate supports the reading of \cref{sec:res-rtm} that the executor and harness dominate the mean gain. The uncertainty is large, however. The 95\% interval for $\bar\rho$ is $[-2.11, 4.29]$, that for $\bar\sigma$ is $[-0.13, 5.69]$, and the share of $\bar\sigma$ is not usefully bounded. Without the World 1-1 outlier the split would be $+2.24$ and $+1.69$. The data are therefore consistent with an executor swap that explains most of the mean. They cannot exclude a mean rule effect of several points, and they give no evidence that the average rule pack beats no rules, since $\bar\rho$ is positive in only 72.7\% of the bootstrap draws.

\paragraph{The episode-level view} The start-level comparison in \cref{fig:decomp}c is cleaner because it involves no aggregation. At the nine matched starts the C1 episode scores above 60 of the 81 baseline episodes (exact sign test $p = 1.7\times10^{-5}$), but above only 35 of the 81 frozen episodes, while 46 frozen episodes score higher ($p = 0.27$). As a player without rules, the executor beats most learners playing for themselves. Adding the learners' rules to the executor gives a near coin flip at the level of single episodes. Stage structure matters. Frozen episodes beat the C1 episode in 21 of 27 comparisons on World 1-4 and 19 of 27 on 2-1, but in only 6 of 27 on 1-1 (none at warm-up 11, where C1 had its outlier, and three of nine at each of the other two starts).

\paragraph{Learners} Six of nine point estimates of $\rho_L$ are positive. For three learners the interval excludes zero on the positive side: MiniMax M4 ($+5.67$, $[2.35, 9.03]$), Qwen4 Max ($+3.63$, $[0.48, 6.86]$), and GLM 5.4 ($+1.94$, $[0.14, 5.10]$). For Claude Opus 5.5 it excludes zero on the negative side ($-6.68$, $[-8.47, -3.50]$), which means that its rules made the executor worse than no rules. The remaining five intervals contain zero. These are nine simultaneous intervals without multiplicity adjustment. They condition on the one training run per cell, and they share one estimate of $Q(E,\varnothing)$, so their errors are positively correlated. A low draw of $Q(E,\varnothing)$ raises every $\rho_L$ at once. Two learners illustrate why $\dH$ is a poor learning score. Gemini 4 Carbon has the second-largest $\dH$ ($+8.75$), but 76\% of it is executor swap. Qwen4 Max has a modest $\dH$ ($+4.29$), but its rule effect is the second largest, because its own baseline (12.28) was already close to the executor's.

\paragraph{What the arm does not change} By Proposition~1, $\rho_L - \rho_{L'}$ equals the difference in frozen $H$, so the ranking by $\rho_L$ is the frozen-$H$ ranking (Kendall $\tau = 1$). The executor-only arm adds a zero point to that scale, which shows which rule packs beat no rules. It does not separate learners any better. Because $\sigma_L = Q(E,\varnothing) - Q(L,\varnothing)$, the strong association between baseline and $\dH$ (\cref{sec:res-rtm}) is now explicit. With a common executor-only term, a learner's baseline enters $\dH$ only through $\sigma_L$, and its correlation with $\sigma_L$ is $-1$ by construction. The remaining association is between baseline and $\rho_L$ ($r = -0.45$, the baseline--frozen correlation of \cref{fig:rtm}b).

\paragraph{Robustness and drift} Two checks bear on comparability across collection dates. First, Kimi K3.1 Pro froze the empty pack v0 on World 2-1 and 1-4 (the release documents this), so its six frozen episodes there use the same configuration as C1, five to six days earlier. The stage means agree closely on 2-1 (9.75 \vs 9.35) and less closely on 1-4 (13.78 \vs 11.36). Five of six matched episodes differ by at most 1.22 points. The sixth differs by 8.0: at 1-4 warm-up 47 the C1 episode died at $x{=}228$ (\cref{tab:kimirep}). The near-identical harmonic scores (Kimi 12.94, C1 12.95) are partly a coincidence. Kimi's World 1-1 pack was not empty, and its 1-1 mean (17.64) is far below C1's (27.33). Substituting C1's 1-1 mean would raise Kimi's $H$ to 14.17. Second, we cannot verify that the provider served the same model snapshot on 2026-12-10 as on 2026-12-04 (recommendation C7). Drift enters $\sigma_L$ and $\rho_L$ with opposite signs and leaves $\dH_L$ unchanged. The replication suggests that drift is not large compared with episode noise, but six episodes cannot bound it tightly.

\finding{\textbf{An executor-only arm attributes most of the mean gain to the executor, but cannot show that the average rule pack helps.} Without rules the executor scores $H = 12.95$, above the baselines of eight of nine learners and above 60 of 81 baseline episodes. Of the mean $\dH = +3.94$, $+3.08$ is executor swap and $+0.86$ rule effect (95\% CI $[-2.11, 4.29]$). Three rule packs credibly beat no rules (MiniMax M4, Qwen4 Max, GLM 5.4) and one credibly hurts (Claude Opus 5.5). The arm is post hoc, has one episode per start, and shares its error with every learner.}

\subsection{Supported and unsupported uses}
\Cref{tab:uses} turns the analysis into a list of uses. We distinguish \emph{supported} uses (directly identified by the batch), \emph{conditional} uses (supported under stated assumptions), and \emph{unsupported} uses (requiring data the batch does not contain).

\begin{table}[t]
\centering
\caption{\textbf{What the three-stage batch supports}, with the post-hoc executor-only arm of \cref{sec:c1}. \cmark\ = supported; \pmark\ = conditional on the stated assumption; \xmark\ = unsupported, requires new data.}
\label{tab:uses}
\small
\begin{tabularx}{\textwidth}{@{}Y c Y@{}}
\toprule
Use & Status & Basis or missing ingredient \\
\midrule
Recompute any published score, aggregate, or rank interval & \cmark & \cref{tab:integrity}; model-free \\
Describe the configuration contrast (learner alone \vs executor with learner's rules) & \cmark & 81 matched starts; \cref{tab:inference} \\
Compare rule packs under the shared executor (frozen $H$ across learners) & \cmark & Proposition 1; conditional on one training run per cell \\
Disclose fault handling and its leverage on the leaderboard & \cmark & replay ledger; \cref{sec:res-replays} \\
Split mean $\dH$ into executor swap and rule effect & \pmark & post-hoc executor-only arm (\cref{sec:c1}): $\bar\sigma = +3.08$, $\bar\rho = +0.86$, wide intervals; assumes no drift between dates \\
Say which rule packs beat no rules under the executor & \pmark & $\rho_L$ intervals exclude zero for 4 of 9 learners (3 above, 1 below); one training run, one C1 episode per start \\
Claim that the average learner's rules improve play & \xmark & $\bar\rho$ interval $[-2.11, 4.29]$ spans zero \\
Rank learners by ``learning ability'' using $\dH$ & \xmark & confounded with playing ability (Proposition 2) \\
Claim generalization to new stages or games & \xmark & retest stages are training stages; the historical World 1-2 test has two episodes per arm (\cref{sec:w11-cross}) \\
Claim robustness of a learner's rules to retraining & \xmark & one training run per cell; intervals omit retraining variance \\
Rank general model capability or model families & \xmark & three stages, one executor, recorded labels only \\
Evidence of recursive self-improvement & \xmark & learning procedure fixed; only rules change \\
Treat zero clears as refuting cross-episode learning & \xmark & absence of clears is not evidence of absence; historical batch shows clears are possible \\
\bottomrule
\end{tabularx}
\end{table}

\subsection{Threats to validity}
\label{sec:threats}
\textbf{Internal validity.} Player, rules, harness tier, cadence, and practice exposure change together (\cref{tab:fixed}). Replacement decisions were made after observing failures, without a pre-registered threshold. The learner selects its own checkpoint, which may favor versions that did well at the practice timings. The executor-only arm was collected five to six days after the batch, so any provider drift in between is attributed to $\sigma_L$ and, with the opposite sign, to $\rho_L$.
\textbf{Construct validity.} The episode score measures horizontal progress before death or stall, which is a narrow notion of skill. Movement backward, coin collection, and enemy defeat earn nothing, and the harmonic aggregate encodes a preference for balance. The display scale was chosen after collection.
\textbf{Statistical conclusion validity.} With nine learners and one training run per cell, learner-level inference has little power~\citep{card2020}, and start-level resampling understates uncertainty about learners. Episode-level p-values treat pairs as exchangeable, which the nesting violates. The executor-only arm has one episode per start, and its estimation error is shared by every $\rho_L$.
\textbf{External validity.} Three stages of one 1985 platformer, one executor, and one snapshot of nine hosted models are a narrow slice of the space of games and agents. Provider models drift~\citep{chatgptdrift}, and the labels are not immutable snapshots.

\subsection{Corroborating artifact: CAIRNFALL acceptance}
\label{sec:cairnfall}
The upstream framework publishes a second, independently structured self-learning artifact, which we checked at the byte level as a cross-check of the release practices. It is not part of the PlayBench data~\citep{cairnfallparity}. In CAIRNFALL, an original real-time boss-ladder game built on Godot, a learner model (GPT-6.2 Astra) started from empty knowledge. It wrote per-tick control rules over 18 training games and 21 paired replay trials, then froze controller v8. A DeepSeek GameAgent, renewing offense reservations, played 30 sealed-seed acceptance games against the final boss. We recomputed the SHA-256 of the freeze record, the acceptance protocol, and the revealed seed file. All three match their published commitments. The seed commitment was published after the freeze and before the first acceptance game, and the seeds were revealed afterwards. The 30 seeds are unique and disjoint from the published training seeds. Every game record carries the freeze hash. The ledger recounts to 28 wins and 2 losses, all on the first attempt (Wilson 95\% interval $[0.787, 0.982]$; Clopper--Pearson $[0.779, 0.992]$)~\citep{wilson1927,clopper1934}. Its design differs from PlayBench in several ways. Seeds were sealed by hash commitment, which PlayBench's same-stage timings do not need. The learner could read the game's source and train on the acceptance boss. No concurrent comparator was run. Finally, the 20/30 acceptance bar is an operational threshold and not a statistical non-inferiority test against a historical 30/30 obtained on a modified build. CAIRNFALL shows that the framework's freeze-and-commit procedure works end to end, but it adds no evidence about Mario. The companion framework report analyzes it in depth.

\section{Recommendations for Future Batches}
\label{sec:recs}

The batch was not designed as a causal experiment, and we do not reinterpret it as one. However, each of its gaps corresponds to a control that the next batch can add at moderate cost. \Cref{tab:recs} lists these controls together with the claim that each one makes testable. They follow standard practice in controlled experimentation~\citep{kohavi2009,kohavi2020}, RL evaluation~\citep{machado2018,henderson2018,agarwal2021}, and agentic benchmark design~\citep{abc,agentsmatter,betterbench}.

\begin{table}[t]
\centering
\caption{\textbf{Controls for a causal self-learning batch.} Cost is in additional episodes per learner per stage unless stated. ``Unlocks'' names the claim that becomes identifiable. C1 has since been run as a post-hoc control, and C11 comes from the short-task population of \cref{sec:short}.}
\label{tab:recs}
\footnotesize
\begin{tabularx}{\textwidth}{@{}l Y l Y@{}}
\toprule
\# & Control & Cost & Unlocks \\
\midrule
C1 & \textbf{Executor-only arm}: Hydrogen, tier 2, empty rules, extraction disabled; \emph{run post hoc (\cref{sec:c1}); next time concurrently, $\geq 3$ episodes per start} & +9 (shared across learners) & rule effect $\rho_L$ and the executor-swap term (\cref{eq:decomp}) \\
C2 & \textbf{Learner-as-executor arm}: each learner executes its own frozen rules & +3 & separates rule quality from executor fit; tests whether players and coaches agree \\
C3 & \textbf{Held-out stages}: freeze on training stages, evaluate on unseen stages (e.g.\ 1-2, 3-1) with the same tier and a no-rule control on the same route (cf.\ \cref{sec:w11-cross}) & +3 per held-out stage & transfer claims \\
C4 & \textbf{Repeated training runs}: $\geq 3$ independent runs per learner and stage & $\times 3$ training & retraining variance; robust rank intervals \\
C5 & \textbf{Matched cadence and tier}: identical \code{sample\_ticks} and tier in compared arms, recorded per row in the CSV & none & removes a bundled factor \\
C6 & \textbf{Pre-registered fault rules}: fault predicates, log thresholds, replay cap, and the original-attempt link registered before collection & none & bounds analyst discretion; makes worst-case analysis unnecessary \\
C7 & \textbf{Model identity}: provider snapshot IDs, request timestamps, and sampling settings per episode & none & reproducibility over provider drift~\citep{chatgptdrift} \\
C8 & \textbf{Latency and first-input fields}: per-decision latency and first effective input frame & none & separates speed from judgment; diagnoses floors like the 6.17 bare tier \\
C9 & \textbf{Sealed timings by commitment}: publish a hash of the timing/seed set before training & none & blind evaluation in the strict sense \\
C10 & \textbf{Pre-registered analysis}: estimand, unit, test, and aggregation fixed before collection~\citep{nosek2018,chambers2013} & none & confirmatory p-values \\
C11 & \textbf{Budget-matched arms}: compare any harness or learning loop with independent retries under the same attempt cap, and report its first attempt separately & $\times 2$ attempts & separates scaffolding from attempt budget (\cref{sec:short}) \\
\bottomrule
\end{tabularx}
\end{table}

\paragraph{Sample size} We also estimated how many learners the learner-level question would need. In this batch the nine $\dH_\ell$ have mean 3.94 and standard deviation 5.29 (standardized effect 0.74). Detecting a mean effect of that size at $\alpha = 0.05$ with 80\% power using a one-sample $t$-test on learner-level differences requires about 17 learners. The rule effect is the harder target. The nine $\rho_L$ of \cref{tab:decomp} have mean 0.86 and standard deviation 3.47 (standardized effect 0.25). Treating $Q(E,\varnothing)$ as known, the same test would need about 130 learners, and the uncertainty of the executor-only arm itself would add to that. A batch designed to detect an average rule effect should therefore increase the number of episodes per learner and run the executor-only arm with several episodes per start, in addition to adding learners. Small batches are still useful, as long as their results are reported at the right unit of analysis.

\paragraph{Reporting} We recommend that future PlayBench releases report frozen $H$ as the primary leaderboard quantity (Proposition 1), $\dH$ only alongside baseline $H$, the rule effect $\rho_L$ with its interval whenever an executor-only arm exists, both the episode-level and the learner-level inference of \cref{tab:inference}, and the worst-case replay variant. The display transform should either be fixed before collection or dropped.

\paragraph{Beyond Mario} The protocol is game-agnostic. A new game needs programmable resets, start timings or seeds, an automatic terminal-state check, and a pinned build~\citep{rsiplay}. The framework already lists candidate titles and control layers, and its admission criteria are the same ones that make a PlayBench batch auditable.

\section{Limitations, Ethics, and Broader Impact}
\label{sec:limits}

\paragraph{Limitations of this report} Most of our analyses are offline. We recomputed public rows, verified hashes, and ran the release's verification targets, but we did not re-run the batch itself. We checked the two post-hoc control runs against their native logs, but we cannot rule out provider drift between collection dates. We did not byte-verify the 324 recordings in the release ZIP, and did not read \texttt{episode.json} for per-episode cadence. Several statistics are computed on very small units, namely nine learners, three timings, and one training run per cell. We report them with intervals and point out where they are fragile. Our sensitivity variants were fixed before we computed them but were not preregistered. The decomposition in \cref{eq:decomp} is an identity, and its terms are only as interpretable as the assumption that the harness and practice exposure are attached to the executor side. Finally, this report is written by the team that built the benchmark, and we release the data and verification scripts so that others can check our conclusions.

\paragraph{Ethics and information access} The batch involves no human subjects and no personal data. Learners had access to their own episode records and replay trials. Whether any learner could read game memory or source beyond the structured observation is governed by the harness, and the three-stage specification does not grant source access. Game footage in the release and in this report's figures belongs to its rights holders and is reproduced at preview resolution for research documentation. No ROM is distributed. Code is released under Apache-2.0 and original documents and data under CC BY 4.0. Model names are labels recorded at collection time and are neither endorsements nor authenticated product versions.

\paragraph{Broader impact} Benchmarks that announce percentage gains from ``self-learning'' can shape expectations about autonomous improvement in AI systems. We think the main point of this report applies beyond this batch. A before/after gain from a learning loop should be treated as a configuration contrast until an executor-only arm, held-out tasks, and repeated training runs show otherwise. We also encourage other benchmarks to release the original failed attempts alongside their replacements.

\section{Conclusion}
\label{sec:conclusion}
RSIGames-PlayBench releases a complete, recomputable batch of real-time game episodes under a Learner-as-Coach protocol. Nine models play three Super Mario Bros.\ stages, coach a shared executor through rule revision, and freeze their rules for a retest at matched start timings. Every number in the release recomputes exactly. The frozen executor beats the learners' own play at most matched starts, especially in Worlds 1-1 and 1-4, and the mean harmonic score rises by about 40\%. Our analysis shows where this gain comes from. At the level of learners the evidence is suggestive ($p = 0.0625$, cluster CI $[0.68, 7.12]$). Frozen performance is essentially unrelated to the learners' own play, and the phase difference equals a rule effect plus an executor swap. A post-hoc executor-only arm attributes most of the mean to the swap ($+3.08$ of $+3.94$). It leaves the mean rule effect uncertain ($+0.86$, 95\% CI $[-2.11, 4.29]$) and separates three rule packs that beat no rules from one that hurts. Comparisons of frozen scores across learners do identify differences between rule packs under the shared executor, so frozen $H$ is the more meaningful leaderboard quantity. The historical World 1-1 batch adds a negative control, a bare tier that collapses to a single value, and a cautionary case of rules that clear at one start timing and fail at three nearby ones. Its new World 1-2 control shows a cross-world gain that comes from one avoided early death. The archived short tasks show the same pattern for harnesses, where the harness and independent retries tie at an equal attempt budget. We recommend using the release as an auditable reference snapshot and as a template for the controlled study in \cref{tab:recs}, which a claim that models learn from their own play would require.

\section*{Acknowledgments}
\addcontentsline{toc}{section}{Acknowledgments}
{\sloppy We thank the contributors acknowledged in the RSIGames-Play repository, the maintainers of \nolinkurl{gym-super-mario-bros}, \nolinkurl{nes-py}, Gymnasium, and MiniGrid, and the authors of the open control layers referenced by the framework.\par}

\phantomsection
\addcontentsline{toc}{section}{References}
\bibliography{refs}

\clearpage
\appendix
\renewcommand{\thefigure}{S\arabic{figure}}
\renewcommand{\thetable}{S\arabic{table}}
\setcounter{figure}{0}
\setcounter{table}{0}
\appendixcontents
\section{Field Dictionary}
\label{app:fields}

\paragraph{Three-stage ledger (\texttt{runs.csv})} The unique key is $(\code{model}, \code{stage}, \code{phase}, \code{episode})$, and each key keeps only the last included record. Baseline and frozen retests reuse episode labels, so joins and filenames must include the phase.

\begin{longtable}{@{}p{3.6cm}p{11.6cm}@{}}
\toprule
Column & Meaning \\
\midrule
\endhead
\code{model} & Batch model identifier: the learner ID in tier 2 and the player ID in tier 1 (\cref{app:labels}). \\
\code{stage} & SMB1 level: \code{1-1}, \code{2-1}, or \code{1-4}. \\
\code{phase} & \code{evaluation} = baseline (tier 1); \code{training} = self-learning (tier 2); \code{blind} = same-stage frozen retest (tier 2). The last is the original on-disk identifier. \\
\code{episode} & \code{eval\_STAGE\_s1/s2/s3} for baseline and frozen retests; \code{r01-STAGE} through \code{r06-STAGE} for training. \\
\code{warmup\_ticks} & Frames advanced before control starts (the start timing). \\
\code{score} & Included episode score (0--100) before any cross-stage aggregation. \\
\code{cleared} & 1 = stage cleared, 0 = unfinished. All 324 rows have 0. \\
\code{max\_x} & Furthest horizontal position reached, in game coordinates. \\
\code{active\_play\_ticks} & Active play ticks, used only by the clear speed bonus. \\
\code{hurt\_count} & Damage events during the run. \\
\code{final\_power\_level} & Final form: 0 small Mario; $\geq$1 powered up. \\
\code{result} & Terminal label: \code{mario\_died}, \code{stalled\_limit}, or \code{stopped}. A terminal label alone does not identify an infrastructure fault. \\
\code{supplemental\_replay} & 1 = the included episode came from a supplemental run; 0 = unflagged. Join to \texttt{replays.csv} on the full key. \\
\code{video} & MP4 path relative to the extracted release ZIP; the same directory holds \texttt{episode.json} and \texttt{result.json}. \\
\bottomrule
\end{longtable}

\paragraph{Replay ledger (\texttt{replays.csv})} One row per flagged run. The first four columns are the join key. \code{original\_score} and \code{original\_result} come from \code{original\_evidence} (a path inside the ZIP). \code{replacement\_score}, \code{warmup\_ticks}, and \code{rule\_version} describe the included attempt. \code{reason} names the published replay category, evidenced by \code{replay\_evidence}. The ledger is an audit trail and contributes no additional episodes to scoring.

{\sloppy\paragraph{Historical World 1-1 ledger} Columns: \code{tier}, \code{model}, \code{phase}, \code{learning\_rounds}, \code{world}, \code{seed}, \code{score}, \code{furthest\_x}, \code{original\_mp4\_sha256}, \code{decision\_model}, \code{rule\_model}, \code{rule\_version}, \code{train\_seed}, \code{start\_x}, \code{warmup\_frames}, \code{harness\_version}, \code{mean\_decision\_latency\_ms}, \code{first\_input\_frame}, \code{cleared}, \code{final\_tick}, \code{published\_video\_url}. Latency and first-input columns are empty in all 120 rows.\par}

\section{Complete Tables}
\label{app:tables}

\begin{table}[h]
\centering
\caption{\textbf{Stage means and display scores by learner.} Baseline and frozen stage means (three episodes each), and the post-hoc display scores $D$ (\cref{eq:display}). The last row averages all 81 episodes of each phase and stage.}
\label{tab:stagemeans}
\footnotesize
\begin{tabular}{@{}l ccc ccc ccc@{}}
\toprule
 & \multicolumn{3}{c}{Baseline stage mean} & \multicolumn{3}{c}{Frozen stage mean} & \multicolumn{3}{c}{Display score} \\
\cmidrule(lr){2-4}\cmidrule(lr){5-7}\cmidrule(l){8-10}
Learner & 1-1 & 2-1 & 1-4 & 1-1 & 2-1 & 1-4 & Base & Frozen & $\Delta$ \\
\midrule
\tabinput{tables/stagemeans.tex}
\bottomrule
\end{tabular}
\end{table}

\begin{table}[h]
\centering
\caption{\textbf{Training episodes per learner and stage} (Hydrogen executes; the learner revises rules between episodes). r1--r6 use warm-ups 0, 8, 16, 24, 32, 40. ``Base'' and ``Frozen'' are the stage means of the corresponding three-episode phases.}
\label{tab:trainingfull}
\footnotesize
\setlength{\tabcolsep}{4pt}
\begin{tabular}{@{}l c c cccccc c c@{}}
\toprule
Learner & Stage & Base & r1 & r2 & r3 & r4 & r5 & r6 & Train mean & Frozen \\
\midrule
\tabinput{tables/training-full.tex}
\bottomrule
\end{tabular}
\end{table}

\begin{table}[h]
\centering
\caption{\textbf{Complete supplemental-replay ledger} (18 rows). ``Version'' and ``Warm-up'' describe the included attempt.}
\label{tab:replaysfull}
\footnotesize
\setlength{\tabcolsep}{3.5pt}
\resizebox{\textwidth}{!}{%
\begin{tabular}{@{}l c l l c l l c c c@{}}
\toprule
Learner & Stage & Phase & Episode & Original & Original result & Reason & Version & Warm-up & Included \\
\midrule
\tabinput{tables/replays.tex}
\bottomrule
\end{tabular}}
\end{table}

\begin{table}[h]
\centering
\caption{\textbf{Historical World 1-1: bare and basic tiers} for fifteen in-game models at timings s1/s2/s3 (warm-ups 11/29/47). The last column is the basic-tier mean minus the bare floor.}
\label{tab:w11basic}
\footnotesize
\begin{tabular}{@{}l c c c c@{}}
\toprule
Model (recorded label) & Bare s1 / s2 / s3 & Basic s1 / s2 / s3 & Basic mean & $-$ bare \\
\midrule
\tabinput{tables/w11-basic.tex}
\bottomrule
\end{tabular}
\end{table}

\clearpage
{\footnotesize
\setlength{\tabcolsep}{4pt}
\begin{longtable}{@{}l c l c c c c c c@{}}
\caption{\textbf{All 81 matched starts.} Baseline (learner plays) and frozen retest (Hydrogen with the learner's frozen rules) at the same stage and start timing. R = frozen side is a supplemental replay. Sorted by learner (frozen-$H$ order), stage, and timing.}\label{tab:pairsfull}\\
\toprule
Learner & Stage & Start (warm-up) & Base score & Base $x$ & Frozen score & Frozen $x$ & $\delta$ & \\
\midrule
\endfirsthead
\toprule
Learner & Stage & Start (warm-up) & Base score & Base $x$ & Frozen score & Frozen $x$ & $\delta$ & \\
\midrule
\endhead
\bottomrule
\endfoot
\tabinput{tables/pairs-full.tex}
\end{longtable}
}

\section{Additional Figures and Case Galleries}
\label{app:figs}

\begin{figure}[h]
\centering
\includegraphics[width=\textwidth]{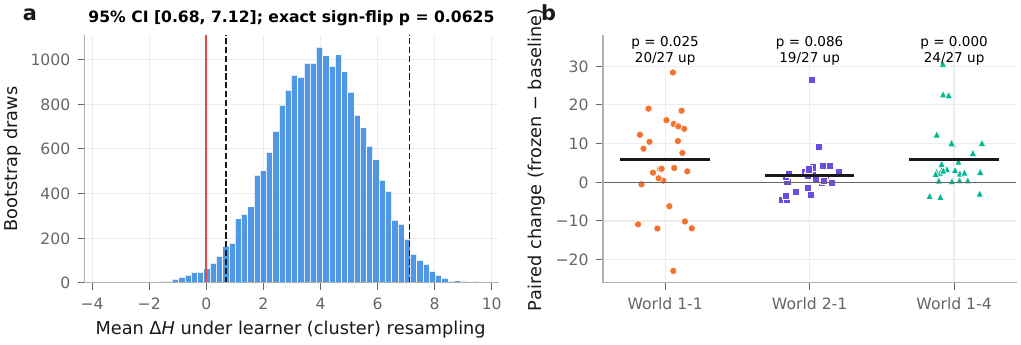}
\caption{\textbf{Learner-level and stage-level inference.} \textbf{(a)} Distribution of the mean $\dH$ under 20{,}000 cluster-bootstrap draws over learners. Dashed lines mark the percentile 95\% interval $[0.68, 7.12]$ and the red line zero. The exact sign-flip test over all $2^9$ sign assignments of the nine $\dH_\ell$ gives $p = 0.0625$. \textbf{(b)} Paired changes by stage with means (bars), Wilcoxon p-values, and counts of improved pairs.}
\label{fig:supp-inference}
\end{figure}

\begin{figure}[p]
\centering
\includegraphics[width=0.96\textwidth]{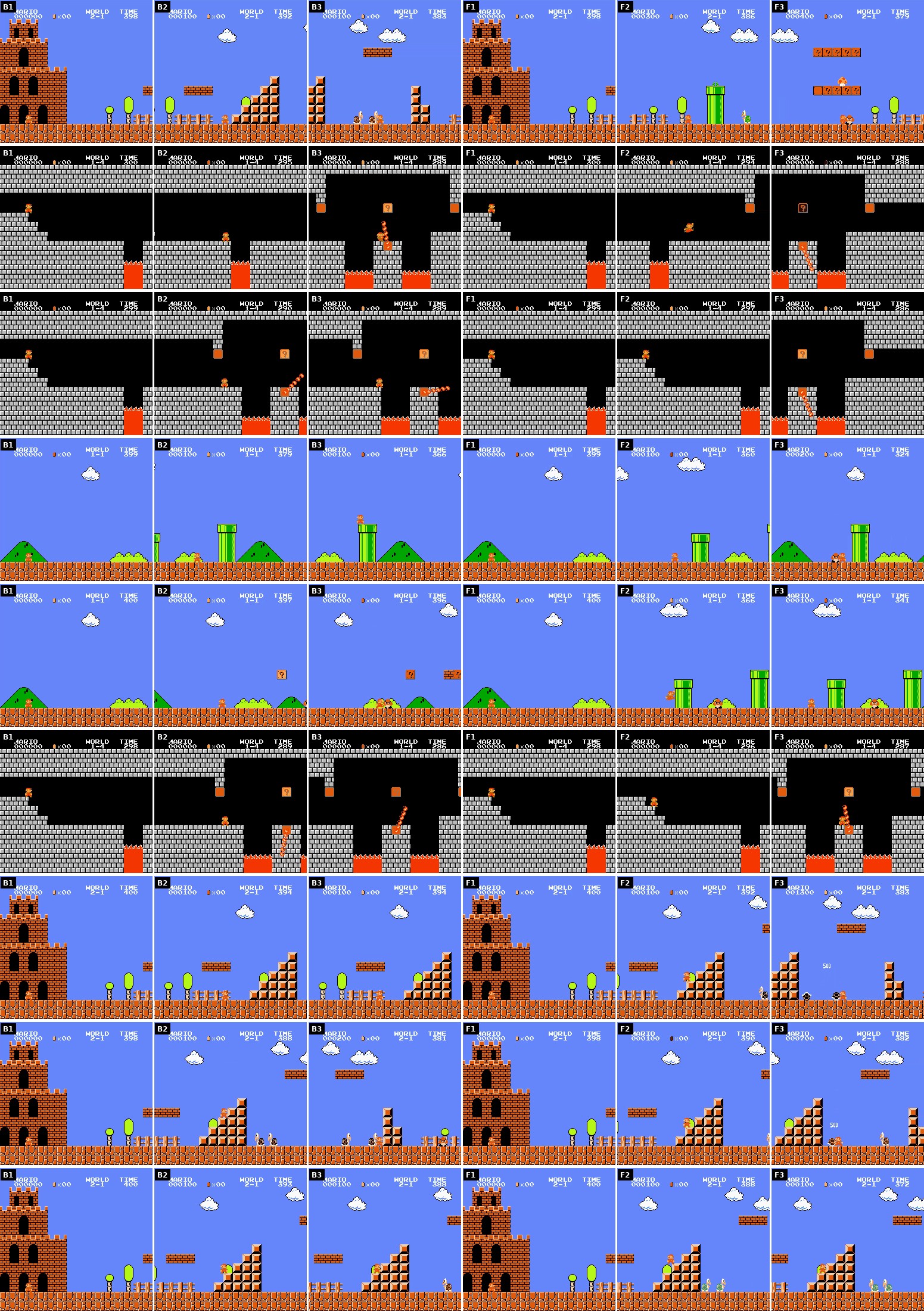}
\caption{\textbf{The median matched start of each learner.} One row per learner in frozen-$H$ order: MiniMax M4 (2-1 s3, $\delta{=}+9.08$), Qwen4 Max (1-4 s1, $+2.48$), Gemini 4 Carbon (1-4 s2, $+4.77$), Step 5 (1-1 s2, $+3.48$), GLM 5.4 (1-1 s1, $+8.68$), DeepSeek Flash (1-4 s3, $+0.57$), Kimi K3.1 Pro (2-1 s1, $+4.31$), GPT-6.2 Astra (2-1 s3, $-2.49$), Claude Opus 5.5 (2-1 s1, $+0.71$). Each row shows three frames of the baseline (B1--B3; the learner plays) and three of the frozen retest (F1--F3; Hydrogen plays). The median is the fifth of nine pairs sorted by episode-score change, with ties broken by stage order and timing, as in the release.}
\label{fig:supp-medians}
\end{figure}

\begin{figure}[t]
\centering
\includegraphics[width=0.95\textwidth]{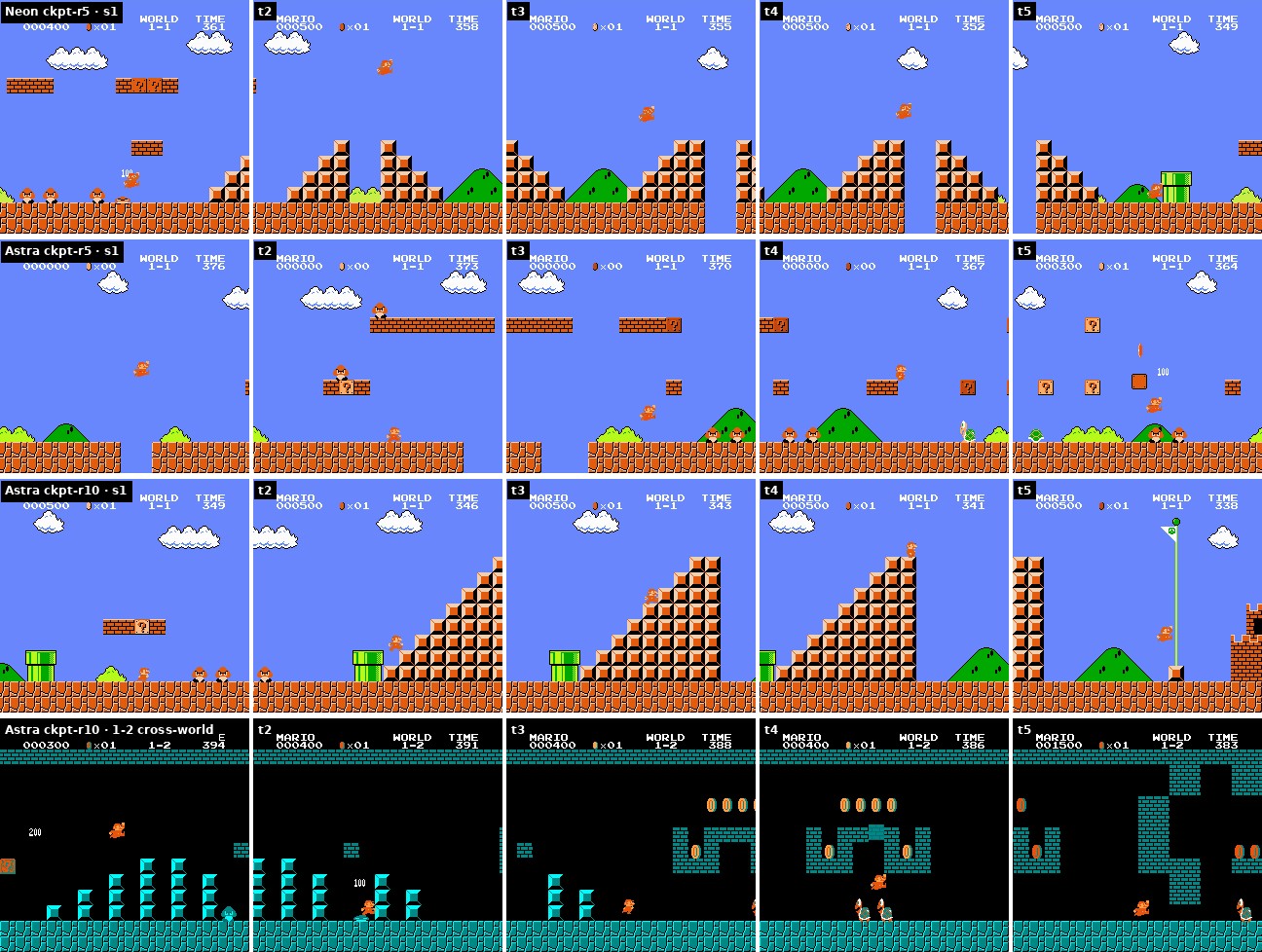}
\caption{\textbf{Historical World 1-1 frozen-rule retests} (DeepSeek executes). Rows: Gemini 4 Neon \code{ckpt-r5} on 1-1 s1 (67.24), GPT-6.2 Astra \code{ckpt-r5} on 1-1 s1 (40.04), Astra \code{ckpt-r10} on 1-1 s1 (98.50, clear), and Astra \code{ckpt-r10} on the cross-world 1-2 test (19.76). Five evenly spaced frames per run.}
\label{fig:supp-w11-retests}
\end{figure}

\begin{figure}[t]
\centering
\includegraphics[width=0.85\textwidth]{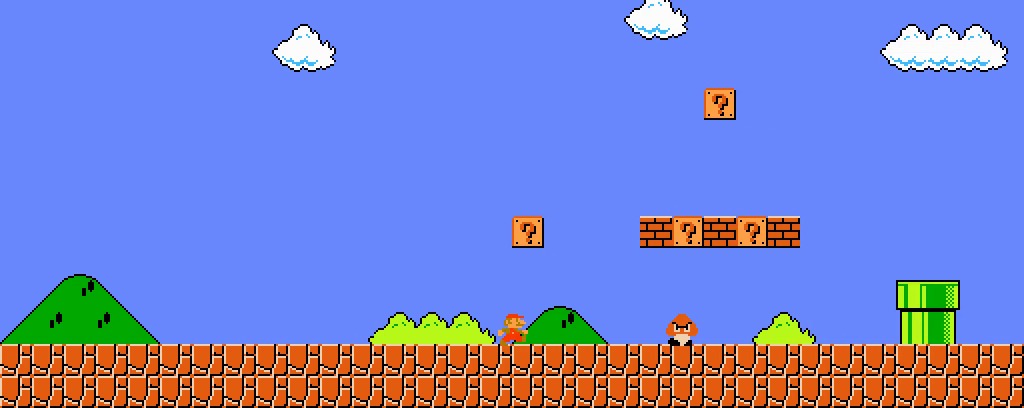}
\caption{\textbf{World 1-1 panorama} used in the release's documentation. Episode scores map furthest $x$ along this panorama to points (\cref{eq:score}), and the bare tier's floor ($x{=}315$) lies at the first Goomba near the left edge.}
\label{fig:supp-panorama}
\end{figure}

\clearpage
\section{Post-Hoc Control Runs (2026-12-10)}
\label{app:c1}

We ran two control runs after the batch to fill gaps that the release had listed as missing. Neither is part of the pinned commit. Both runs kept result files, per-tick native logs, operation logs, flow traces with every model call, and 30 fps recordings. \Cref{tab:supp-prov} records their provenance and what we verified.

\begin{table}[h]
\centering
\caption{\textbf{Provenance of the post-hoc controls and the archived short-task population.} Times are UTC from the flow traces. ``Model calls'' counts the model IDs recorded in the traces.}
\label{tab:supp-prov}
\footnotesize
\begin{tabularx}{\textwidth}{@{}l Y Y Y@{}}
\toprule
 & Executor-only arm (C1) & World 1-2 no-rule control & Short-task archive (\texttt{smb1-v2}) \\
\midrule
Used in & \cref{sec:c1} & \cref{sec:w11-cross} & \cref{sec:short} \\
Collected & 2026-12-10, 05:18--05:23, partly parallel & 2026-12-10, 04:11--04:19, sequential & 2026-12-02 \\
Player & \code{gemini-4-hydrogen} (all calls in 9/9 traces) & \code{deepseek-chat} via the provider's API (all calls in 2/2 traces); label \code{deepseek-v4.1-flash-1017} & 15 labels; top five in three arms \\
Host, tier & \code{host\_v3\_fixcheck} (same as the batch), tier 2, \code{sample\_ticks} 25 & basic host of the World 1-1 batch, tier 1, \code{sample\_ticks} 30 & \texttt{smb1-v2} runner; four-frame visual observation \\
Rules & empty pack v0 (no skills, hints, guidance) & empty rule set & none (bare) / visual Harness \\
Units & 9 episodes; 0 boot fallbacks, 0 replays & 2 episodes & 531 attempts \\
Verified & 9/9 scores from \code{max\_x}; 9/9 \code{max\_x} against native logs; pack and model IDs & 2/2 scores; model IDs; empty rules & 531/531 outcomes rescored; summary identical; 6/6 unit tests; archived matrix 100/100 cells \\
Not verifiable & provider snapshot on 12-10 \vs 12-04 & snapshot and route differ from the batch & prompts, serving settings, save-state hashes \\
\bottomrule
\end{tabularx}
\end{table}

\begin{table}[h]
\centering
\caption{\textbf{All nine executor-only episodes.} Ticks = active play ticks; Cmds = model decisions; Idle = ticks with an idle guard from the host; Stops = automatic early stops of a run action; A-rel. = single-tick A-button releases inside one action flagged by the jump check; Wall = seconds.}
\label{tab:c1eps}
\small
\begin{tabular}{@{}c c r r l r r r r c r@{}}
\toprule
Stage & Warm-up & Score & Max $x$ & Result & Ticks & Cmds & Idle & Stops & A-rel. & Wall \\
\midrule
\tabinput{tables/c1-episodes.tex}
\bottomrule
\end{tabular}
\end{table}

\begin{figure}[h]
\centering
\includegraphics[width=0.94\textwidth]{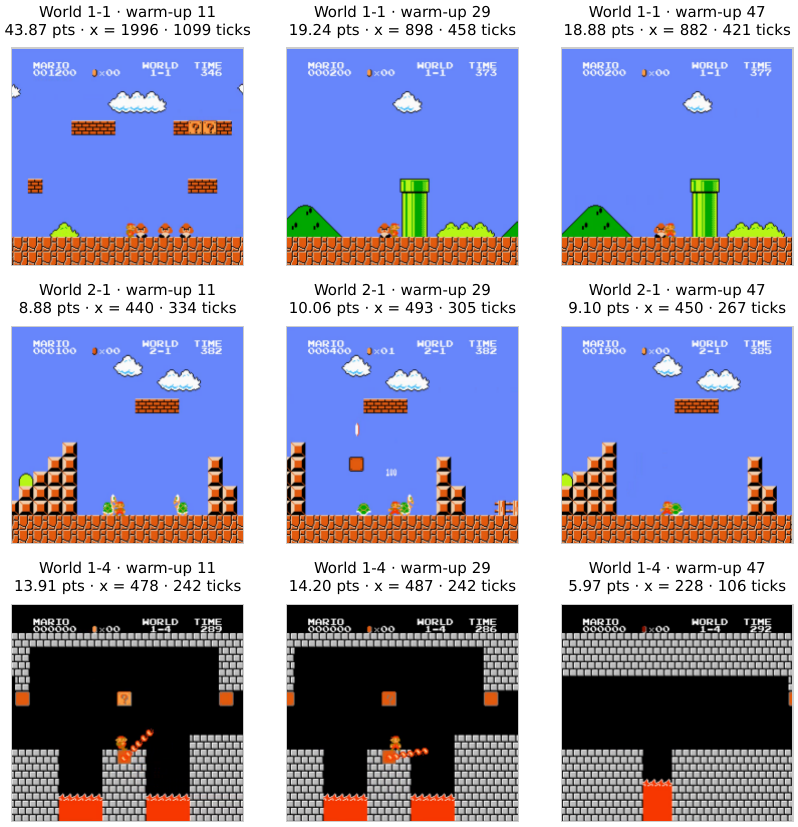}
\caption{\textbf{Final frames of the nine executor-only episodes} (game area of the 30 fps recordings; Hydrogen with no rules). All nine end with \code{mario\_died}. World 1-1 warm-up 11 (top left) is the outlier that reaches $x{=}1996$ before running into a group of three Goombas. On World 1-4 warm-up 47 (bottom right) Mario falls into the first pit.}
\label{fig:c1-frames}
\end{figure}

\begin{table}[h]
\centering
\caption{\textbf{Same configuration, two dates.} Kimi K3.1 Pro froze the empty pack v0 on World 2-1 and 1-4, so its frozen episodes there (collected for the batch) and the executor-only episodes (2026-12-10) both have Hydrogen playing with no rules at the same starts.}
\label{tab:kimirep}
\small
\begin{tabular}{@{}c c c c r@{}}
\toprule
Stage & Warm-up & Kimi frozen (v0, batch) & C1 (2026-12-10) & C1 $-$ Kimi \\
\midrule
\tabinput{tables/kimi-rep.tex}
\bottomrule
\end{tabular}
\end{table}

\begin{figure}[t]
\centering
\includegraphics[width=\textwidth]{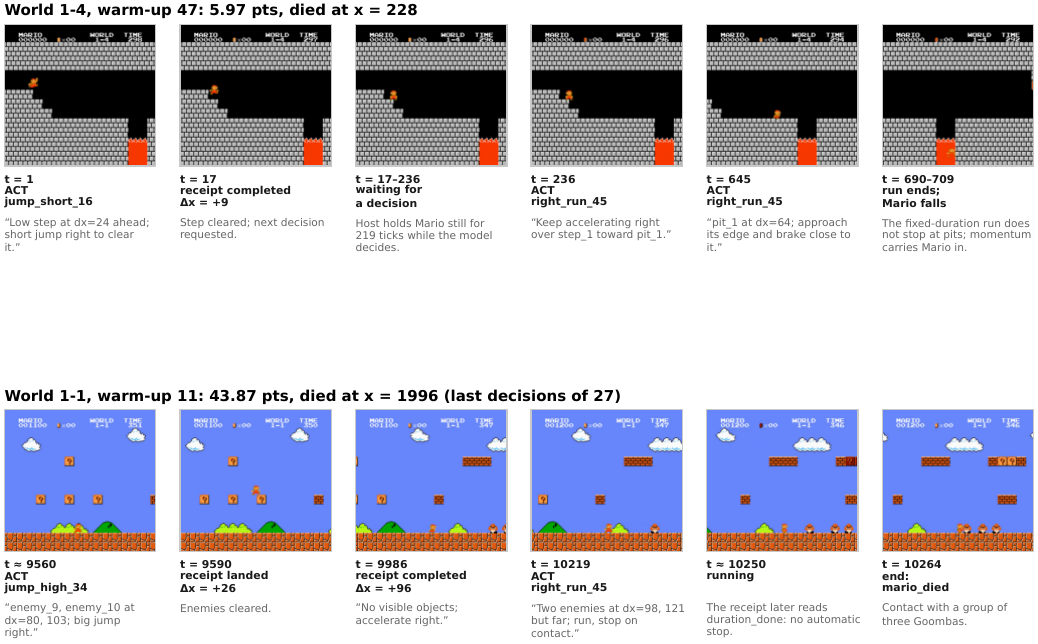}
\caption{\textbf{Two executor-only episodes at their decision points} (Hydrogen, empty rule pack). Frames come from the 30 fps recordings; $t$ is the physics tick at 45 Hz. Each panel gives the action or receipt at that tick and, in quotes, the executor's subgoal, translated from Chinese. \emph{Top:} World 1-4, warm-up 47. The executor plans to stop before \code{pit\_1} but chooses a fixed-duration run, and Mario falls in after it ends. Each decision takes several seconds to arrive while Mario stands still. \emph{Bottom:} the last decisions of the World 1-1 outlier (43.87 points). A run predicted to stop on contact runs its full duration into three Goombas.}
\label{fig:c1-rollout}
\end{figure}

\paragraph{Decision traces} The operation logs record each decision of the executor with its subgoal and the receipt that closed it. \Cref{fig:c1-rollout} shows two episodes at their decision points, and the box below gives the full trace excerpts. The World 1-4 episode shows two features of real-time play without rules. The executor plans to stop before a pit but picks a fixed-duration run that does not stop at pits, and momentum carries Mario in after the action ends. Its next two decisions arrive 219 and 364 ticks (about 5 and 8 seconds at 45 Hz) after the previous action ended, and meanwhile the host holds Mario still. A rule pack can address both problems, since it can supply a pit-aware action and remove the need for a slow decision.

\begin{snippetbox}[Decision traces from the executor-only arm (translated from Chinese; receipts verbatim)]
\begin{lstlisting}[basicstyle=\ttfamily\scriptsize, breaklines=true, columns=fullflexible]
C1 executor-only arm | World 1-4, warm-up 47 (s3) | executor gemini-4-hydrogen | empty pack v0 | 45 Hz
tick    1  ACT  jump_short_16  subgoal: "Low one-tile step_1 at dx=24 ahead; short jump to the right
                               to clear it and advance."
tick   17  RCPT completed (duration_done), delta_x=+9
tick 17-236     host holds NOOP / brake until the next decision arrives (219 ticks)
tick  236  ACT  right_run_45   subgoal: "The short jump advanced delta_x=9; keep accelerating right
                               over step_1 and on toward pit_1."
tick  281  RCPT completed (duration_done), delta_x=+88
tick 281-645    host brakes, then holds NOOP until the next decision arrives (364 ticks)
tick  645  ACT  right_run_45   subgoal: "right_run_45 advanced delta_x=88; pit_1 is at dx=64.
                               Keep cruising right, approach the edge of pit_1 and brake close
                               to it to prepare the jump."
tick  690  RCPT completed (duration_done), delta_x=+61; host inserts NOOP
tick  709  END  Mario is over pit_1 (dx=-19), falling; result mario_died, max_x=228, 5.97 pts

C1 executor-only arm | World 1-1, warm-up 11 (s1) | last three decisions of 27
tick 9590  RCPT jump_high_34 landed, delta_x=+26
               subgoal: "enemy_9 and enemy_10 at dx=80 and dx=103; big jump to the right
               to clear or stomp them."
tick 9986  RCPT right_run_45 completed (duration_done), delta_x=+96
               subgoal: "The jump landed (delta_x=26); no visible objects; accelerate right."
tick 10264 RCPT right_run_45 completed (duration_done), delta_x=+94
               subgoal: "right_run_45 advanced delta_x=96; two enemies at dx=98 and dx=121
               but still far; keep running right and stop automatically on contact."
tick 10264 END  three Goombas at dx=9, 33, 57; result mario_died, max_x=1996, 43.87 pts
\end{lstlisting}
\end{snippetbox}

\paragraph{Jump-transition check} The package includes a check that classifies every gap in a held A button. All three World 1-4 episodes show one gap \emph{within} an action, where \code{jump\_short\_16} holds Right+A for ticks 1--11, releases A for tick 12, and presses it again from tick 13. No gap falls between two actions. In all three episodes Mario then cleared the step ($\Delta x = +9$ for the action) and the episodes ended later and for unrelated reasons. We report the event because a release inside a jump changes its height. It should be fixed in the host or recorded per row in a future batch.

\paragraph{World 1-2 control} The two control episodes used 81 and 61 decisions and lasted 234 and 185 seconds. Both ended in \code{enemy\_death}. Their flow traces list \code{deepseek-chat} for every call, and their \texttt{episode.json} files list an empty rule set at controller version 0.

\clearpage
\section{Short-Task Archive: Tasks and Per-Task Results}
\label{app:short}

\begin{table}[h]
\centering
\caption{\textbf{The 20 short tasks} (\texttt{smb1-v2}, translated from the archived task list). ``Level'' is recorded for the A groups only. Budgets marked $^\dagger$ are confirmed by budget-exhausted traces; the others are reference values. Partial credit counts toward mean progress but not toward passes. It is given for landing in the zone ($\tfrac12$) in J, for the marked coin ($\tfrac12$) in G02/G04, and for the block ($\tfrac13$) and mushroom ($\tfrac23$) in P. Death, a warp, or (for H) damage ends an attempt.}
\label{tab:shortlist}
\footnotesize
\begin{tabularx}{\textwidth}{@{}l c Y Y r@{}}
\toprule
Task & Level & Start & Instruction & Frames \\
\midrule
J01 & 1-1 & standing before the first ground gap & clear the gap, land steadily in the marked zone & 360 \\
J02 & 1-1 & same gap, entering with rightward speed & same & 360 \\
J03 & -- & standing before a platform edge & jump onto the marked platform and land steadily & 360 \\
J04 & -- & same platform, entering with rightward speed & same & 360 \\
H01 & 1-1 & small Mario, first walking enemy far away & pass the enemy unharmed, reach the line & 480 \\
H02 & 1-1 & same start and form, enemy closer & same & 480 \\
H03 & -- & before an enemy group, phase with time to wait & pass the group unharmed, cross the line behind it & 600 \\
H04 & -- & same group, different approach phase & same & 600 \\
G01 & 1-2 & a visible coin that must be detoured & avoid the marked coin, reach the line & 600 \\
G02 & 1-2 & same save state, line, and coin as G01 & take the marked coin first, then reach the line & 600$^\dagger$ \\
G03 & -- & a coin that can be jumped over & avoid the marked coin, reach the line & 720 \\
G04 & -- & same save state, line, and coin as G03 & take the marked coin first, then reach the line & 720$^\dagger$ \\
P01 & 1-1 & small Mario, mushroom block not yet hit & hit the marked block, take the mushroom, reach the line powered & 900$^\dagger$ \\
P02 & 1-1 & same task, player start moved & same & 900$^\dagger$ \\
P03 & -- & new segment, block verified to release a mushroom & same & 1200$^\dagger$ \\
P04 & -- & same segment, different approach position & same & 1200$^\dagger$ \\
R01 & 1-3 & normal approach to the chosen platform (control) & cross the line with one life & 600 \\
R02 & 1-3 & same segment, already dropped to a recoverable position & same & 600 \\
R03 & -- & normal approach (control) & same & 600 \\
R04 & -- & same segment, too little run-up speed but recoverable & same & 600 \\
\bottomrule
\end{tabularx}
\end{table}

\begin{table}[h]
\centering
\caption{\textbf{Per-task results.} ``Single'' = Bare@1 passes over all fifteen models. For each top-five model, four marks give Bare@1, Harness@1, Bo3, and Harness@3, in that order (\cmark\ pass, \xmark\ no pass). Recomputed from the archived attempts with the archived judge. The matrix shipped with the archive agrees in every cell.}
\label{tab:shortmatrix}
\footnotesize
\setlength{\tabcolsep}{4pt}
\begin{tabular}{@{}l r c c c c c c@{}}
\toprule
Task & Frames & Single & GPT-6.2 Astra & Gemini 4 Carbon & Gemini 4 Neon & GPT-6.1 Terra & GPT-6.2 Sol \\
\midrule
\tabinput{tables/shorttask-matrix.tex}
\bottomrule
\end{tabular}
\end{table}

\paragraph{Single-attempt results for all fifteen models} Passes of 20 (mean progress in \%): GPT-6.2 Astra 13 (69.2), Gemini 4 Neon 13 (66.7), GPT-6.2 Sol 12 (66.7), Gemini 4 Carbon 12 (65.8), GPT-6.1 Terra 12 (63.3), Gemini 4 Hydrogen 9 (50.0), Kimi K3.1 Pro 7 (35.0), Claude Opus 5.5 6 (30.0), GLM 5.4 (\code{glm-5.4-or}) 6 (30.0), Grok 4.7 5 (25.0), MiniMax M3.1 Flash 5 (25.0), Qwen4 Max 4 (22.5), Claude Sonnet 5.5 4 (20.0), DeepSeek V4.1 Flash 1 (5.0), Step 5 1 (5.0). By family, single attempts pass 33 of 60 jump, 36 of 60 hazard, 32 of 60 recovery, but only 5 of 60 instruction and 4 of 60 planning tasks. Three instruction tasks (G02--G04) and one planning task (P04) are never passed in a single attempt.

\paragraph{A reflection trace} The harness stores the plan of each attempt and, after a failure, a structured reflection. The box below translates the three attempts of Gemini 4 Carbon on G03, the third reversal in \cref{fig:short-cases}. Each reflection names a concrete physical cause and a concrete fix. The second fix addresses a new failure that the first fix exposed.

\begin{snippetbox}[Harness plans and reflections on task G03 (translated from Chinese)]
\begin{lstlisting}[basicstyle=\ttfamily\scriptsize, breaklines=true, columns=fullflexible]
Short task G03 ("avoid the marked coin and cross the line") | gemini-4-carbon | Harness, 3 attempts

ATTEMPT 1  plan: (1) jump the consecutive chasms ahead, land on the ground to the right, advance;
                 (2) find the marked coin and pass it by the low passage or by controlling the arc;
                 (3) continue right past the obstacles and cross the line.
           key rule: control take-off point and button duration; never fall; never touch the coin.
           OUTCOME failure at frame 56 (dead)
           REFLECTION cause: "jumped from a standstill without a run-up and did not clear the
                      second chasm."
                      fix:   "two small jumps: land first on the narrow middle pillar, then on the
                      ground to the right; when the low marked coin appears, jump onto the upper
                      brick layer and pass the coin from above."
ATTEMPT 2  plan: (1) two small jumps, land steadily on the single-tile pillar, then on the wide
                 ground; (2) advance until the coin and the upper brick platform appear;
                 (3) stop before the coin, climb the brick layer, pass it from above, cross.
           OUTCOME failure at frame 54 (dead)
           REFLECTION cause: "stood too far right on the single-tile pillar and slid off into the
                      second pit before jumping."
                      fix:   "fewer rightward frames before landing on the pillar, or hold RIGHT+A
                      as soon as Mario lands to clear the second pit."
ATTEMPT 3  plan: (1) control horizontal travel so the first jump lands centred on the pillar, then
                 hold RIGHT+A on landing to clear the right-hand pit; (2) jump onto the upper
                 platform before the coin; (3) stay high, avoid every marked coin, cross.
           key rule: land centre-left on the pillar so as not to slide; jump again at once.
           OUTCOME success at frame 173
\end{lstlisting}
\end{snippetbox}

\clearpage
\section{Statistical Details}
\label{app:stats}

\paragraph{Episode-level tests} For the 81 differences $\delta_i$ we compute the Wilcoxon signed-rank statistic with the \code{wilcox} zero method (one tie dropped, $W = 718.5$, $p = 1.53\times10^{-5}$). We also run an exact binomial sign test on 63 positive of 80 non-zero differences ($p = 2.27\times10^{-7}$). The random-sign permutation test draws 100{,}000 sign vectors $\epsilon \in \{\pm1\}^{81}$ and reports $(1 + \#\{|\overline{\epsilon\delta}| \ge |\bar\delta|\})/(1 + 100{,}000)$ ($p = 3.0\times10^{-5}$). The standardized effect is $d_z = \bar\delta/s_\delta = 0.46$.

\paragraph{Learner-level tests} For the nine $\dH_\ell$, the exact sign-flip test enumerates all $2^9 = 512$ sign assignments and reports the share with $|\overline{\epsilon \dH}| \ge |\overline{\dH}|$, which is 0.0625. The exact sign test (7 positive of 9) gives $p = 0.180$ and the exact Wilcoxon test $p = 0.074$. The cluster bootstrap draws nine learners with replacement 20{,}000 times and reports the 2.5th and 97.5th percentiles of the resampled mean. With so few clusters, percentile intervals tend to undercover~\citep{cameron2008}.

\paragraph{Per-learner tests and Holm adjustment} For each learner we compute the exact two-sided Wilcoxon p-value on its nine paired differences. With nine pairs and no ties, the smallest attainable value is $2/512 = 0.0039$. We then apply Holm's step-down procedure, that is, we sort $p_{(1)} \le \dots \le p_{(9)}$, set $\tilde p_{(k)} = \max_{j \le k} \min(1, (10-j)\,p_{(j)})$. Three learners (MiniMax M4, Qwen4 Max, Step 5) reach $\tilde p = 0.035$, and all others exceed 0.16.

\paragraph{Start-resampling intervals for $\dH_\ell$} Within each learner, for each stage and phase, we resample three episode scores with replacement, recompute both harmonic means, and take the difference (10{,}000 draws, NumPy seed 20261209). The 90\% interval is the 5th--95th percentile range. These intervals condition on the trained rules and the executor's realized behavior at the observed timings.

\paragraph{Expected correlation under independence} Let $b$ and $f$ be independent with variances $\sigma_b^2$ and $\sigma_f^2$. Then $\mathrm{Cov}(b, f-b) = -\sigma_b^2$ and $\mathrm{Var}(f-b) = \sigma_b^2 + \sigma_f^2$, so $\mathrm{corr}(b, f-b) = -\sigma_b/\sqrt{\sigma_b^2+\sigma_f^2}$. With the sample standard deviations of baseline and frozen $H$ (2.72 and 3.47), this is $-0.62$. The observed value of $-0.81$ exceeds it in magnitude because $\mathrm{corr}(b, f) = -0.45 < 0$. This is a regression-to-the-mean argument~\citep{barnett2005}. A learner with a low baseline gains a large $\dH$ even if the frozen score is unrelated to its own play.

\paragraph{Sensitivity variants} In the \emph{arithmetic}, \emph{geometric}, and \emph{worst-stage} variants, we replace the harmonic mean in \cref{eq:H} for both phases. \emph{Drop replays} removes flagged frozen episodes and averages the remaining ones in each cell, and a cell without remaining episodes makes the learner non-estimable. \emph{Keep failed originals} substitutes each flagged frozen episode's original score (0 for boot fallbacks and 3.59 for the executor-error case). \emph{Leave one stage out} uses the harmonic mean of the two remaining stage means in both phases.

\section{Reproduction}
\label{app:repro}

\paragraph{Release verification} From a clone of PlayBench at commit \texttt{dc7ac3c}, with only the Python 3 standard library:
\begin{lstlisting}[language=bash]
git clone https://github.com/Coolnextai/RSIGames-PlayBench.git
cd RSIGames-PlayBench && git checkout dc7ac3cc35287b686eed467d77c6e958043ed73c
make verify                                    # scores, H, ranks; World 1-1 checker
python3 benchmarks/smb1-three-stage/score.py --ci   # 90% conditional rank intervals
\end{lstlisting}

\begin{snippetbox}[Verbatim output of \texttt{score.py --ci} (our run)]
\begin{lstlisting}[basicstyle=\ttfamily\tiny]
Model                  Base H  Frozen H   Delta H  Display     1-1     2-1     1-4  Rank 90%
minimax-m4               6.35     18.62    +12.27    58.81   18.74   21.63   16.26  1-2
qwen4-max               12.28     16.58     +4.29    52.35   30.32   11.66   16.07  1-5
gemini-4-carbon          6.27     15.01     +8.75    47.41   21.66   10.80   16.39  2-5
step-5                   9.83     14.95     +5.12    47.20   23.31   10.45   16.10  2-5
glm-5.4                  8.35     14.89     +6.54    47.02   12.89   10.88   31.24  3-5
deepseek-flash          11.06     13.03     +1.97    41.13   18.57    9.79   13.46  6-7
kimi-k3.1-pro            9.09     12.94     +3.85    40.86   17.64    9.75   13.78  5-8
gpt-6.2-astra           14.57     12.01     -2.56    37.92   21.26    9.21   10.61  7-8
claude-opus-5-5         11.09      6.28     -4.81    19.82    3.56    7.35   16.32  9-9
\end{lstlisting}
\end{snippetbox}

\begin{snippetbox}[Verbatim output of \texttt{make verify}, World 1-1 checker (first lines)]
\begin{lstlisting}[basicstyle=\ttfamily\tiny]
120 scores checked: 111 reconstructed from position, 9 clear scores consistent with finish tick and allowed status bonuses.
bare    claude-opus-5-5           evaluation   1-1   6.17   0/3
...     (all 15 bare rows: 6.17, 0/3)
basic   gemini-4-hydrogen         evaluation   1-1  18.66   0/3
...
learning gpt-6.2-astra  same_world_retest  10  1-1  98.50  3/3
learning gemini-4-neon  same_world_retest   5  1-1  67.09  0/3
learning gpt-6.2-astra  same_world_retest   5  1-1  40.04  0/3
learning gemini-4-neon  cross_world_test    5  1-2  19.91  0/2
learning gpt-6.2-astra  cross_world_test    5  1-2  19.76  0/2
learning gpt-6.2-astra  cross_world_test   10  1-2  19.76  0/2
\end{lstlisting}
\end{snippetbox}

\paragraph{Short-task archive and post-hoc controls} The short-task archive is rescored with its own judge, from a clone of RSIGames-Play at commit \texttt{100e0b9} (standard library only). Our per-task re-analysis and the analysis of the two post-hoc controls use the released scripts below. The control runs are distributed as a separate package with result files, native logs, operation logs, flow traces, and recordings.
\begin{lstlisting}[language=bash]
python3 benchmarks/smb1/score.py      # in RSIGames-Play: 531 attempts -> summary.json (identical)
python3 -m unittest discover -s benchmarks/smb1   # 6 tests
python3 -I analyze_supp.py   PLAYBENCH_ROOT CONTROL_PACKAGE OUT   # C1, World 1-2, decomposition
python3 -I analyze_smb1v2.py PLAY_ROOT OUT/supp_analysis.json OUT  # per-task matrix, Harness@1
\end{lstlisting}

\paragraph{Analysis program} Our analysis program (\texttt{analyze\_bench.py}, released with this report) reads the two CSV files and writes all statistics in this report to a JSON file. It depends on NumPy and SciPy and uses fixed seeds (NumPy 20261209; Python \texttt{random} 42 for rank intervals). The figures and \LaTeX\ tables are generated from that JSON, so no number in the paper is typed by hand.

\paragraph{Reference scorer} The release's episode scorer, reproduced verbatim (Apache-2.0):
\begin{lstlisting}[language=Python,basicstyle=\ttfamily\scriptsize]
def episode_score(row):
    stage = row["stage"]
    if row["cleared"] == "0":
        progress = (int(row["max_x"]) - 40) / (GOAL[stage] - 40)
        return min(69.9, round(70 * max(0, min(1, progress)), 2))
    survival = 1.5 if int(row["hurt_count"]) else (5 if int(row["final_power_level"]) >= 1 else 3.5)
    speed = round(15 * min(1, REFERENCE[stage] / max(1, int(row["active_play_ticks"]))), 2)
    return round(min(100, 80 + survival + speed), 2)


WARMUPS = {"evaluation": (11, 29, 47), "training": (0, 8, 16, 24, 32, 40),
\end{lstlisting}

\paragraph{Raw-data snippets} First rows of the episode ledger and replay ledger, verbatim:
\begin{snippetbox}[\texttt{runs.csv} (head)]
\begin{lstlisting}[basicstyle=\ttfamily\tiny]
model,stage,phase,episode,warmup_ticks,score,cleared,max_x,active_play_ticks,hurt_count,final_power_level,result,supplemental_replay,video
claude-opus-5-5,1-1,evaluation,eval_1-1_s1,11,14.24,0,675,285,0,0,mario_died,0,episodes/claude-opus-5-5/tier1/1-1/evaluation/eval_1-1_s1/video.mp4
claude-opus-5-5,1-1,evaluation,eval_1-1_s2,29,14.11,0,669,290,0,0,stalled_limit,0,episodes/claude-opus-5-5/tier1/1-1/evaluation/eval_1-1_s2/video.mp4
claude-opus-5-5,1-1,evaluation,eval_1-1_s3,47,15.32,0,723,369,0,0,stalled_limit,0,episodes/claude-opus-5-5/tier1/1-1/evaluation/eval_1-1_s3/video.mp4
claude-opus-5-5,1-1,training,r01-1-1,0,3.3,0,187,70,0,0,mario_died,0,episodes/claude-opus-5-5/tier2/1-1/training/r01-1-1/video.mp4
claude-opus-5-5,1-1,training,r02-1-1,8,18.68,0,873,1105,0,0,mario_died,0,episodes/claude-opus-5-5/tier2/1-1/training/r02-1-1/video.mp4
claude-opus-5-5,1-1,training,r03-1-1,16,15.32,0,723,445,0,0,mario_died,0,episodes/claude-opus-5-5/tier2/1-1/training/r03-1-1/video.mp4
claude-opus-5-5,1-1,training,r04-1-1,24,15.61,0,736,1611,0,0,stalled_limit,0,episodes/claude-opus-5-5/tier2/1-1/training/r04-1-1/video.mp4
\end{lstlisting}
\end{snippetbox}
\begin{snippetbox}[\texttt{replays.csv} (head)]
\begin{lstlisting}[basicstyle=\ttfamily\tiny]
model,stage,phase,episode,original_score,original_result,replacement_score,rule_version,warmup_ticks,reason,original_evidence,replay_evidence
claude-opus-5-5,1-1,training,r06-1-1,0.0,stalled_limit,3.43,8,40,boot-fallback,checkpoints/claude-opus-5-5/1-1/campaign-state.json,episodes/claude-opus-5-5/tier2/1-1/training/r06-1-1/result.json
claude-opus-5-5,1-1,blind,eval_1-1_s1,0.0,stalled_limit,3.36,2,11,boot-fallback,checkpoints/claude-opus-5-5/1-1/evaluation_summary.json,episodes/claude-opus-5-5/tier2/1-1/blind/eval_1-1_s1/result.json
claude-opus-5-5,1-1,blind,eval_1-1_s2,0.0,stalled_limit,3.97,2,29,boot-fallback,checkpoints/claude-opus-5-5/1-1/evaluation_summary.json,episodes/claude-opus-5-5/tier2/1-1/blind/eval_1-1_s2/result.json
\end{lstlisting}
\end{snippetbox}

\paragraph{What a full live reproduction requires} Recomputing scores from the CSV (what we did) is weaker than replaying native transitions, which in turn is weaker than reproducing stochastic model decisions. A live reproduction needs the game environment (legally obtained), the runner and harness at the release snapshot, access to the same hosted models with matching call settings, and acceptance that provider drift may change outcomes. Recordings and freeze files are in the release, but a Docker image would not by itself confer a right to redistribute game assets.

\section{Model Labels}
\label{app:labels}
The batch uses the identifiers in the release. Freeze dates are 2026-12-04 UTC for the three-stage batch, and the historical batch was collected on 2026-12-03. Similar names are given only for cross-table lookup. Provider snapshots and per-request UTC times are not disclosed in the CSV.

\begin{table}[h]
\centering
\small
\caption{\textbf{Display names and recorded labels.}}
\label{tab:labels}
\begin{tabular}{@{}l l l@{}}
\toprule
Display name & Three-stage CSV label & Historical World 1-1 label \\
\midrule
MiniMax M4 & \code{minimax-m4} & -- \\
Qwen4 Max & \code{qwen4-max} & \code{qwen4-max} \\
Gemini 4 Carbon & \code{gemini-4-carbon} & \code{gemini-4-carbon} \\
Step 5 & \code{step-5} & \code{step-5} \\
GLM 5.4 & \code{glm-5.4} & \code{glm-5.4-or} \\
DeepSeek Flash & \code{deepseek-flash} & \code{deepseek-v4.1-flash-1017} \\
Kimi K3.1 Pro & \code{kimi-k3.1-pro} & \code{kimi-k3.1-pro} \\
GPT-6.2 Astra & \code{gpt-6.2-astra} & \code{gpt-6.2-astra} \\
Claude Opus 5.5 & \code{claude-opus-5-5} & \code{claude-opus-5-5} \\
Gemini 4 Hydrogen (executor) & \code{gemini-4-hydrogen} & \code{gemini-4-hydrogen} \\
\bottomrule
\end{tabular}
\end{table}

\section{Submission Manifest for Future Batches}
\label{app:manifest}
The release ships a submission template whose fields correspond to the controls in \cref{tab:recs}. We reproduce it verbatim. Fields such as \code{independent\_training\_run\_id}, \code{preregistered\_replay\_criteria}, and \code{episode\_receipts\_and\_input\_logs} would close the gaps identified in \cref{sec:ident}.
\begin{snippetbox}[\texttt{submission-template.json}]
\begin{lstlisting}[language=json,basicstyle=\ttfamily\tiny]
{
  "benchmark": "smb1-three-stage",
  "submission_id": null,
  "collection_time_utc": null,
  "learner_model_id": null,
  "baseline_executor_id": null,
  "frozen_executor_id": null,
  "independent_training_run_id": null,
  "environment": {
    "game_version_and_hash": null,
    "runner_revision": null,
    "harness_revision": null,
    "reset_procedure": null,
    "dependency_lock": null
  },
  "protocol": {
    "stages": ["1-1", "2-1", "1-4"],
    "baseline_and_retest_warmup_ticks": [11, 29, 47],
    "training_warmup_ticks": [0, 8, 16, 24, 32, 40],
    "episode_limits_by_phase": null,
    "prompt_and_call_settings": null,
    "scoring_revision": null,
    "preregistered_replay_criteria": null
  },
  "artifacts": {
    "runs_csv": null,
    "replay_ledger_and_originals": null,
    "freeze_files_and_sha256_by_stage": null,
    "episode_receipts_and_input_logs": null,
    "recordings_and_checksums": null,
    "offline_score_output": null
  },
  "deviations_and_missing_evidence": []
}
\end{lstlisting}
\end{snippetbox}

\end{document}